\documentclass[letterpaper]{article} 
\let\AppendixContentsWriter\addcontentsline
\usepackage[preprint]{aaai2027}
\usepackage[hyphens]{url}  
\usepackage{graphicx} 
\usepackage{natbib}  
\usepackage{caption} 
\usepackage{subcaption}
\usepackage{algorithm}
\usepackage{algorithmic}
\usepackage{booktabs}
\usepackage{amsmath}
\usepackage{amsfonts}
\usepackage{amssymb}
\usepackage{mathtools}
\usepackage{stmaryrd}
\usepackage{array}
\usepackage{multirow}
\usepackage{tabularx}
\usepackage{cuted}
\usepackage{tikz}
\usetikzlibrary{positioning, arrows.meta, calc}

\allowdisplaybreaks

\newcommand{\N}{\mathcal{N}}
\newcommand{\E}{\mathbb{E}}

\let\textv\v
\renewcommand{\v}{\relax\ifmmode\expandafter\boldsymbol\else\expandafter\textv\fi}
\newcommand{\m}{\expandafter\mathbf}
\DeclareMathAlphabet\mathbfcal{OMS}{cmsy}{b}{n}
\newcommand{\ten}{\expandafter\mathbfcal}
\newcommand{\T}{\top}
\DeclareMathOperator{\tr}{Tr}
\DeclareMathOperator{\diag}{diag}

\newcommand{\s}{\expandafter\mathcal}
\newcommand{\R}{\mathbb{R}}

\newcommand{\f}{\expandafter\operatorname}

\newtheorem{proposition}{Proposition}
\newenvironment{proof}[1][Proof]{\par\noindent\textbf{#1.}\ }{\hfill$\square$\par}

\definecolor{Orange}{HTML}{2B9CD7}

\title{Rank-Adaptive Bayesian Tensor Decomposition via Row-Wise Approximate Message Passing}
\author{
    Bingyang Cheng\textsuperscript{\rm 1},
    Zhongtao Chen\textsuperscript{\rm 1},
    Chen Zhang\textsuperscript{\rm 1},
    Wei-Bin Kou\textsuperscript{\rm 2},\\
    Jingreng Lei\textsuperscript{\rm 1},
    Edmund Y. Lam\textsuperscript{\rm 1},
    Yik-Chung WU\textsuperscript{\rm 1}
}
\affiliations{
    \textsuperscript{\rm 1}Department of Electrical and Computer Engineering, The University of Hong Kong\\
    \textsuperscript{\rm 2}Tsinghua University\\
    bingyangc@connect.hku.hk, elam@eee.hku.hk, ycwu@hku.hk
}

\begin{document}

\maketitle
\pagestyle{plain}
\thispagestyle{plain}

\begin{abstract}
Canonical polyadic decomposition (CPD) is a fundamental model for multiway data analysis, with applications in signal processing, machine learning, and neuroscience.
Bayesian CPD supports uncertainty quantification, hyperparameter tuning, and missing-data handling, but efficient posterior inference remains challenging.
To bridge this gap, we propose canonical polyadic decomposition via row-wise approximate message passing (CP-RAMP), a Bayesian completion algorithm whose local fields are formed from each factor row's observed neighborhood.
Expectation-maximization learns the noise variance and automatic relevance determination precisions, while component pruning adapts the effective rank.
For the fixed-rank model with known, Bayes-matched hyperparameters, we derive a formal state evolution (SE) whose fixed points satisfy the stationarity equations of a replica-symmetric (RS) potential.
The adaptive algorithm achieves competitive reconstruction accuracy and runtime against variational Bayesian and message-passing baselines on synthetic and real data. Separate fixed-parameter experiments assess the SE predictions.
\end{abstract}
\begin{links}
    \link{Code}{https://github.com/BingyangCheng/CP-RAMP}
\end{links}
\section{Introduction}
Tensors represent high-dimensional data with multiway structure.
Their applications in signal processing, machine learning~\cite{anandkumar2014tensor,sidiropoulos2017tensor}, and neuroscience~\cite{williams2018unsupervised} often require reconstructing signals from noisy and incomplete tensors without supervision.
Tensor decomposition techniques, particularly canonical polyadic decomposition (CPD)~\cite{harshman1970foundations,kolda2009tensor}, provide a compact low-rank representation for such data.

Probabilistic modeling is a common approach to tensor decomposition~\cite{chu2009probabilistic,xiong2010temporal}.
By assigning distributions to latent factors and observations, Bayesian inference handles uncertainty, supports hyperparameter learning, and provides posterior estimates.
Exact Bayesian inference for CPD is computationally intractable because it requires high-dimensional integrations over coupled latent variables.
Approximate inference methods include Markov chain Monte Carlo (MCMC)~\cite{xiong2010temporal} and mean-field variational inference (VI)~\cite{zhao2015bayesian,zhao2016bayesian}.
MCMC can be computationally demanding because it requires many posterior samples and may mix slowly in high-dimensional latent spaces.
The mean-field VI is typically cheaper than MCMC, but its explicit posterior factorization removes dependencies among latent variables, and repeated coordinate updates can remain computationally costly for large tensors~\cite{zhao2015bayesian,zhao2016bayesian}.
Meanwhile, closed-form mean-field VI for Bayesian CP models also commonly relies on conjugate prior--likelihood pairs~\cite{bishop2006pattern,zhao2015bayesian}.

Approximate message passing (AMP), rooted in loopy belief propagation and the cavity method~\cite{donoho2009message,mezard2009information}, offers an efficient alternative with favorable per-iteration cost and does not require conjugate prior--likelihood pairs, provided that the denoiser moments can be evaluated or approximated~\cite{rangan2011generalized}.
AMP has been extended to matrix factorization~\cite{parker2014bilineara,matsushita2013low} and specific tensor models~\cite{kadmon2018statistical,barbier2017layered}.
Existing tensor-AMP formulations primarily study densely observed planted models with fixed rank and known generative parameters~\cite{kadmon2018statistical}.
Matricization-based AMP completion methods handle missing observations through mode unfoldings but do not use the coupled CP neighborhood of each factor row~\cite{li2016approximate}.

We address this gap with canonical polyadic decomposition via row-wise approximate message passing (CP-RAMP), which combines masked row-wise fields and Onsager reactions with empirical-Bayes noise learning and rank pruning.
\begin{figure}[!tbp]
    \centering

    \includegraphics[width=0.4\textwidth]{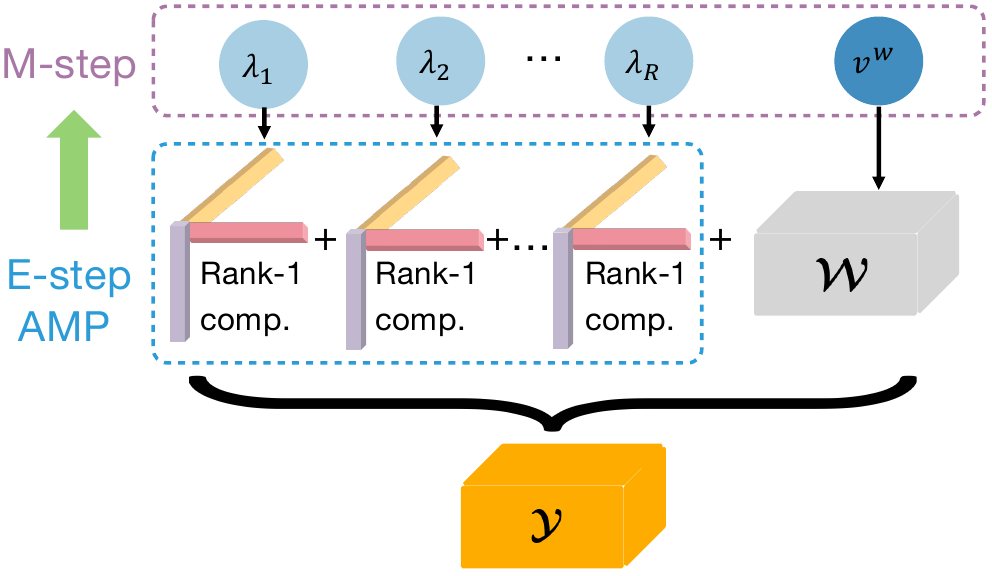}
    \caption{Overview of the CP-RAMP algorithm.}
    \label{fig:model}

\end{figure}
Figure \ref{fig:model} places the row-wise AMP inference engine within an expectation-maximization (EM) framework~\cite{dempster1977maximum}.
AMP computes approximate E-step posterior means and covariances, while the M-step updates the automatic relevance determination (ARD) precisions and noise variance.

For fixed rank and known, Bayes-matched hyperparameters, a Gaussian cavity approximation yields a formal SE for the overlaps and reconstruction error in the dense limit.
Under the Nishimori identities~\cite{nishimori2001statistical}, its fixed-point equations agree with the RS stationarity equations. This correspondence does not imply convergence or characterize the adaptive updates with EM and pruning.

This paper makes four contributions:
\begin{enumerate}
    \item \textbf{Row-wise AMP for incomplete CP models:} We formulate an Onsager-corrected AMP algorithm for arbitrary-order asymmetric CP models with Bernoulli missing observations. Its mode- and row-specific fields aggregate the observed CP neighborhoods directly, without decomposing the problem into separate matrix unfoldings.
    \item \textbf{Joint noise and rank adaptation:} We embed CP-RAMP in an empirical-Bayes procedure that learns the noise variance and shared Gaussian-ARD precisions. Component-energy pruning then adapts the effective rank from an over-parameterized initial model.
    \item \textbf{Large-system interpretation:} For a fixed-rank, fixed-hyperparameter Bayes-matched model, we derive the SE recursion and establish its fixed-point correspondence with the stationary equations of an RS potential.
    \item \textbf{Empirical evaluation:} Synthetic and real-data experiments compare reconstruction accuracy, wall-clock time, and rank adaptation with variational Bayesian and message-passing baselines. Separate trajectory experiments assess the accuracy of the SE prediction.
\end{enumerate}
\section{Related Work}
\paragraph{Bayesian Rank Learning.}
Hierarchical Bayesian CP methods use Gaussian--Gamma ARD, multiplicative shrinkage, and related priors to suppress unsupported components~\cite{rai2014scalable,zhao2015bayesian,takayama2022bayesian}.
Generalized-hyperbolic shrinkage has shown improved robustness in some complete-tensor settings with a low signal-to-noise ratio (SNR) and high rank~\cite{cheng2022towards}, while nonnegative Bayesian completion methods adapt rank when the factors have that physical constraint~\cite{yang2025bayesian}.
In this paper, CP-RAMP combines shared Gaussian-ARD shrinkage and component-energy pruning with message passing.

\paragraph{Recent Tensor Completion.}
Recent optimization methods study low-rank tensor completion through structured regression and approximate Richardson iteration for CP or Tucker models~\cite{ghadiri2025fast}, or preconditioned Riemannian updates for a fixed multilinear rank~\cite{zhang2025preconditioned}.
A separate line of work treats sparse ordinal tensors through high-order contrastive learning~\cite{dai2024high}.
These approaches target different priors or loss functions and primarily return point estimates.
Another line of work focuses on learning to sense~\cite{chen2026learningtosense} where the goal is to determine the best locations to sample an ocean field. In this setting, Gibbs sampling is used to estimate predictive variance and choose where to sample an ocean field next. Machine teaching instead selects training examples for one or more learners~\cite{zhang2023iterativeteaching,zhang2023multiplelearners}, including many kinds of models~\cite{zhang2025teachinggraph,zhang2026teachingattention,zhang2024teachinginr,zhang2026ntkteaching}. Instead, we reconstruct the tensor using all entries in a given observation set.
CP-RAMP performs Bayesian inference in a real-valued incomplete CP model, learns the noise variance and effective rank, and uses the approximate factor posterior to quantify predictive uncertainty.

\paragraph{AMP for Matrix and Tensor Models.}
AMP approximates loopy belief propagation~\cite{donoho2009message,rangan2011generalized}. Bilinear generalized AMP (BiG-AMP) treats bilinear models~\cite{parker2014bilineara}, and tensor-completion AMP (TC-AMP) works on tensor unfoldings~\cite{li2016approximate}.
Tensor generalized AMP (TeG-AMP) targets tensor rings, and its CP variant, tensor simplified AMP (TeS-AMP), requires a specified rank~\cite{li2025tensor}.
CP-GAMP~\cite{cheng2026cpgamp} also learns rank and noise variance in incomplete CPD: it uses scalar Bernoulli--Gaussian denoisers and assumes proportionally growing rank and mode sizes in its Gaussian approximation.
CP-RAMP instead updates whole rows with full covariance, combines shared ARD with energy-based pruning, and tracks component-wise overlaps at fixed rank in its formal SE.

Earlier tensor-AMP studies mainly analyze planted high-dimensional estimation models.
Prior work developed vector-valued AMP for symmetric spiked tensors with an arbitrary fixed finite latent dimension, together with formal SE and RS analyses~\cite{lesieur2017statistical}, and rigorous free-energy and minimum mean squared error (MMSE) results apply in selected rank-one settings.
Formal AMP and dynamic mean-field analysis were later extended to asymmetric, non-cubic tensor decomposition with an arbitrary fixed finite rank~\cite{kadmon2018statistical}.
These tensor analyses assume dense full observation and known generative parameters.
Tensor AMP, arbitrary-rank formal tensor SE, and tensor SE--RS fixed-point correspondences are therefore established precedents.
The contribution here is a practical extension to asymmetric CP completion with Bernoulli missingness, row-dependent observed neighborhoods, and unknown effective rank and noise variance.

\paragraph{SE and Replica Analysis.}
Rigorous SE results are available for several vector and matrix AMP models~\cite{bayati2011dynamics,javanmard2013state}, and the replica method provides formal information-theoretic predictions for high-dimensional inference~\cite{mezard2009information,kabashima2016phase}.
Adaptive Vector AMP analyses further augment SE with deterministic updates of empirical hyperparameter statistics~\cite{fletcher2017rigorous}.
None of these results directly covers multilinear tensor completion with joint EM learning and hard pruning.
We therefore fix the rank and hyperparameters, using SE and the RS potential to interpret the corresponding Bayes-matched dynamics.

\section{Problem Formulation}
We use bold lowercase letters for vectors, bold uppercase letters for matrices, and bold calligraphic letters for tensors.
Let $\ten{Y}\in\R^{I_1\times\cdots\times I_N}$ be an $N$th-order tensor.
Its entry at $\v{i}=(i_1,\ldots,i_N)$ is $y_{\v{i}}$, where $1\leq i_n\leq I_n$.

For an $N$-th order tensor $\ten{Z}$, the CPD is expressed as:
\begin{equation}
    \ten{Z} = \sum_{r=1}^R \v{a}^{(1)}_{\cdot r} \circ \cdots \circ \v{a}^{(N)}_{\cdot r} = \llbracket \m{A}^{(1)}, \dots, \m{A}^{(N)} \rrbracket, \label{eq:tensor_CPD}
\end{equation}
where $\circ$ denotes the vector outer product and $\llbracket\cdot\rrbracket$ is the Kruskal operator.
The smallest $R$ for which \eqref{eq:tensor_CPD} holds is the CP-rank~\cite{kolda2009tensor}.

The mode-$n$ factor matrix $\m{A}^{(n)}\in\R^{I_n\times R}$ can be written by columns or rows as
\begin{equation}
\begin{aligned}
    \m{A}^{(n)}
    &= [\v{a}^{(n)}_{\cdot 1}, \dots, \v{a}^{(n)}_{\cdot r}, \dots, \v{a}^{(n)}_{\cdot R}]\\
    &= [\v{a}^{(n)}_1, \dots, \v{a}^{(n)}_{i_n}, \dots, \v{a}^{(n)}_{I_n}]^{\T}.
\end{aligned}
\end{equation}
The $(i_1, i_2, \dots, i_N)$-th entry of $\ten{Z}$ can be written as:
\begin{equation}
    z_{i_1, i_2, \dots, i_N} = \left< \v{a}_{i_1}^{(1)}, \dots, \v{a}_{i_N}^{(N)} \right> = \sum_{r=1}^R \prod_{n=1}^N a^{(n)}_{i_n, r}, \label{eq:entry_CPD}
\end{equation}
where $\langle\cdot\rangle$ denotes the sum of component-wise products across the $N$ factor rows.

\section{Probabilistic Model and Priors}
We observe a noisy subset of the tensor entries:
\begin{equation}
    \ten{Y} = \ten{O} \odot (\ten{Z} + \ten{W}), \label{eq:AWGN}
\end{equation}
where $\odot$ and $\bigodot$ denote binary and indexed Hadamard products, respectively, $\ten{O}$ is a binary observation mask, and the entries of $\ten{W}$ are independent and identically distributed (i.i.d.) as $\N(0,v^w)$, in which $v^w$ denotes the noise variance.
Hence, the likelihood is separable:
\begin{equation}
    p(\ten{Y} \mid \ten{Z}) = \prod_{o_{\v{i}}=1} \frac{1}{\sqrt{2\pi v^w}} \exp\left(-\frac{(y_{\v{i}} - z_{\v{i}})^2}{2v^w}\right). \label{eq:likely_yz}
\end{equation}

Equations \eqref{eq:tensor_CPD}, \eqref{eq:entry_CPD}, and \eqref{eq:likely_yz} give the posterior
\begin{align}
    &p(\{\m{A}^{(n)}\}_{n=1}^N \mid \ten{Y}) = \frac{p(\ten{Y} \mid \{\m{A}^{(n)}\}_{n=1}^N) \prod_{n=1}^N p(\m{A}^{(n)})}{p(\ten{Y})} \notag \\
    \propto& \prod_{o_{\v{i}}=1} p\left(y_{\v{i}} \mid \left< \v{a}_{i_1}^{(1)}, \dots, \v{a}_{i_N}^{(N)} \right>\right) \prod_{n=1}^N  \prod_{i_n=1}^{I_n} p(\v{a}_{i_n}^{(n)}), \label{eq:posterior}
\end{align}
where $p(\v{a}_{i_n}^{(n)})$ is the prior on row $i_n$ of mode $n$.

To learn the effective rank, we assign all factor rows a Gaussian ARD prior with shared precisions $\v{\lambda}=[\lambda_1,\ldots,\lambda_R]^{\T}$~\cite{mackay1996bayesian,zhao2015bayesian}.
Each $\lambda_r$ controls component $r$ across every mode:
\begin{equation}
    p(\v{a}_{i_n}^{(n)}) = \N(\v{a}_{i_n}^{(n)} \mid \v{0}, \m{\Lambda}^{-1}), \ \forall n \in [1, N], \, \forall i_n \in [1, I_n], \label{eq:ARD_prior}
\end{equation}
where $\m{\Lambda} = \diag(\v{\lambda})$ represents the precision matrix shared by all latent factor matrices across modes.

\section{Method}
Since exact inference in~\eqref{eq:posterior} is generally intractable, we propose CP-RAMP, a row-wise AMP method for Bayesian CP decomposition with missing observations, automatic rank determination, and noise learning.
The algorithm combines Onsager-corrected row updates with Gaussian ARD denoising and EM hyperparameter learning.
We later provide a fixed-parameter high-dimensional interpretation through SE and an RS fixed-point comparison.
\subsection{Row-Wise AMP Algorithm}
AMP provides a tractable high-dimensional approximation to loopy belief propagation~\cite{donoho2009message,rangan2011generalized}.
In iteration $t$, CP-RAMP visits the modes in order $n=1,\ldots,N$. When updating mode $n$, let $s_k=t+1$ for $k<n$ and $s_k=t$ otherwise. The product $\hat{\v{a}}^{(\setminus n)}_{\setminus i_n}(t)=\bigodot_{k\ne n}\hat{\v{a}}^{(k)}_{i_k}(s_k)$ thus uses the latest available rows. The update is
\begin{align}
&\v{b}^{(n)}_{i_n}(t) = \frac{1}{v^w} \sum_{\v{i}_{\setminus n}: o_{\v{i}}=1} y_{\v{i}} \hat{\v{a}}^{(\setminus n)}_{\setminus i_n}(t)
-\hat{\v{a}}^{(n)}_{i_n}(t)\m{\Omega}^{(n)}_{i_n}(t), \label{eq:amp_b} \\
&\m{S}^{(n)}_{i_n}(t) = \frac{1}{v^w} \sum_{\v{i}_{\setminus n}: o_{\v{i}}=1} \big(\hat{\v{a}}^{(\setminus n)}_{\setminus i_n}(t)\big)^{\T} \hat{\v{a}}^{(\setminus n)}_{\setminus i_n}(t), \label{eq:amp_s} \\
&\hat{\v{a}}^{(n)}_{i_n}(t+1) = \f{\v{f}}\big(\v{b}^{(n)}_{i_n}(t), \m{S}^{(n)}_{i_n}(t); p(\v{a})\big), \label{eq:amp_a} \\
&\m{\Sigma}^{(n)}_{i_n}(t+1) = \f{\m{G}}\big(\v{b}^{(n)}_{i_n}(t), \m{S}^{(n)}_{i_n}(t); p(\v{a})\big), \label{eq:amp_sigma}
\end{align}
where $\v{i}_{\setminus n}=(i_1,\ldots,i_{n-1},i_{n+1},\ldots,i_N)$ collects all indices except $i_n$, and $\f{\v{f}}$ and $\f{\m{G}}$ compute the mean and covariance of the approximate posterior $q(\v{a}) \propto \exp(-\frac{1}{2}\v{a}\m{S}\v{a}^{\T} + \v{a}\v{b}^{\T} + \log p(\v{a}))$.

The first term in~\eqref{eq:amp_b} aggregates the observations incident to row $i_n$. \eqref{eq:amp_s} accumulates the corresponding outer products to form its data precision.
In the synchronous cavity recursion~\eqref{eq:apd_b_corrected}, the incoming messages at $t$ were formed using the target row at $t-1$. In a cyclic iteration, each other mode has been updated once since mode $n$ was last visited, using $\hat{\v{a}}^{(n)}_{i_n}(t)$. This is why the reaction in~\eqref{eq:amp_b} multiplies the target row before its update to $t+1$.

To correct for self-feedback from repeated use of the same observations~\cite{donoho2009message,rangan2011generalized}, we use a symmetric reaction matrix evaluated at the available means and covariances\footnote{Empirically, we find that only employing the diagonal entries of $\m{\Sigma}$ when computing \eqref{eq:amp_omega_finite} exerts nearly no influence on large-scale tensor reconstruction while drastically cutting down computational complexity.
The influence of this approximation will be further investigated in the experimental part.}:
\begin{equation}
\begin{aligned}
\m{\Omega}^{(n)}_{i_n}(t)
={}&\frac{1}{v^w}
\sum_{\v{i}_{\setminus n}:o_{\v{i}}=1}
\sum_{k\neq n}\diag\!\left(\bigodot_{h\neq n,k}\hat{\v{a}}^{(h)}_{i_h}(s_h)\right) \\
&\m{\Sigma}^{(k)}_{i_k}(s_k)
\diag\!\left(\bigodot_{h\neq n,k}\hat{\v{a}}^{(h)}_{i_h}(s_h)\right).
\end{aligned}
\label{eq:amp_omega_finite}
\end{equation}
The recursion is initialized with $\m{\Omega}^{(n)}_{i_n}(0)=\m{0}$.

For the adopted Gaussian ARD prior, substituting \eqref{eq:ARD_prior} into \eqref{eq:amp_a} and \eqref{eq:amp_sigma} gives the denoiser:
\begin{align}
\m{\Sigma}^{(n)}_{i_n}(t+1)
&=\left(\m{S}^{(n)}_{i_n}(t)+\m{\Lambda}\right)^{-1}, \label{eq:gaussian_denoiser_cov}\\
\hat{\v{a}}^{(n)}_{i_n}(t+1)
&=\v{b}^{(n)}_{i_n}(t)\m{\Sigma}^{(n)}_{i_n}(t+1). \label{eq:gaussian_denoiser_mean}
\end{align}
The denoiser balances the data precision $\m{S}^{(n)}_{i_n}$ against the ARD prior precision $\m{\Lambda}$.
Its inverse gives the posterior uncertainty, while multiplying the field by this covariance shrinks weakly supported rank components toward zero.

\begin{algorithm}[t]
\caption{CP-RAMP with Automatic Rank and Noise Learning}
\label{alg:cp-ramp}
\begin{algorithmic}[1]
\REQUIRE $\ten{Y}, \ten{O}, t_{\max}, \alpha_{\mathrm{stop}}, \alpha_{\mathrm{prune}}$
\STATE Initialize $\hat{\m{A}}^{(n)}(0)$ and $\m{\Sigma}^{(n)}(0)$; set $\m{\Omega}^{(n)}(0)=\m{0}$ for all $n$
\STATE Initialize $\v{\lambda}(0)$ and $v^w(0)$; form $\hat{\ten{Z}}(0)$
\FOR{$t = 0 : t_{\max}-1$}
\STATE Freeze $\v{\lambda}(t)$ and $v^w(t)$ for the iteration
\FOR{$n=1$ to $N$}
\STATE For each $i_n$, form the field and precision by~\eqref{eq:amp_b}--\eqref{eq:amp_s} using the pre-update target $\hat{\v{a}}^{(n)}_{i_n}(t)$ in the reaction
\STATE Store the new means and covariances from~\eqref{eq:gaussian_denoiser_cov}--\eqref{eq:gaussian_denoiser_mean} before visiting the next mode
\ENDFOR
\STATE Update $\v{\lambda}(t+1)$ via~\eqref{eq:em_lambda}; update $v^w(t+1)$ via~\eqref{eq:em_vw}
\STATE Prune $r$ with $e_r(t+1)<\alpha_{\mathrm{prune}}\max_s e_s(t+1)$
\STATE $\hat{\ten{Z}}(t+1) = \llbracket \hat{\m{A}}^{(1)}(t+1), \dots, \hat{\m{A}}^{(N)}(t+1) \rrbracket$
\IF{$\|\hat{\ten{Z}}(t+1) - \hat{\ten{Z}}(t)\|_F / \|\hat{\ten{Z}}(t)\|_F < \alpha_{\mathrm{stop}}$}
\STATE \textbf{break}
\ENDIF
\ENDFOR
\RETURN $\{\hat{\m{A}}^{(n)}\}, \hat{\ten{Z}}, \hat{R} = \mathrm{rank}(\{\hat{\m{A}}^{(n)}\}), v^w$
\end{algorithmic}
\end{algorithm}

\subsection{High-Dimensional Analysis}
The following analysis is a high-dimensional characterization, which relies on cavity Gaussianity, weak dependence, and self-averaging, as in prior tensor-AMP analyses~\cite{lesieur2017statistical,kadmon2018statistical}.
The analysis fixes a finite rank and known hyperparameters, matches the assumed prior and observation channel to the data-generating model, uses an i.i.d.\ Bernoulli mask, takes the mode dimensions to grow proportionally, and considers a fixed iteration horizon.
The Bayes-matched assumptions enable the Nishimori identities \cite{nishimori2001statistical} used below.

Throughout, $v^w$ denotes the physical AWGN variance in~\eqref{eq:likely_yz} and in the CP-RAMP recursion.
It is a fixed scalar for each finite-dimensional problem and is estimated by CP-RAMP.
For SE \cite{bayati2011dynamics}, we consider a sequence of growing systems indexed by the geometric mean of the mode dimensions, $I=(\prod_{n=1}^N I_n)^{1/N}$, and allow $v^w=v^w(I)$ to scale with system size \cite{kadmon2018statistical}.
For mode $n$, define $\tau_n=v^w/(\prod_{k\neq n}I_k)$ and assume that it converges to a finite positive constant along this sequence.
This formal scaling differs from a fixed-SNR experimental sequence, for which $v^w=\mathcal{O}(1)$ and hence $\tau_n\to0$.
The mode dependence of $\tau_n$ reflects different neighbor counts.
Under this scaling, we derive the formal SE.
This normalization keeps the effective per-mode precision finite.

The SE recursion further assumes zero-mean independent rank components, diagonal order parameters, and an observation rate $\rho$.
Under these assumptions, cross-rank overlaps vanish and the Nishimori identities apply.

Define the prior second moment and overlap
\begin{equation}
\m{X}^{(n)}_{\v{a}}=\E[\v{a}^{\T}\v{a}],
\quad
\m{Q}^{(n)}_{\v{a}}(t)=\E[\hat{\v{a}}(t)^{\T}\hat{\v{a}}(t)].
\end{equation}
The corresponding tensor prior power, overlap, and residual interference are
\begin{align}
X_z&=\sum_{r=1}^R\prod_{n=1}^N[\m{X}^{(n)}_{\v{a}}]_{rr},\notag\\
q_z(t)&=\sum_{r=1}^R\prod_{n=1}^N[\m{Q}^{(n)}_{\v{a}}(t)]_{rr}, \quad V(t)=X_z-q_z(t).
\label{eq:se_V}
\end{align}
The effective precision for mode $n$ is
\begin{equation}
\m{\Gamma}^{(n)}(t)
=\frac{\rho}{\tau_n+V(t)/(\prod_{k\neq n}I_k)}
\bigodot_{k\neq n}\m{Q}^{(k)}_{\v{a}}(t).
\label{eq:se_lambda}
\end{equation}
The term $V(t)/(\prod_{k\neq n}I_k)$ is kept as a pre-asymptotic correction.

Overlap evolution follows the self-consistent SE equation
\begin{equation}
\begin{aligned}
\m{Q}^{(n)}_{\v{a}}(t+1)
={}&\E_{\v{a}_0,\v{\xi}}\Big[
\v{\eta}^{(n)}\big(\v{a}_0\m{\Gamma}^{(n)}(t)+\v{\xi}(\m{\Gamma}^{(n)}(t))^{1/2}\big)^{\T} \\
&\qquad
\v{\eta}^{(n)}\big(\v{a}_0\m{\Gamma}^{(n)}(t)+\v{\xi}(\m{\Gamma}^{(n)}(t))^{1/2}\big)
\Big],
\end{aligned}
\label{eq:se_q}
\end{equation}
where $\v{a}_0$ is drawn from the mode-$n$ prior, $\v{\xi}\sim \N(\v{0},\m{I})$, and $\v{\eta}^{(n)}$ is the denoiser induced by $p(\v{a})$.
For the Gaussian ARD prior and scalar effective precision $\gamma$, the rank-$r$ denoiser and posterior variance are
\begin{equation}
\eta_r^{(n)}(u;\gamma)=\frac{u}{\lambda_r+\gamma},
\qquad
\varsigma_r^{(n)}(\gamma)=\frac{1}{\lambda_r+\gamma}.
\label{eq:gaussian_denoiser_scalar}
\end{equation}
Under Gaussian ARD prior \eqref{eq:ARD_prior} and diagonal order parameters, $\m{\Gamma}^{(n)}(t)$ and $\m{Q}^{(n)}_{\v{a}}(t)$ are diagonal, decoupling across ranks:
\begin{equation}
\begin{aligned}
\m{Q}^{(n)}_{\v{a}}(t+1)
={}&
\m{X}^{(n)}_{\v{a}} \odot \m{X}^{(n)}_{\v{a}}
\odot \m{\Gamma}^{(n)}(t) \\
&\odot
\big(\m{I}+\m{X}^{(n)}_{\v{a}}\odot\m{\Gamma}^{(n)}(t)\big)^{-1},
\end{aligned}
\label{eq:se_q_ard}
\end{equation}
Equivalently, $[\m{Q}^{(n)}_{\v{a}}(t+1)]_{rr}=\gamma^{(n)}_r(t)/[\lambda_r(\lambda_r+\gamma^{(n)}_r(t))]$ for scalar effective precision $\gamma^{(n)}_r(t)=[\m{\Gamma}^{(n)}(t)]_{rr}$.
The predicted MSEs are $\mathrm{MSE}^{(n)}(t) = \frac{1}{R}\tr(\m{X}^{(n)}_{\v{a}} - \m{Q}^{(n)}_{\v{a}}(t))$ for mode $n$ and $\mathrm{MSE}_{\ten{Z}}(t) = V(t)$ for the full reconstructed tensor.

We next compare these SE recursions with replica-symmetric fixed-point predictions~\cite{mezard2009information,kabashima2016phase}.
We normalize the RS potential by $\sum_{n=1}^N I_n$.
In the Bayes-matched setting, Nishimori identities~\cite{nishimori2001statistical} yield $R$ decoupled scalar additive white Gaussian noise (AWGN) channels per mode with effective precision $\hat{q}^{(n)}_r$ and overlap $[\m{Q}^{(n)}_{\v{a}}]_{rr}$:
\begin{align}
\hat{q}^{(n)}_r &= \frac{\rho}{\tau_n+V/(\prod_{k\neq n}I_k)} \prod_{k \neq n} [\m{Q}^{(k)}_{\v{a}}]_{rr}, \label{eq:rep_qhat} \\
[\m{Q}^{(n)}_{\v{a}}]_{rr} &= \E_{a_0, \xi} \Big[ \big( \E[a \mid a_0 + (\hat{q}^{(n)}_r)^{-1/2}\xi] \big)^2 \Big], \label{eq:rep_q}
\end{align}
where $a_0$ is drawn from the mode-$n$, rank-$r$ prior, and the inner expectation is the corresponding scalar-channel posterior mean.
\begin{proposition}[SE--RS Correspondence]
\label{prop:equivalence}
At fixed rank and known, matched hyperparameters, under the dense-limit scaling and RS ansatz, the fixed-point equations of the formal SE~\eqref{eq:se_lambda}--\eqref{eq:se_q_ard} agree with the RS stationarity equations~\eqref{eq:rep_qhat}--\eqref{eq:rep_q} via $[\m{\Gamma}^{(n)}]_{rr} = \hat{q}^{(n)}_r$.
\end{proposition}
\begin{proof}[Proof Sketch]
Taking the $(r,r)$ entry of the SE precision update~\eqref{eq:se_lambda} gives exactly the right-hand side of the replica stationarity equation~\eqref{eq:rep_qhat}, hence $[\m{\Gamma}^{(n)}]_{rr}=\hat{q}^{(n)}_r$ at a common fixed point.
After rescaling, the corresponding SE field is the scalar channel $a_0+([\m{\Gamma}^{(n)}]_{rr})^{-1/2}\xi$, which is identical to the replica channel $a_0+(\hat q_r^{(n)})^{-1/2}\xi$ under this equality.
Consequently, the replica overlap update~\eqref{eq:rep_q} is the diagonal scalar form of the SE denoising update~\eqref{eq:se_q}.
\end{proof}
Algorithm~\ref{alg:apd_se} in Appendix~\ref{sec:apd_se_replica} gives the SE recursion, and Appendix~\ref{sec:app_replica_proof} derives the fixed-point correspondence from the RS stationarity equations.

\subsection{EM Hyperparameter Learning}
The EM updates use AMP posterior moments as plug-in empirical-Bayes approximations, following the parameter-learning principle used in EM-AMP methods~\cite{kamilov2012approximate,vila2013expectation}.
The resulting M-step updates are
\begin{align}
\lambda^{\mathrm{new}}_r &= \frac{\sum_{n=1}^N I_n}{\sum_{n=1}^N \sum_{i_n=1}^{I_n} \big( (\hat{a}^{(n)}_{i_n,r})^2 + [\m{\Sigma}^{(n)}_{i_n}]_{rr} \big)}, \label{eq:em_lambda} \\
(v^w)^{\mathrm{new}}
&= \frac{1}{\|\ten{O}\|_1}\Big(
\|\ten{Y}\|_F^2
-2\mathrm{vec}(\ten{Y})^{\T}\mathrm{vec}(\hat{\ten{Z}}) \notag\\
&\quad+\mathrm{vec}(\ten{O})^{\T}
\s{K}(\m{B}^{(1)},\ldots,\m{B}^{(N)})
\v{1}_{R^2}\Big), \label{eq:em_vw}
\end{align}
where $\m{B}^{(n)}$ stacks $\mathrm{vec}(\hat{\v{a}}^{(n)\T}_{i_n}\hat{\v{a}}^{(n)}_{i_n} + \m{\Sigma}^{(n)}_{i_n})$, and $\s{K}(\cdot)$ denotes the row-wise Kronecker contraction that computes $\E[z_{\v{i}}^2]$ for each tensor entry.

Equation~\eqref{eq:em_lambda} sets each ARD precision inversely proportional to the posterior energy of the corresponding component across all modes.
A component with little posterior energy therefore receives a large precision, which strengthens its shrinkage and makes it a candidate for pruning.
Equation~\eqref{eq:em_vw} averages the posterior expected squared residual over observed entries, combining $y_{\v{i}}^2-2y_{\v{i}}\E[z_{\v{i}}]+\E[z_{\v{i}}^2]$ rather than using only the squared residual of the posterior mean.
It therefore attributes uncertainty in the reconstructed tensor to the residual noise estimate instead of treating $\hat{\ten{Z}}$ as exact.
The same posterior moments provide approximate predictive variances for missing entries.

To convert ARD shrinkage into an explicit rank reduction, we monitor the concatenated factor-column energy $e_r(t)=\sum_{n=1}^N\|\hat{\m{A}}^{(n)}_{:,r}(t)\|_2^2$.
Component $r$ is pruned when $e_r(t)<\alpha_{\mathrm{prune}}\max_s e_s(t)$ for the predefined pruning threshold $\alpha_{\mathrm{prune}}$.
After pruning, the corresponding columns of all factor means and covariance blocks are removed, and subsequent EM updates run with the reduced rank.
Each pruning step can therefore be viewed as initializing a lower-rank model with the retained posterior moments of the preceding higher-rank model.

\subsection{Computational Complexity}
For a sparse edge-list implementation with active rank $R$, the overall time per CP-RAMP iteration is
\begin{equation}
\mathcal{O}\!\left(
N\|\ten{O}\|_1R^2
+N(N-1)\|\ten{O}\|_1R
+\Bigl(\sum_{n=1}^N I_n\Bigr)R^3
\right).
\label{eq:main_complexity_time}
\end{equation}
With observed-entry moments accumulated in bounded chunks, the corresponding storage complexity is
\begin{equation}
\mathcal{O}\!\left(
\Bigl(\sum_{n=1}^N I_n\Bigr)R^2+N\|\ten{O}\|_1
\right),
\label{eq:main_complexity_memory}
\end{equation}
excluding optional materialization of the full reconstructed tensor.
For fixed tensor order, fully Bayesian CP factorization (FBCP) has comparable leading per-iteration cost: both methods accumulate row second moments and solve dense $R\times R$ systems.
Fewer iterations contribute to the observed speedup: on the fourth-order benchmark in Table~\ref{tab:new_synthetic_benchmarks}, CP-RAMP averaged 13.6--17.8 iterations across observation rates versus 64.1--81.6 for FBCP, under their respective stopping rules.

\section{Experimental Results}
\begin{table*}[!t]
\centering
\small
\renewcommand{\arraystretch}{1.08}
\setlength{\tabcolsep}{2pt}
\begin{minipage}[t]{0.43\textwidth}
\centering
\textbf{(a) Complete third-order tensors}\par\smallskip
\begin{tabular}{@{}lccc@{}}
\toprule
Tensor Shape & CP-RAMP & PCPD-GH & Bayes-AMP \\
\midrule
$30 \times 30 \times 30$ & $-27.81/0.027$ & $-27.86/1.07$ & $-27.87/0.22$ \\
$40 \times 40 \times 40$ & $-30.20/0.026$ & $-30.36/1.98$ & $-30.37/0.30$ \\
$50 \times 50 \times 50$ & $-32.09/0.056$ & $-32.24/3.98$ & $-30.04/0.55$ \\
$60 \times 60 \times 60$ & $-33.69/0.121$ & $-33.75/7.66$ & $-28.84/0.90$ \\
\bottomrule
\end{tabular}
\end{minipage}
\hfill
\begin{minipage}[t]{0.55\textwidth}
\centering
\textbf{(b) Fourth-order tensor completion}\par\smallskip
\begin{tabular}{@{}lcccc@{}}
\toprule
Obs. Ratio & CP-RAMP & FBCP & CP-ALS & TC-AMP \\
\midrule
0.1 & $-32.46/2.44$ & $-31.82/38.92$ & $-22.27/27.09$ & $-4.24/14.76$ \\
0.2 & $-35.47/3.39$ & $-34.57/41.92$ & $-35.47/4.18$ & $-9.61/10.66$ \\
0.3 & $-37.12/6.97$ & $-35.52/47.92$ & $-34.11/2.65$ & $-12.93/22.45$ \\
0.5 & $-39.31/10.89$ & $-37.72/61.43$ & $-36.32/1.44$ & $-16.33/11.48$ \\
\bottomrule
\end{tabular}
\end{minipage}
\caption{Additional synthetic benchmarks at 10~dB SNR. Each entry reports mean full-tensor NRMSE (dB)/mean total wall-clock time (s) over 10 trials. CP-RAMP, PCPD-GH, and FBCP learn the effective rank. Bayes-AMP receives the true rank and noise variance, while CP-ALS and TC-AMP receive the true rank. All reported wall-clock times are single-threaded reference-implementation measurements including initialization, preprocessing, and output materialization.}
\label{tab:new_synthetic_benchmarks}
\end{table*}

We evaluate CP-RAMP on synthetic data, Guangzhou traffic-speed imputation~\cite{chen2018guangzhoutraffic}, benchmark image inpainting, and MovieLens100K recommendation~\cite{harper2015movielens,grouplens1998movielens100k}.
The missing-data baselines are VI-based FBCP~\cite{zhao2015bayesian}, weighted CP alternating least squares (CP-ALS)~\cite{kolda2009tensor,acar2011scalable}, and unfolding-based TC-AMP~\cite{li2016approximate}.
For complete tensors, we additionally compare with generalized-hyperbolic probabilistic CPD (PCPD-GH)~\cite{cheng2022towards} and Bayes-AMP, the Bayesian tensor AMP implementation of~\citet{kadmon2018statistical}.
The comparison focuses on general real-valued CPD with missing entries.
TeG-AMP is not included in the empirical comparison because it remains a preprint and, to our knowledge, no public implementation is available~\cite{li2025tensor}.

FBCP is the closest VI baseline using the same Gaussian-ARD factor-prior family, which helps separate the inference mechanism from the prior choice.
The generalized-hyperbolic method of~\cite{cheng2022towards} assumes complete tensors and is therefore not included in the missing-data comparisons, while the method of~\cite{yang2025bayesian} specializes Bayesian completion to nonnegative factors.

\subsection{Experimental Results of Synthetic Data}
\subsubsection{Comparison with Baselines.}
Performance is measured by normalized root mean squared error (NRMSE), defined as $\text{NRMSE} = 20\log_{10}(\|\hat{\ten{Z}} - \ten{Z}\|_F / \|\ten{Z}\|_F)$.
Across the cubic tensors over mode dimension, rank, and observation ratio, CP-RAMP and FBCP have similar NRMSE, but CP-RAMP is consistently faster.%
{} Appendix~\ref{sec:app_experiments} gives the setup, variability across trials, rank-recovery rates, and additional benchmarks.

Table~\ref{tab:new_synthetic_benchmarks} reports ten-trial means. On complete rank-5 cubes, CP-RAMP is within $0.05$--$0.16$~dB of PCPD-GH and $40.2$--$75.5\times$ faster. It is $7.4$--$11.6\times$ faster than Bayes-AMP, whose error varies across trials at sizes 50 and 60 despite using the true rank and noise variance.
On $20\times30\times40\times50$ rank-5 tensors at observation ratios 0.1--0.5, CP-RAMP improves on FBCP by $0.65$--$1.60$~dB and is $5.6$--$15.9\times$ faster. With both baselines given the true rank, weighted CP-ALS matches CP-RAMP at 0.2 but varies widely at the other observation ratios, while TC-AMP is consistently less accurate.

We compare mean time to $-20$~dB NRMSE to account for different stopping rules.
On $100^3$ rank-20 tensors (20\% observed, 10~dB SNR), CP-RAMP and FBCP both reached the target in all 10 paired trials from initial rank 50, averaging 4.75 and 15.89~s, respectively, while TC-AMP never reached it.
In a separate comparison starting at rank 100, CP-RAMP and CP-GAMP reach the same target in all 10 paired trials, averaging 13.00 and 92.92~s, respectively.
At 20\% observation in the fourth-order setting, CP-RAMP, oracle CP-ALS and FBCP reach $-20$~dB in 1.17, 2.80 and 11.20~s, respectively.

\begin{figure}[!t]
    \centering
    \includegraphics[width=\columnwidth]{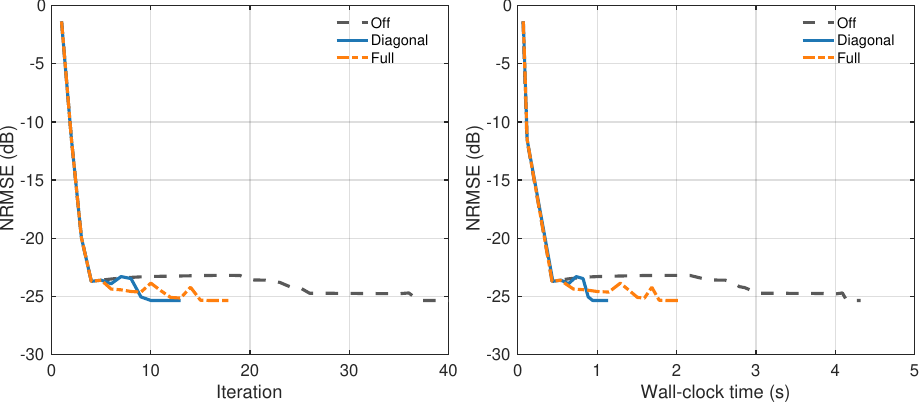}
    \caption{Onsager ablation at 10~dB SNR on $60 \times 60 \times 60$ tensors with true rank 10, initial rank 60, and observation ratio 0.3. Curves show one paired trial with the reaction off, diagonal, or full; the text reports results over all 10 trials.}
    \label{fig:computational_ablation}
\end{figure}

\subsubsection{Ablation Study.}
Figure~\ref{fig:computational_ablation} evaluates how the Onsager reaction structure changes reconstruction and convergence.
The diagonal and full reactions both attain a mean NRMSE of $-25.44 \pm 0.16$~dB, where the value after $\pm$ is the standard deviation over 10 trials, and recover the true rank in all trials.
The diagonal reaction requires 21.5 iterations and 1.96~s on average, compared with 42.8 iterations and 5.50~s for the full reaction.
Turning off the reaction gives $-23.00 \pm 2.17$~dB, requires 251.8 iterations and 34.59~s, and reduces exact rank recovery to 30\%.

\begin{table*}[!t]
\centering
\small
\renewcommand{\arraystretch}{1.05}
\setlength{\tabcolsep}{3.5pt}
\begin{tabular}{lcccccccccccc}
\toprule
\multirow{2}{*}{Obs. Ratio} & \multicolumn{4}{c}{CP-RAMP} & \multicolumn{4}{c}{FBCP} & \multicolumn{4}{c}{TC-AMP} \\
\cmidrule(lr){2-5} \cmidrule(lr){6-9} \cmidrule(lr){10-13}
& A $\downarrow$ & O $\downarrow$ & M $\downarrow$ & T $\downarrow$ & A $\downarrow$ & O $\downarrow$ & M $\downarrow$ & T $\downarrow$ & A $\downarrow$ & O $\downarrow$ & M $\downarrow$ & T $\downarrow$ \\
\midrule
0.5    & -20.33 &	-20.49 &	-20.18 &	\textbf{14.05} &	\textbf{-20.34} &	-20.47 &	\textbf{-20.21}	& 34.65 &	-19.98 &	\textbf{-22.19} &	-18.53 &	217.87\\
0.4    & \textbf{-20.24} &	{-20.48} &	-20.08 &	\textbf{13.80} &	-20.21	& -20.37	& \textbf{-20.10} &	31.94 & -17.86 & \textbf{-22.23} &	-16.81 &	825.98\\
0.3    & \textbf{-20.12} &	{-20.50} &	\textbf{-19.97} &	\textbf{12.90} &	-19.99 &	-20.20 &	-19.91 &	27.21 &	-16.79 &	\textbf{-22.32} &	-15.62 &	887.03\\
0.2    & \textbf{-19.79} &	\textbf{-20.52} &	-19.63 &	\textbf{16.05} &	-19.78 &	-20.04 &	\textbf{-19.72} &	29.75 &	-13.65 &	-13.83 &	-13.61 &	662.69\\
0.1    & -18.88 &	\textbf{-20.68} &	-18.72 &	\textbf{19.15} &	\textbf{-19.38} &	-19.75 &	\textbf{-19.34} &	22.68 &	-8.64 &	-9.04 &	-8.60 &	433.24\\
\bottomrule
\end{tabular}
\caption{Traffic data imputation at 10~dB SNR. ``A'', ``O'', and ``M'' denote NRMSE (dB) over all nonzero entries, observed nonzero entries, and missing nonzero entries, respectively. ``T'' denotes wall-clock time (s).
Best results are shown in bold.}
\label{tab:res_traf}
\end{table*}

\subsubsection{Empirical Assessment of State Evolution.}
\begin{figure}[!t]
    \centering
    \includegraphics[width=0.36\textwidth]{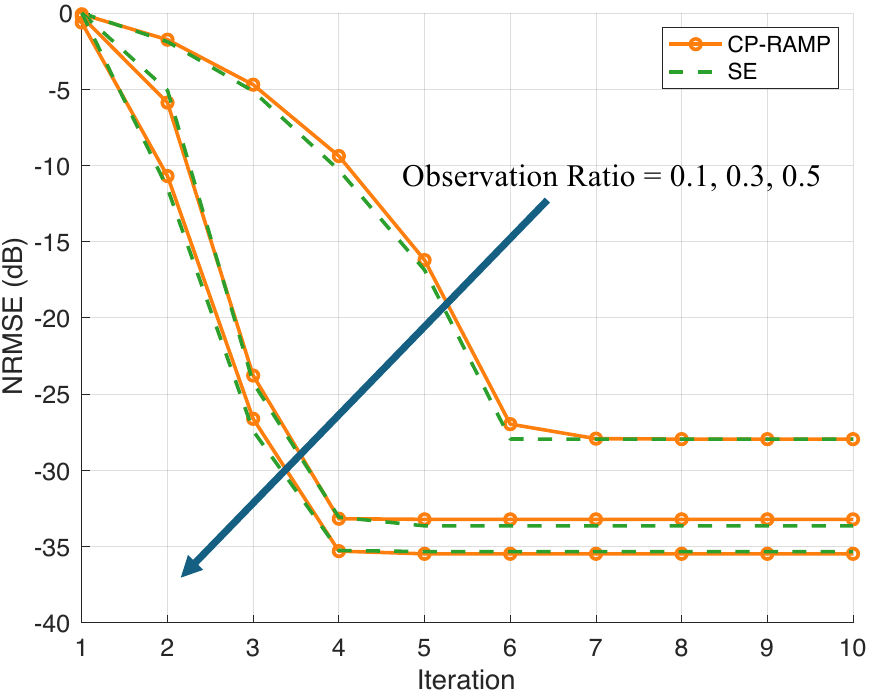}
    \caption{Empirical comparison with the state evolution for $100\times100\times100$ rank-5 tensor reconstruction at 10 dB SNR.
    Solid lines denote empirical CP-RAMP trajectories, while dashed lines represent the SE predictions.
    Curves correspond to observation ratios $\rho \in \{0.1, 0.3, 0.5\}$.
    Hyperparameters are fixed to ground-truth values, and both curves use the matched Gaussian side-channel initialization $\m{Q}_{\v{a}}^{(n)}(0)=q_0\m{I}_R$ with $q_0=2\times10^{-2}$.}
    \label{fig:se_validation}
\end{figure}

Figure~\ref{fig:se_validation} compares CP-RAMP with SE~\eqref{eq:se_V}--\eqref{eq:se_q_ard} at fixed SNR (10~dB), using the true rank, noise variance, and prior precisions. Since zero overlap is an SE fixed point, both start from a matched Gaussian side channel with $q_0=0.02$.

In Figure~\ref{fig:se_validation}, the SE predictions follow the informative empirical trajectories at all three observation ratios.
As $\rho$ increases from $0.1$ to $0.5$, the asymptotic NRMSE decreases from approximately $-27$~dB to $-35$~dB.
In a separate 20-trial, 300-iteration scan over mode dimension at $\rho=0.3$, we use a matched initializer with $q_0=2\times10^{-2}$.
With noise and prior fixed, the mean absolute endpoint gap is 0.58, 0.43, and 0.38~dB at mode dimensions 50, 100, and 150, respectively.
All runs recover, although several exhibit delayed transitions and the latest crosses $-10$~dB at iteration 273.
Appendix~\ref{sec:apd_se_scaling} reports error bands and compares matched and random initializations.

In a separate $100^3$ test with matched initialization ($q_0=0.02$, $\rho=0.3$, $\tau_n=0.002$), we fixed the rank at 5 and the prior at its generating value. Only the noise variance was learned, and each SE step used CP-RAMP's noise estimate for that iteration.
The mean absolute NRMSE gap at iteration 100 was 0.43~dB over 10 trials, but empirical recovery lagged the plug-in prediction on average.

\subsection{Experimental Results of Real-World Applications}

\subsubsection{Traffic Data Imputation.}
The Guangzhou traffic-speed data~\cite{chen2018guangzhoutraffic} form a $214\times61\times144$ tensor ($\text{road segment}\times\text{day}\times\text{time of day}$) with a nonzero-entry fraction of 0.9871~\cite{chen2018spatial,chen2019bayesian}.

Table \ref{tab:res_traf} shows that CP-RAMP has NRMSE close to FBCP across observation ratios and lower NRMSE than TC-AMP, and it also has the shortest wall-clock time in all settings, which is consistent with the synthetic-data results.

\subsubsection{Image Inpainting.}
We evaluate the three methods on the seven benchmark images used by FBCP~\cite{zhao2015bayesian}, at observation ratio 0.3 and 10 dB SNR.
Table~\ref{tab:res_images} shows inpainting error and wall-clock time.
CP-RAMP obtains the lowest NRMSE on six of the seven images, while FBCP is lower on Baboon by 0.02 dB.
CP-RAMP is also fastest on six images, while TC-AMP is 1.58 seconds faster on Facade.

\begin{table}[!h]
\centering
\small
\renewcommand{\arraystretch}{1.05}
\setlength{\tabcolsep}{2.1pt}
\begin{tabular}{@{}lcccccc@{}}
\toprule
\multirow{2}{*}{Image} & \multicolumn{2}{c}{CP-RAMP} & \multicolumn{2}{c}{FBCP} & \multicolumn{2}{c}{TC-AMP} \\
\cmidrule(lr){2-3} \cmidrule(lr){4-5} \cmidrule(lr){6-7}
& A $\downarrow$ & T $\downarrow$ & A $\downarrow$ & T $\downarrow$ & A $\downarrow$ & T $\downarrow$ \\
\midrule
Airplane & \textbf{-21.00} & \textbf{20.26} & -20.77 & 207.04 & -14.57 & 34.95 \\
Baboon   & -15.26 & \textbf{24.04} & \textbf{-15.28} & 263.45 & -13.83 & 34.19 \\
Barbara  & \textbf{-16.86} & \textbf{19.13} & -16.69 & 183.66 & -14.98 & 34.99 \\
Facade   & \textbf{-21.80} & 10.90 & -21.75 & 140.65 & -19.36 & \textbf{9.32} \\
House    & \textbf{-20.39} & \textbf{17.50} & -19.91 & 214.65 & -18.75 & 19.65 \\
Peppers  & \textbf{-15.73} & \textbf{28.73} & -15.72 & 190.01 & -14.21 & 53.29 \\
Sailboat & \textbf{-16.33} & \textbf{14.12} & -16.28 & 168.65 & -14.15 & 34.23 \\
\bottomrule
\end{tabular}
\caption{Image inpainting at 10~dB SNR and observation ratio 0.3.
``A'' denotes NRMSE (dB) measured over all pixels, and ``T'' denotes wall-clock time (s).
Best results are shown in bold.}
\label{tab:res_images}
\end{table}

\subsubsection{Movie Recommendation.}
We represent MovieLens100K~\cite{harper2015movielens,grouplens1998movielens100k} as a $943\times1682$ user--movie matrix.
Its available-entry fraction is 0.063.
For each training ratio, we sample that fraction of the available nonzero ratings and hold out the remainder. NRMSE is computed only on held-out ratings.
No artificial noise is added.
In this matrix setting, TC-AMP reduces to BiG-AMP and estimates the matrix rank.

CP-RAMP achieves the lowest held-out NRMSE across the tested training fractions.
With 90\% of available ratings used for training, held-out NRMSE is $-17.22$~dB for CP-RAMP, $-13.76$~dB for FBCP, and $-12.85$~dB for TC-AMP.%
{} Appendix~\ref{sec:apd_res_ml} gives the other training fractions and a visualization of the predicted ratings.
\section{Conclusion}
We introduced CP-RAMP for noisy, asymmetric CP completion with unknown noise variance and effective rank.
It combines masked row-wise fields, Onsager correction, Gaussian-ARD empirical-Bayes learning, and component pruning.
Across synthetic and real data, CP-RAMP is competitive in reconstruction accuracy and wall-clock time with representative variational Bayesian and message-passing baselines.
The Onsager ablation supports the lower-cost diagonal reaction used in the larger tests.
The SE--RS correspondence concerns formal fixed points at fixed rank and known, matched hyperparameters.
Future work includes richer priors, convergence diagnostics, adaptive-dynamics theory, model mismatch, and non-Gaussian channels.

\bibliography{ref}
\clearpage
\onecolumn
\appendix
\setcounter{secnumdepth}{2}
\numberwithin{equation}{section}
\counterwithin{figure}{section}
\counterwithin{table}{section}
\counterwithin{algorithm}{section}
\raggedbottom
\makeatletter
\let\appendixoutline@section\@empty
\let\appendixoutline@subsection\@empty
\renewcommand*{\addcontentsline}[3]{%
  \ifcsname appendixoutline@#2\endcsname
    \AppendixContentsWriter{#1}{#2}{#3}%
  \fi}
\begingroup
  \renewcommand{\contentsname}{Appendix Contents}
  \setcounter{tocdepth}{2}
  \setlength{\baselineskip}{14pt}
  \newcommand*{\outlinepage}[1]{%
    \pdfstartlink attr{/Border [0 0 0]} goto page #1 {/Fit}#1\pdfendlink}
  \renewcommand*{\l@section}[2]{%
    \addvspace{.45\baselineskip}%
    \@dottedtocline{1}{0em}{2em}{\bfseries #1}{\bfseries\outlinepage{#2}}}
  \renewcommand*{\l@subsection}[2]{%
    \@dottedtocline{2}{2em}{2.9em}{#1}{\outlinepage{#2}}}
  \tableofcontents
\endgroup
\makeatother
\clearpage

\section{Notation Table}
Key notations used in the main text are summarized in Table \ref{tab:notation}.
\label{app:notation}
\begin{table}[htbp]
\centering
\small
\renewcommand{\arraystretch}{1.05}
\begin{tabularx}{\textwidth}{@{} l l X @{}}
\toprule
\textbf{Symbol} & \textbf{Dimension / Type} & \textbf{Description} \\
\midrule
\multicolumn{3}{@{}l}{\textit{Tensors \& Matrices}} \\
$\ten{Y}, \ten{Z}, \ten{W}$ & $\R^{I_1 \times \cdots \times I_N}$ & Observed tensor, ground-truth low-rank tensor, and additive white Gaussian noise (AWGN) tensor \\
$\ten{O}$ & $\{0,1\}^{I_1 \times \cdots \times I_N}$ & Binary observation mask \\
$\m{A}^{(n)}$ & $\R^{I_n \times R}$ & Factor matrix for mode $n$ ($n=1,\dots,N$) \\
$\m{\Lambda}$ & $\R^{R \times R}$ & Diagonal precision matrix of the automatic relevance determination (ARD) prior, $\m{\Lambda} = \operatorname{diag}(\v{\lambda})$ \\
$\m{S}^{(n)}_{i_n}(t), \m{\Sigma}^{(n)}_{i_n}(t)$ & $\R^{R \times R}$ & Local data precision and posterior covariance for row $i_n$ of mode $n$ at iteration $t$ \\
\addlinespace
\multicolumn{3}{@{}l}{\textit{Vectors \& Scalars}} \\
$\v{a}^{(n)}_{i_n}$ & $\R^{1 \times R}$ & $i_n$-th row vector of factor matrix $\m{A}^{(n)}$ \\
$\v{b}^{(n)}_{i_n}(t)$ & $\R^{1 \times R}$ & Effective field (posterior natural parameter) for row $i_n$ of mode $n$ at iteration $t$ \\
$\hat{\v{a}}^{(n)}_{i_n}(t)$ & $\R^{1 \times R}$ & Posterior mean estimate of $\v{a}^{(n)}_{i_n}$ at iteration $t$ \\
$\v{\lambda}$ & $\R^{R\times 1}$ & ARD hyperparameters controlling component-wise precision across modes \\
$v^w$ & $\R_{>0}$ & Physical AWGN variance; fixed at each finite system size and allowed to scale with $I$ in the formal sequence \\
$\tau_n$ & $\R_{>0}$ & Mode-normalized noise level, $\tau_n=v^w/I_{\setminus n}$ \\
$R, N$ & $\mathbb{Z}^+$ & CP-rank and tensor order \\
$I$ & $\R_{>0}$ & Geometric mean of the mode dimensions, $I=(\prod_n I_n)^{1/N}$ \\
$I_n$ & $\mathbb{Z}^+$ & Dimension of mode $n$ \\
\addlinespace
\multicolumn{3}{@{}l}{\textit{State Evolution (SE) \& Order Parameters}} \\
$\m{X}_{\v{a}}^{(n)}$ & $\R^{R \times R}$ & Prior second-moment matrix of mode $n$ ($\m{X}_{\v{a}}^{(n)} = \E[\v{a}^\T \v{a}]$) \\
$\m{Q}_{\v{a}}^{(n)}$ & $\R^{R \times R}$ & Macroscopic overlap (estimated second-moment matrix) of mode $n$ \\
$V$ & $\R_{\geq 0}$ & Residual tensor MSE (interference power), $V=X_z-q_z$ \\
$\Delta_{\mathrm{eff}}^{(n)}$ & $\R_{>0}$ & Effective variance entering the mode-$n$ SE channel \\
$\m{\Gamma}^{(n)}$ & $\R^{R \times R}$ & Effective precision matrix governing SE dynamics for mode $n$ \\
$q_z, X_z$ & $\R_{\geq 0}$ & Overlap and prior power for the reconstructed tensor $\ten{Z}$ \\
\addlinespace
\multicolumn{3}{@{}l}{\textit{Functions \& Operators}} \\
$\f{q}(\v{a}; \v{b}, \m{S}, p)$ & Density & Approximate posterior probability density function (PDF) given local fields and prior $p$ \\
$\f{\v{f}}(\v{b}, \m{S}; p), \f{\m{G}}(\v{b}, \m{S}; p)$ & $\R^{1\times R}, \R^{R\times R}$ & Denoiser functions returning posterior mean and covariance \\
$\llbracket \cdot \rrbracket, \circ$ & -- & Kruskal operator and vector outer product \\
$\odot, \bigodot$ & -- & Binary and indexed Hadamard products \\
$\m{\Omega}^{(n)}_{i_n}(t)$ & $\R^{R\times R}$ & Onsager reaction matrix for mode $n$ at iteration $t$ \\
\bottomrule
\end{tabularx}
\caption{Summary of key mathematical notations used throughout the paper.
Macros such as $\ten{\cdot}$, $\m{\cdot}$, $\v{\cdot}$, and $\f{\cdot}$ follow the definitions in the main text.}
\label{tab:notation}
\end{table}
\section{Derivation of CP Decomposition via Row-Wise Approximate Message Passing (CP-RAMP)}
\label{sec:app_amp_derivation}
\subsection{Detailed Derivation}
For a canonical polyadic decomposition (CPD) model, we derive CP-RAMP from loopy belief propagation using row-wise approximate message passing (AMP)~\cite{kschischang2001factor,frey1997revolution}.
\begin{equation}
    z_{i_1, i_2, \dots, i_N}=\left< \v{a}_{i_1}^{(1)}, \v{a}_{i_2}^{(2)}, \dots, \v{a}_{i_N}^{(N)} \right>, \label{eq:apd_model}
\end{equation}
where $\ten{Z}\in\R^{I_1\times\cdots\times I_N}$ has CP-rank $R$, $\m{A}^{(n)}\in\R^{I_n\times R}$ is its mode-$n$ factor matrix, and $\v{a}_{i_n}^{(n)}\in\R^{1\times R}$ is row $i_n$ of $\m{A}^{(n)}$.
For each observed entry, $y_{\v{i}}=z_{\v{i}}+w_{\v{i}}$ with $w_{\v{i}}\sim\N(0,v^w)$ in the finite-dimensional model.
The corresponding messages are as follows.
Factor nodes correspond to tensor entries, variable nodes correspond to factor rows, and messages pass in both directions.
We write the entry index $(i_1,\ldots,i_N)$ as $\v{i}$.
At iteration $t$,
\begin{align}
    &m^t_{{\v{i}}\to i_n}(\v{a}^{(n)}_{i_n}) = \int p(y_{\v{i}}\vert \{\v{a}_{i_n}^{(n)}\}^N_{n=1}, v^w)\cdot \prod_{k\neq n} \left( m^{t}_{i_k \to \v{i}}(\v{a}^{(k)}_{i_k}) \mathrm{d}\v{a}^{(k)}_{i_k} \right), \label{eq:apd_MP_f2v} \\
    &m^{t+1}_{i_n \to {\v{i}}}(\v{a}^{(n)}_{i_n}) = {p}(\v{a}^{(n)}_{i_n}) \cdot \prod_{\v{j}=\s{F}(\v{a}^{(n)}_{i_n})\setminus \v{i}} m^t_{\v{j}\to i_n}(\v{a}^{(n)}_{i_n}), \label{eq:apd_MP_v2f}
\end{align}
where $\s{V}(\v{i})\setminus i_n$ contains the $N-1$ variable-node neighbors of factor $\v{i}$ other than $\v{a}^{(n)}_{i_n}$, and $\s{F}(\v{a}^{(n)}_{i_n})\setminus\v{i}$ contains the neighboring factors of $\v{a}^{(n)}_{i_n}$ other than $\v{i}$.
For the formal dense limit, allow the same physical variance to depend on system size, $v^w=v^w(I)$, and suppress this dependence below.
Set $I_{\setminus n}=\prod_{k\neq n}I_k$ and $I=(\prod_n I_n)^{1/N}$, and assume that $\tau_n=v^w/I_{\setminus n}$ remains finite and positive so that local fields remain $\mathcal{O}(1)$.
Substituting \eqref{eq:apd_MP_f2v} into \eqref{eq:apd_MP_v2f} gives
\begin{align}
    \prod_{\v{j}=\s{F}(\v{a}^{(n)}_{i_n})\setminus \v{i}} m^t_{\v{j}\to i_n}(\v{a}^{(n)}_{i_n}) \propto &\ \int \exp\left( -\frac{\sum_{\v{j}=\s{F}(\v{a}^{(n)}_{i_n})\setminus \v{i}} (y_{\v{j}}-\v{a}^{(n)}_{i_n} \v{a}^{(\setminus n)\T}_{\setminus i_n})^2 }{2I_{\setminus n}\tau_n} \right) \cdot \notag \\
    &\ \prod_{\v{j}=\s{F}(\v{a}^{(n)}_{i_n})\setminus \v{i}} \prod_{k\neq n} \left( m^{t}_{i_k \to \v{j}}(\v{a}^{(k)}_{i_k}) \mathrm{d}\v{a}^{(k)}_{i_k} \right), \label{eq:prod_prior}
\end{align}
where $\v{a}^{(\setminus n)}_{\setminus i_n} = \v{a}^{(1)}_{i_1}\odot \cdots \odot\v{a}^{(n-1)}_{i_{n-1}}\odot\v{a}^{(n+1)}_{i_{n+1}}\odot \cdots \odot\v{a}^{(N)}_{i_N}$.
Define
$\zeta:=\sum_{\v{j}=\s{F}(\v{a}^{(n)}_{i_n})\setminus \v{i}}\frac{ \big(y_{\v{j}}-\v{a}^{(n)}_{i_n} \v{a}^{(\setminus n)\T}_{\setminus i_n}\big)^2 }{2I_{\setminus n}\tau_n}$.
Conditional on the target row and under the cavity assumptions of weakly dependent incoming messages and negligible short-loop correlations, we approximate this aggregate field as Gaussian~\cite{kadmon2018statistical,mezard2009information}.
Its mean and variance are
\begin{align}
    \bar{\zeta} := \frac{1}{2I_{\setminus n}\tau_n} \sum_{\v{j}=\s{F}(\v{a}^{(n)}_{i_n})\setminus \v{i}} \left( y^2_{\v{j}}-2y_{\v{j}} \v{a}^{(n)}_{i_n} \E\Big[\v{a}^{(\setminus n)\T}_{\setminus i_n}\Big] + \v{a}^{(n)}_{i_n} \E\Big[\v{a}^{(\setminus n)\T}_{\setminus i_n} \v{a}^{(\setminus n)}_{\setminus i_n}\Big] \v{a}^{(n)\T}_{i_n} \right)
\end{align}
and
\begin{align}
    v^\zeta = \frac{1}{I_{\setminus n}^2\tau_n^2} \sum_{\v{j}=\s{F}(\v{a}^{(n)}_{i_n})\setminus \v{i}} \Bigg\lbrace &y^2_{\v{j}}\v{a}^{(n)}_{i_n} \Bigg(\E\Big[\v{a}^{(\setminus n)\T}_{\setminus i_n} \v{a}^{(\setminus n)}_{\setminus i_n}\Big] - \E\Big[\v{a}^{(\setminus n)\T}_{\setminus i_n}\Big] \E\Big[\v{a}^{(\setminus n)}_{\setminus i_n}\Big]\Bigg)\v{a}^{(n)\T}_{i_n} \notag \\
    &-y_{\v{j}}\bigg[ \E\Big[\big(\v{a}^{(n)}_{i_n}\v{a}^{(\setminus n)\T}_{\setminus i_n}\big)^3\Big] - \E\Big[\v{a}^{(n)}_{i_n}\v{a}^{(\setminus n)\T}_{\setminus i_n}\Big]\E\Big[\big(\v{a}^{(n)}_{i_n}\v{a}^{(\setminus n)\T}_{\setminus i_n}\big)^2\Big]\bigg] \notag \\
    &+\frac{1}{4}\bigg[ \E\Big[\big(\v{a}^{(n)}_{i_n}\v{a}^{(\setminus n)\T}_{\setminus i_n}\big)^4\Big] - \E\Big[\big(\v{a}^{(n)}_{i_n} \v{a}^{(\setminus n)\T}_{\setminus i_n}\big)^2\Big]^2 \bigg] \Bigg\rbrace. \label{eq:apd_var_z}
\end{align}
Since the second and third terms in Equation \eqref{eq:apd_var_z} are $\mathcal{O}(I^{-(N-1)/2})$ and $\mathcal{O}(I^{-(N-1)})$, respectively, we drop them at leading order for $N \ge 2$ and obtain
\begin{align}
    v^\zeta\approx \frac{1}{I_{\setminus n}^2\tau_n^2}\sum_{\v{j}=\s{F}(\v{a}^{(n)}_{i_n})\setminus \v{i}} y^2_{\v{j}} \v{a}^{(n)}_{i_n} \left( \E\Big[\v{a}^{(\setminus n)\T}_{\setminus i_n} \v{a}^{(\setminus n)}_{\setminus i_n}\Big] - \E\Big[\v{a}^{(\setminus n)\T}_{\setminus i_n}\Big] \E\Big[\v{a}^{(\setminus n)}_{\setminus i_n}\Big] \right)\v{a}^{(n)\T}_{i_n}.
\end{align}
Under this conditional Gaussian approximation, we take $\zeta \sim \N(\bar{\zeta},v^\zeta)$ and rewrite Equation \eqref{eq:prod_prior} as an expectation with respect to $\zeta$:
\begin{align}
     \prod_{\v{j}=\s{F}(\v{a}^{(n)}_{i_n})\setminus \v{i}} m^t_{\v{j}\to i_n}(\v{a}^{(n)}_{i_n}) &\ \propto \frac{1}{\sqrt{2\pi v^\zeta}} \int \exp(-\zeta)\exp(-\frac{(\zeta-\bar{\zeta})^2}{2v^\zeta})\,\mathrm{d}\zeta \notag \\
     &\ =\exp(-\bar{\zeta}+\frac{v^\zeta}{2}). \label{eq:apd_prod_z}
\end{align}
Let $\hat{\v{a}}^{(\setminus n)}_{\setminus i_n \to {\v{i}}}(t)$ and $\m{\Sigma}^{(\setminus n)}_{\setminus i_n \to {\v{i}}}(t)$ denote the mean and covariance of $\v{a}^{(\setminus n)}_{\setminus i_n}$ under $\prod_{k\neq n}m^{t}_{i_k \to {\v{i}}}(\v{a}^{(k)}_{i_k})$.
Equation \eqref{eq:apd_prod_z} becomes
\begin{equation}
     \prod_{\v{j}=\s{F}(\v{a}^{(n)}_{i_n})\setminus \v{i}} m^t_{\v{j}\to i_n}(\v{a}^{(n)}_{i_n}) \propto \exp\left(-\frac{1}{2} \v{a}^{(n)}_{i_n} \m{S}^{(n)}_{i_n\to {\v{i}}}(t)\v{a}^{(n)\T}_{i_n}+\v{a}^{(n)}_{i_n}\v{b}^{(n)\T}_{i_n\to {\v{i}}}(t)\right) \label{eq:apd_prod_result}
\end{equation}
where $\v{b}^{(n)}_{i_n\to {\v{i}}}(t)$ and $\m{S}^{(n)}_{i_n\to {\v{i}}}(t)$ are defined by
\begin{equation}
    \v{b}^{(n)}_{i_n\to {\v{i}}}(t) := \frac{1}{I_{\setminus n}\tau_n}\sum_{\v{j}=\s{F}(\v{a}^{(n)}_{i_n})\setminus \v{i}} y_{\v{j}}\hat{\v{a}}^{(\setminus n)}_{\setminus i_n\to\v{j}}(t) \label{eq:apd_b_v2f}
\end{equation}
and
\begin{equation}
    \m{S}^{(n)}_{i_n\to {\v{i}}}(t) := \frac{1}{I_{\setminus n}\tau_n}\sum_{\v{j}=\s{F}(\v{a}^{(n)}_{i_n})\setminus \v{i}} \left( \hat{\v{a}}^{(\setminus n)\T}_{\setminus i_n\to\v{j}}(t) \hat{\v{a}}^{(\setminus n)}_{\setminus i_n\to\v{j}}(t) + \m{\Sigma}^{(\setminus n)}_{\setminus i_n \to {\v{j}}}(t)-\frac{y^2_{\v{j}}}{v^w}\m{\Sigma}^{(\setminus n)}_{\setminus i_n \to {\v{j}}}(t) \right), \label{eq:apd_S_v2f}
\end{equation}
respectively.
Combining \eqref{eq:apd_MP_v2f} and \eqref{eq:apd_prod_result} gives
\begin{equation}
    m^{t+1}_{i_n \to {\v{i}}}(\v{a}^{(n)}_{i_n}) \propto {\f{q}}\Big(\v{a}^{(n)}_{i_n}; \v{b}^{(n)}_{i_n\to {\v{i}}}(t), \m{S}^{(n)}_{i_n\to {\v{i}}}(t), {p}\big(\v{a}^{(n)}_{i_n}\big)\Big), \label{eq:apd_MP_simple_v2f}
\end{equation}
where the density ${\f{q}}$ is
\begin{equation}
    {\f{q}}(\v{a}; \v{b}, \m{S}, {p}) \propto \exp\left( -\frac{1}{2}\v{a}\m{S}\v{a}^\T+\v{a}\v{b}^\T + \log\big({p}(\v{a})\big) \right).
\end{equation}
The mean $\hat{\v{a}}^{(n)}_{i_n\to {\v{i}}}(t)$ and covariance $\m{\Sigma}^{(n)}_{i_n \to {\v{i}}}(t)$ are
\begin{equation}
    \hat{\v{a}}^{(n)}_{i_n\to {\v{i}}}(t+1) = \f{\v{f}}\left(\v{b}^{(n)}_{i_n\to {\v{i}}}(t), \m{S}^{(n)}_{i_n\to {\v{i}}}(t); {p}(\v{a}^{(n)}_{i_n})\right) \label{eq:apd_mean_v2f}
\end{equation}
and
\begin{equation}
    \m{\Sigma}^{(n)}_{i_n \to {\v{i}}}(t+1) = \f{\m{G}}\left(\v{b}^{(n)}_{i_n\to {\v{i}}}(t), \m{S}^{(n)}_{i_n\to {\v{i}}}(t); {p}(\v{a}^{(n)}_{i_n})\right), \label{eq:apd_cov_v2f}
\end{equation}
where the functions $ \f{\v{f}}(\cdot, \cdot; {p}): \R^{1\times R}\times\R^{R\times R} \to \R^{1\times R}$ and $\f{\m{G}}: \R^{1\times R}\times\R^{R\times R} \to \R^{R\times R}$ are defined by
\begin{align}
    &\f{\v{f}}(\v{b}, \m{S}; {p}) := \int \v{a} \f{q}(\v{a}; \v{b}, \m{S}, {p}) \mathrm{d}\v{a}, \label{eq:apd_func_f} \\
    &\f{\m{G}}(\v{b}, \m{S}; {p}) := \frac{\partial \f{\v{f}}(\v{b}, \m{S}; {p})}{\partial \v{b}}, \label{eq:apd_func_G}
\end{align}
respectively.
Equations \eqref{eq:apd_b_v2f}, \eqref{eq:apd_S_v2f}, \eqref{eq:apd_mean_v2f}, and \eqref{eq:apd_cov_v2f} require $2N\prod_n I_n$ messages per iteration.
We replace them with the following singly indexed quantities:
\begin{align}
    &\v{b}^{(n)}_{i_n}(t) := \frac{1}{I_{\setminus n}\tau_n}\sum_{\v{j}=\s{F}(\v{a}^{(n)}_{i_n})} y_{\v{j}} \hat{\v{a}}^{(\setminus n)}_{\setminus i_n \to \v{j}}(t), \label{eq:apd_b1_2f} \\
    &\m{S}^{(n)}_{i_n}(t) := \frac{1}{I_{\setminus n}\tau_n}\sum_{\v{j}=\s{F}(\v{a}^{(n)}_{i_n})} \left( \hat{\v{a}}^{(\setminus n)\T}_{\setminus i_n \to \v{j}}(t) \hat{\v{a}}^{(\setminus n)}_{\setminus i_n \to \v{j}}(t) + \m{\Sigma}^{(\setminus n)}_{\setminus i_n \to {\v{j}}}(t) - \frac{y^2_{\v{j}}}{v^w} \m{\Sigma}^{(\setminus n)}_{\setminus i_n \to {\v{j}}}(t) \right), \label{eq:apd_S1_2f} \\
    &\hat{\v{a}}^{(n)}_{i_n}(t+1) := \f{\v{f}}\left(\v{b}^{(n)}_{i_n}(t), \m{S}^{(n)}_{i_n}(t); {p}(\v{a}^{(n)}_{i_n})\right), \label{eq:apd_a} \\
    &\m{\Sigma}^{(n)}_{i_n}(t+1) := \f{\m{G}}\left(\v{b}^{(n)}_{i_n}(t), \m{S}^{(n)}_{i_n}(t); {p}(\v{a}^{(n)}_{i_n})\right), \label{eq:apd_Sigma}
\end{align}
which are independent of factor nodes and satisfy:
\begin{align}
    \v{b}^{(n)}_{i_n\to\v{i}}(t) =&\ \v{b}^{(n)}_{i_n}(t)-\frac{1}{I_{\setminus n}\tau_n}y_{\v{i}}\hat{\v{a}}^{(\setminus n)}_{\setminus i_n\to \v{i}}(t) \notag \\
    =&\ \v{b}^{(n)}_{i_n}(t)+\mathcal{O}(I^{-(N-1)/2}), \\
    \m{S}^{(n)}_{i_n\to \v{i}}(t) =&\ \m{S}^{(n)}_{i_n}(t)-\frac{1}{I_{\setminus n}\tau_n}\bigg( \hat{\v{a}}^{(\setminus n)\T}_{\setminus i_n \to \v{i}}(t) \hat{\v{a}}^{(\setminus n)}_{\setminus i_n \to \v{i}}(t) + \m{\Sigma}^{(\setminus n)}_{\setminus i_n \to {\v{i}}}(t) - \frac{y^2_{\v{i}}}{v^w} \m{\Sigma}^{(\setminus n)}_{\setminus i_n \to {\v{i}}}(t) \bigg) \notag \\
    =&\ \m{S}^{(n)}_{i_n}(t)+\mathcal{O}(I^{-(N-1)}), \label{eq:apd_S_cavity_difference} \\
    \hat{\v{a}}^{(n)}_{i_n\to\v{i}}(t) =&\ \hat{\v{a}}^{(n)}_{i_n}(t)+\mathcal{O}(I^{-(N-1)/2}), \label{eq:apd_ao} \\
    \m{\Sigma}^{(n)}_{i_n\to\v{i}}(t) =&\ \m{\Sigma}^{(n)}_{i_n}(t)+\mathcal{O}(I^{-(N-1)/2}), \label{eq:apd_Sigmao}
\end{align}
The last two relations require $\f{\v{f}}(\v{b},\m{S};p)$ and $\f{\m{G}}(\v{b},\m{S};p)$ to be locally smooth at $(\v{b},\m{S})$.
Under the large-$I$ cavity approximation, the singly indexed variables in \eqref{eq:apd_b1_2f}--\eqref{eq:apd_Sigma} differ from their doubly indexed counterparts by the stated orders.
Their number scales as $4\sum_{n=1}^N I_n$, rather than with the number of variable--factor edges.
\subsubsection{Derivation of the Onsager Correction Term via Taylor Expansion}
The AMP update must account for the difference between cavity messages $\hat{\v{a}}_{\to}$ and full messages $\hat{\v{a}}$.
We obtain the correction by expanding $\f{\v{f}}$ to first order.
Equations \eqref{eq:apd_mean_v2f} and \eqref{eq:apd_a} give the cavity and full means:
\begin{align}
    \hat{\v{a}}^{(n)}_{i_n \to \v{i}}(t) &= \f{\v{f}}\left(\v{b}^{(n)}_{i_n \to \v{i}}(t-1), \m{S}^{(n)}_{i_n \to \v{i}}(t-1); {p}(\v{a}^{(n)}_{i_n})\right), \label{eq:apd_cavity_mean} \\
    \hat{\v{a}}^{(n)}_{i_n}(t) &= \f{\v{f}}\left(\v{b}^{(n)}_{i_n}(t-1), \m{S}^{(n)}_{i_n}(t-1); {p}(\v{a}^{(n)}_{i_n})\right). \label{eq:apd_full_mean}
\end{align}
Note the time-step lag: the mean at iteration $t$ is computed from the fields at iteration $t-1$, which is standard in AMP derivations \cite{matsushita2013low}.
Expand $\f{\v{f}}$ to first order around the full-message parameters $(\v{b}^{(n)}_{i_n}(t-1), \m{S}^{(n)}_{i_n}(t-1))$:
\begin{align}
    \hat{\v{a}}^{(n)}_{i_n \to \v{i}}(t) \approx&\ \f{\v{f}}\left(\v{b}^{(n)}_{i_n}(t-1), \m{S}^{(n)}_{i_n}(t-1); {p}\right) \notag \\
    &+ \frac{\partial \f{\v{f}}}{\partial \v{b}}\Big|_{(\v{b}^{(n)}_{i_n}(t-1), \m{S}^{(n)}_{i_n}(t-1))} \cdot \left( \v{b}^{(n)}_{i_n \to \v{i}}(t-1) - \v{b}^{(n)}_{i_n}(t-1) \right) \notag \\
    &+ \frac{\partial \f{\v{f}}}{\partial \m{S}}\Big|_{(\v{b}^{(n)}_{i_n}(t-1), \m{S}^{(n)}_{i_n}(t-1))} \cdot \left( \m{S}^{(n)}_{i_n \to \v{i}}(t-1) - \m{S}^{(n)}_{i_n}(t-1) \right). \label{eq:apd_taylor_expansion}
\end{align}
We analyze each term:
\begin{enumerate}
    \item \textbf{Zeroth-order term}: By Equation \eqref{eq:apd_full_mean}, this is simply $\hat{\v{a}}^{(n)}_{i_n}(t)$.
    \item \textbf{First-order term in $\v{b}$}: From Equation \eqref{eq:apd_func_G}, we have $\frac{\partial \f{\v{f}}}{\partial \v{b}} = \f{\m{G}} = \m{\Sigma}$.
    Thus:
    \begin{equation}
        \frac{\partial \f{\v{f}}}{\partial \v{b}}\Big|_{(\v{b}^{(n)}_{i_n}(t-1), \m{S}^{(n)}_{i_n}(t-1))} = \m{\Sigma}^{(n)}_{i_n}(t). \label{eq:apd_derivative_b}
    \end{equation}
    \item \textbf{First-order term in $\m{S}$}: From Equation \eqref{eq:apd_S_cavity_difference}, the difference $\m{S}^{(n)}_{i_n \to \v{i}}(t-1) - \m{S}^{(n)}_{i_n}(t-1)$ is $\mathcal{O}(I^{-(N-1)})$.
    Since this is higher order than the $\v{b}$ difference (which is $\mathcal{O}(I^{-(N-1)/2})$), we neglect this term in the large system limit.
\end{enumerate}
Substitution into \eqref{eq:apd_taylor_expansion} gives
\begin{align}
    \hat{\v{a}}^{(n)}_{i_n \to \v{i}}(t) \approx \hat{\v{a}}^{(n)}_{i_n}(t) + \left( \v{b}^{(n)}_{i_n \to \v{i}}(t-1) - \v{b}^{(n)}_{i_n}(t-1) \right)\m{\Sigma}^{(n)}_{i_n}(t). \label{eq:apd_taylor_result}
\end{align}
The cavity field difference from \eqref{eq:apd_b1_2f} is
\begin{equation}
    \v{b}^{(n)}_{i_n}(t-1) - \v{b}^{(n)}_{i_n \to \v{i}}(t-1) = \frac{1}{I_{\setminus n}\tau_n} y_{\v{i}} \hat{\v{a}}^{(\setminus n)}_{\setminus i_n \to \v{i}}(t-1). \label{eq:apd_field_difference}
\end{equation}
Inserting Equation \eqref{eq:apd_field_difference} into Equation \eqref{eq:apd_taylor_result} yields:
\begin{equation}
    \hat{\v{a}}^{(n)}_{i_n \to \v{i}}(t) \approx \hat{\v{a}}^{(n)}_{i_n}(t) - \frac{y_{\v{i}}}{I_{\setminus n}\tau_n}\hat{\v{a}}^{(\setminus n)}_{\setminus i_n \to \v{i}}(t-1)\m{\Sigma}^{(n)}_{i_n}(t). \label{eq:apd_cavity_expansion_final}
\end{equation}
Substitute \eqref{eq:apd_cavity_expansion_final} into the full field update \eqref{eq:apd_b1_2f}.
Its summand contains the Hadamard product of cavity rows from all modes $k\neq n$:
\begin{equation}
    \hat{\v{a}}^{(\setminus n)}_{\setminus i_n \to \v{j}}(t) = \bigodot_{k \neq n} \hat{\v{a}}^{(k)}_{i_k \to \v{j}}(t).
\end{equation}
Expanding one mode at a time and discarding higher-order cross-terms gives
\begin{align}
    \bigodot_{k \neq n} \hat{\v{a}}^{(k)}_{i_k \to \v{j}}(t) \approx \bigodot_{k \neq n} \hat{\v{a}}^{(k)}_{i_k}(t) - \sum_{k \neq n} \left( \delta\hat{\v{a}}^{(k)}_{i_k \to \v{j}}(t) \odot \bigodot_{h \neq n, k} \hat{\v{a}}^{(h)}_{i_h}(t) \right), \label{eq:apd_hadamard_expansion}
\end{align}
where $\delta\hat{\v{a}}^{(k)}_{i_k \to \v{j}}(t) = \hat{\v{a}}^{(k)}_{i_k}(t)-\hat{\v{a}}^{(k)}_{i_k \to \v{j}}(t)$ is given by Equation \eqref{eq:apd_cavity_expansion_final}.
The one-mode Hadamard expansion is detailed in the following subsection.
Substituting Equations \eqref{eq:apd_cavity_expansion_final} and \eqref{eq:apd_hadamard_expansion} into Equation \eqref{eq:apd_b1_2f} produces a reaction term for every observed neighbor.
The first-order cavity expansion contains a factor product at iteration $t-1$ from the inner cavity correction and another at iteration $t$ from the outer field.
Keeping these time indices and the local $y_{\v{j}}^2$ factors gives
\begin{align}
    \v{b}^{(n)}_{i_n}(t) =&\ \frac{1}{v^w}\sum_{\v{j}_{\setminus n}:o_{\v{j}}=1} y_{\v{j}} \hat{\v{a}}^{(\setminus n)}_{\setminus i_n}(t) - \hat{\v{a}}^{(n)}_{i_n}(t-1) \m{\Omega}^{(n)}_{i_n,\mathrm{mix}}(t),  \label{eq:apd_b_corrected}
\end{align}
where $v^w=I_{\setminus n}\tau_n$ and
\begin{align}
    \m{\Omega}^{(n)}_{i_n,\mathrm{mix}}(t)
    =\sum_{\v{j}_{\setminus n}:o_{\v{j}}=1}\sum_{k\neq n}
    \frac{y_{\v{j}}^2}{(v^w)^2}
    \diag\!\left(\bigodot_{h\neq n,k}\hat{\v{a}}^{(h)}_{j_h}(t-1)\right)
    \m{\Sigma}^{(k)}_{j_k}(t)
    \diag\!\left(\bigodot_{h\neq n,k}\hat{\v{a}}^{(h)}_{j_h}(t)\right).
    \label{eq:apd_onsager_coeff}
\end{align}
The observation mask enters through the neighbor set, so the reaction depends on the observed degree of row $i_n$.
In the balanced dense limit, each local summand is $\mathcal{O}(I_{\setminus n}^{-1})$ and the sum over approximately $\rho I_{\setminus n}$ neighbors is $\mathcal{O}(1)$.
Under the formal noise scaling, weak cavity dependence, and self-averaging, the weighted neighbor sum containing $y_{\v{j}}^2/v^w$ concentrates around the corresponding sum with $\E[y_{\v{j}}^2/v^w]=1+o(1)$.
Consequently, the self-averaged mixed-time reaction is
\begin{align}
    \m{\Omega}^{(n)}_{i_n,\mathrm{mix}}(t)
    ={}&\frac{1}{v^w}
    \sum_{\v{j}_{\setminus n}:o_{\v{j}}=1}\sum_{k\neq n}
    \diag\!\left(\bigodot_{h\neq n,k}\hat{\v{a}}^{(h)}_{j_h}(t-1)\right) \notag\\
    &\m{\Sigma}^{(k)}_{j_k}(t)
    \diag\!\left(\bigodot_{h\neq n,k}\hat{\v{a}}^{(h)}_{j_h}(t)\right)+o_p(1).
    \label{eq:apd_onsager_coeff_self_averaged}
\end{align}
This self-averaging step applies only along the formal scaling $v^w(I)=\Theta(I_{\setminus n})$ and is not invoked for the fixed-SNR finite-dimensional algorithm.

The finite-dimensional implementation evaluates a symmetric current-time approximation to~\eqref{eq:apd_onsager_coeff_self_averaged} using the physical variance $v^w$ of the current finite system:
\begin{align}
    \m{\Omega}^{(n)}_{i_n,\mathrm{fin}}(t)
    =\frac{1}{v^w}
    \sum_{\v{j}_{\setminus n}:o_{\v{j}}=1}\sum_{k\neq n}
    \diag\!\left(\bigodot_{h\neq n,k}\hat{\v{a}}^{(h)}_{j_h}(t)\right)
    \m{\Sigma}^{(k)}_{j_k}(t)
    \diag\!\left(\bigodot_{h\neq n,k}\hat{\v{a}}^{(h)}_{j_h}(t)\right).
    \label{eq:apd_onsager_coeff_finite}
\end{align}
This symmetric form is positive semidefinite when the covariance blocks are positive semidefinite and avoids the generally nonsymmetric mixed-time coefficient.
It agrees with~\eqref{eq:apd_onsager_coeff_self_averaged} at a fixed point, but the replacement of the iteration-$(t-1)$ factor product by its iteration-$t$ counterpart is not implied by the large-system order expansion away from a fixed point.
Equation~\eqref{eq:apd_onsager_coeff_finite} is therefore a finite-size stabilization of the formal reaction.
The explicit masked sum makes the correction depend on the observed degree of row $i_n$.
The covariance-dependent terms in~\eqref{eq:apd_S1_2f} are subleading under the formal dense-limit scaling.
More precisely, write the quadratic cavity precision as $\m{S}^{(n)}_{i_n,\mathrm{quad}}=\m{S}^{(n)}_{i_n,0}+\m{R}^{(n)}_{i_n}$.
Under the cavity weak-dependence and self-averaging assumptions, $\m{R}^{(n)}_{i_n}=o_p(1)$.
The leading-order precision is therefore
\begin{equation}
    \m{S}^{(n)}_{i_n,0}(t) = \frac{1}{I_{\setminus n}\tau_n}\sum_{\v{j}=\s{F}(\v{a}^{(n)}_{i_n})} \hat{\v{a}}^{(\setminus n)\T}_{\setminus i_n}(t) \hat{\v{a}}^{(\setminus n)}_{\setminus i_n}(t). \label{eq:apd_S_corrected}
\end{equation}
The formal AMP recursion uses $\m{S}^{(n)}_{i_n}=\m{S}^{(n)}_{i_n,0}$ and omits finite-size terms beyond this order.
Equations \eqref{eq:apd_b_corrected}, \eqref{eq:apd_S_corrected}, \eqref{eq:apd_a}, and \eqref{eq:apd_Sigma} define the leading-order formal recursion.
\subsubsection{Detailed Derivation of the Hadamard Product Expansion}
\label{sec:apd_hadamard}
To derive the Onsager correction term, we need to expand the Hadamard product of cavity messages $\bigodot_{k \neq n} \hat{\v{a}}^{(k)}_{i_k \to \v{j}}(t)$ in terms of full messages.
We provide the complete derivation below.
\paragraph{Step 1: Relationship between Cavity and Full Messages}
Equation \eqref{eq:apd_cavity_expansion_final} writes the cavity message as the full message minus a correction:
\begin{align}
    \hat{\v{a}}^{(k)}_{i_k \to \v{j}}(t) \approx \hat{\v{a}}^{(k)}_{i_k}(t) - \delta\hat{\v{a}}^{(k)}_{i_k \to \v{j}}(t), \label{eq:apd_cavity_full_relation}
\end{align}
where the correction term is
\begin{align}
    \delta\hat{\v{a}}^{(k)}_{i_k \to \v{j}}(t)
    =\frac{y_{\v{j}}}{v^w}
    \hat{\v{a}}^{(\setminus k)}_{\setminus i_k \to \v{j}}(t-1)
    \m{\Sigma}^{(k)}_{i_k}(t). \label{eq:apd_delta_a}
\end{align}
The correction is $\mathcal{O}(I^{-(N-1)/2})$ because $y_{\v{j}}/v^w=\mathcal{O}(I^{-(N-1)/2})$ under the balanced formal scaling.
\paragraph{Step 2: Hadamard Product of Cavity Messages}
The required Hadamard product is
\begin{align}
    \hat{\v{a}}^{(\setminus n)}_{\setminus i_n \to \v{j}}(t) = \bigodot_{k \neq n} \hat{\v{a}}^{(k)}_{i_k \to \v{j}}(t). \label{eq:apd_hadamard_cavity}
\end{align}
Substituting \eqref{eq:apd_cavity_full_relation} into \eqref{eq:apd_hadamard_cavity} gives
\begin{align}
    \bigodot_{k \neq n} \hat{\v{a}}^{(k)}_{i_k \to \v{j}}(t) = \bigodot_{k \neq n} \left( \hat{\v{a}}^{(k)}_{i_k}(t) - \delta\hat{\v{a}}^{(k)}_{i_k \to \v{j}}(t) \right). \label{eq:apd_hadamard_substitution}
\end{align}
\paragraph{Step 3: Taylor Expansion of the Hadamard Product}
Set $\v{u}^{(k)}=\hat{\v{a}}^{(k)}_{i_k}(t)$ and $\delta\v{u}^{(k)}=\delta\hat{\v{a}}^{(k)}_{i_k \to \v{j}}(t)$.
Equation \eqref{eq:apd_hadamard_substitution} becomes
\begin{align}
    \bigodot_{k \neq n} \left( \v{u}^{(k)} - \delta\v{u}^{(k)} \right).
\end{align}
For $N=3$ and $n=1$,
\begin{align}
    \left( \v{u}^{(2)} - \delta\v{u}^{(2)} \right) \odot \left( \v{u}^{(3)} - \delta\v{u}^{(3)} \right) &= \v{u}^{(2)} \odot \v{u}^{(3)} - \delta\v{u}^{(2)} \odot \v{u}^{(3)} - \v{u}^{(2)} \odot \delta\v{u}^{(3)} + \delta\v{u}^{(2)} \odot \delta\v{u}^{(3)}.
\end{align}
Under the balanced formal scaling, $\delta\v{u}^{(k)}=\mathcal{O}(I^{-(N-1)/2})$, so the second-order term $\delta\v{u}^{(2)} \odot \delta\v{u}^{(3)}=\mathcal{O}(I^{-(N-1)})$ is negligible in the large-system limit.
We therefore keep only the zeroth- and first-order terms:
\begin{align}
    \left( \v{u}^{(2)} - \delta\v{u}^{(2)} \right) \odot \left( \v{u}^{(3)} - \delta\v{u}^{(3)} \right) \approx \v{u}^{(2)} \odot \v{u}^{(3)} - \delta\v{u}^{(2)} \odot \v{u}^{(3)} - \v{u}^{(2)} \odot \delta\v{u}^{(3)}.
\end{align}
\paragraph{Step 4: General Case for Arbitrary $N$}
For a general $N$-th order tensor, the Hadamard product over the $N-1$ modes $k \neq n$ expands as
\begin{align}
    \bigodot_{k \neq n} \left( \v{u}^{(k)} - \delta\v{u}^{(k)} \right) = \bigodot_{k \neq n} \v{u}^{(k)} - \sum_{k \neq n} \left( \delta\v{u}^{(k)} \odot \bigodot_{h \neq n, k} \v{u}^{(h)} \right) + \mathcal{O}(I^{-(N-1)}). \label{eq:apd_hadamard_expansion_general}
\end{align}
This follows directly by distributing the product: the displayed terms contain zero or one factor $\delta\v{u}^{(k)}$, whereas every omitted term contains at least two such factors.
The stated remainder applies for $N\geq3$; for $N=2$, the product contains only one mode and the first-order identity is exact.
\paragraph{Step 5: Substituting Back the Original Notation}
Returning to the original notation in \eqref{eq:apd_hadamard_expansion_general} gives
\begin{align}
    \bigodot_{k \neq n} \hat{\v{a}}^{(k)}_{i_k \to \v{j}}(t) \approx \bigodot_{k \neq n} \hat{\v{a}}^{(k)}_{i_k}(t) - \sum_{k \neq n} \left( \delta\hat{\v{a}}^{(k)}_{i_k \to \v{j}}(t) \odot \bigodot_{h \neq n, k} \hat{\v{a}}^{(h)}_{i_h}(t) \right). \label{eq:apd_hadamard_expansion_substituted}
\end{align}
\paragraph{Step 6: Explicit Form of the Correction Term}
Substituting Equation \eqref{eq:apd_delta_a} gives
\begin{align}
    \delta\hat{\v{a}}^{(k)}_{i_k \to \v{j}}(t)
    =\frac{y_{\v{j}}}{v^w}
    \hat{\v{a}}^{(\setminus k)}_{\setminus i_k \to \v{j}}(t-1)
    \m{\Sigma}^{(k)}_{i_k}(t).
\end{align}
Because $n\neq k$, $\hat{\v{a}}^{(\setminus k)}_{\setminus i_k \to \v{j}}(t-1)$ contains $\hat{\v{a}}^{(n)}_{i_n \to \v{j}}(t-1)$ and factors as
\begin{align}
    \hat{\v{a}}^{(\setminus k)}_{\setminus i_k \to \v{j}}(t-1) = \hat{\v{a}}^{(n)}_{i_n \to \v{j}}(t-1) \odot \bigodot_{h \neq n, k} \hat{\v{a}}^{(h)}_{i_h \to \v{j}}(t-1).
\end{align}
The cavity-to-full difference is higher order, so $\hat{\v{a}}^{(n)}_{i_n \to \v{j}}(t-1)\approx\hat{\v{a}}^{(n)}_{i_n}(t-1)$ and
\begin{align}
    \delta\hat{\v{a}}^{(k)}_{i_k \to \v{j}}(t)
    \approx \frac{y_{\v{j}}}{v^w}
    \left( \hat{\v{a}}^{(n)}_{i_n}(t-1) \odot \bigodot_{h \neq n, k} \hat{\v{a}}^{(h)}_{i_h}(t-1) \right)
    \m{\Sigma}^{(k)}_{i_k}(t). \label{eq:apd_delta_a_explicit}
\end{align}
\paragraph{Step 7: Final Expansion for the Onsager Term}
Substituting Equation \eqref{eq:apd_delta_a_explicit} into Equation \eqref{eq:apd_hadamard_expansion_substituted} gives
\begin{align}
    \bigodot_{k \neq n} \hat{\v{a}}^{(k)}_{i_k \to \v{j}}(t) \approx&\ \bigodot_{k \neq n} \hat{\v{a}}^{(k)}_{i_k}(t) \notag \\
    &-\hat{\v{a}}^{(n)}_{i_n}(t-1)
    \sum_{k\neq n}\frac{y_{\v{j}}}{v^w}
    \diag\!\left(\bigodot_{h\neq n,k}\hat{\v{a}}^{(h)}_{j_h}(t-1)\right)
    \m{\Sigma}^{(k)}_{j_k}(t)
    \diag\!\left(\bigodot_{h\neq n,k}\hat{\v{a}}^{(h)}_{j_h}(t)\right).
    \label{eq:apd_hadamard_expansion_onsager}
\end{align}
Inserting this expansion into the outer field yields the mixed-time coefficient~\eqref{eq:apd_onsager_coeff}.
The two likelihood factors produce $y_{\v{j}}^2/(v^w)^2$.
\paragraph{Step 8: Order Analysis}
In the balanced formal scaling, $v^w=\mathcal{O}(I^{N-1})$, while $y_{\v{j}}^2=\mathcal{O}(I^{N-1})$.
With $\m{\Sigma}$ and the factor estimates of order one, each local matrix contribution to Equation \eqref{eq:apd_onsager_coeff} is $\mathcal{O}(I^{-(N-1)})$.
A row has approximately $\rho I_{\setminus n}=\mathcal{O}(I^{N-1})$ observed neighbors, so their sum is $\mathcal{O}(1)$.
The data field is also $\mathcal{O}(1)$ as a random sum.
The formal Onsager reaction must therefore be kept at leading order.
The calculation uses weak dependence and self-averaging assumptions.
\begin{table}[H]
  \centering
  \small
  \renewcommand{\arraystretch}{1.0}
  \begin{tabularx}{\textwidth}{@{}lccX@{}}
    \toprule
    \textbf{Variable} & \textbf{Symbol} & \textbf{Scaling Order} & \textbf{Definition / Note} \\
    \midrule
    Mode Dimension & $I_n$ & $\Theta(I)$ & Balanced growth of mode $n$ \\
    Other-Mode Size & $I_{\setminus n}$ & $\Theta(I^{N-1})$ & $\prod_{k\neq n}I_k$ \\
    Observed Degree & $\sum_{\v{i}_{\setminus n}}o_{\v{i}}$ & $\Theta_p(I^{N-1})$ & Concentrates around $\rho I_{\setminus n}$ for fixed $\rho>0$ \\
    \addlinespace
    Noise Variance & $v^w$ & $\Theta(I^{N-1})$ & System-size-dependent physical variance \\
    Normalized Noise & $\tau_n$ & $\Theta(1)$ & $v^w/I_{\setminus n}$, fixed and positive \\
    Observation & $y_{\v{i}}$ & $\mathcal{O}_p(I^{(N-1)/2})$ & Noise dominated when the CP signal entry is $\mathcal{O}_p(1)$ \\
    \addlinespace
    Precision Matrix & $\m{S}^{(n)}_{i_n}$ & $\mathcal{O}_p(1)$ & Sum of $\Theta_p(I^{N-1})$ outer products divided by $v^w$ \\
    Effective Field & $\v{b}^{(n)}_{i_n}$ & $\mathcal{O}_p(1)$ & $\sqrt{\rho I_{\setminus n}v^w}/v^w=\Theta(1)$ \\
    Posterior Mean & $\hat{\v{a}}^{(n)}_{i_n}$ & $\mathcal{O}_p(1)$ & Output of denoising function $\f{\v{f}}(\v{b}, \m{S};p)$ \\
    Posterior Covariance & $\m{\Sigma}^{(n)}_{i_n}$ & $\mathcal{O}_p(1)$ & Output of denoising function $\f{\m{G}}(\v{b}, \m{S};p)$ \\
    \addlinespace
    Cavity Field Difference & $\delta \v{b}$ & $\mathcal{O}_p(I^{-(N-1)/2})$ & Difference between full and cavity fields \\
    Cavity Precision Difference & $\delta \m{S}$ & $\mathcal{O}_p(I^{-(N-1)})$ & Neglected in the denoiser Taylor expansion \\
    Message Difference & $\delta \hat{\v{a}}$ & $\mathcal{O}_p(I^{-(N-1)/2})$ & Leading term is $\delta \v{b}\m{\Sigma}$ \\
    Onsager Reaction & $\m{\Omega}^{(n)}_{i_n}$ & $\mathcal{O}_p(1)$ & Sum of local self-feedback corrections \\
    \bottomrule
  \end{tabularx}
  \caption{Scaling orders of the main quantities in the balanced dense limit, where $I=(\prod_{n=1}^N I_n)^{1/N}$ grows while $\rho>0$ and $\tau_n=v^w/I_{\setminus n}$ remain fixed.
  The symbols $\mathcal{O}_p$ and $\Theta_p$ denote stochastic orders.
  Factor estimates and posterior covariances are assumed bounded in probability, and individual observations are noise dominated.}
  \label{tab:apd_full_scaling_orders}
\end{table}
\subsection{Gaussian Prior}
For the Gaussian prior $\v{a}^{(n)}_{i_n}\sim\N(\v{\mu}^{(n)}_{i_n},(\m{\Lambda}^{(n)}_{i_n})^{-1})$,
\begin{equation}
    p(\v{a}^{(n)}_{i_n})=\frac{\det(\m{\Lambda}^{(n)}_{i_n})^{1/2}}{(2\pi)^{R/2}}\exp\left( -\frac{1}{2}(\v{a}^{(n)}_{i_n}-\v{\mu}^{(n)}_{i_n})\m{\Lambda}^{(n)}_{i_n}(\v{a}^{(n)}_{i_n}-\v{\mu}^{(n)}_{i_n})^{\T} \right),
\end{equation}
where $\v{\mu}^{(n)}_{i_n}$ and $\m{\Lambda}^{(n)}_{i_n}$ are the prior mean and precision.
The denoiser is
\begin{align}
    \hat{\v{a}}^{(n)}_{i_n}(t+1) =&\ \left(\v{b}^{(n)}_{i_n}(t)+\v{\mu}^{(n)}_{i_n}\m{\Lambda}^{(n)}_{i_n}\right) \left(\m{S}^{(n)}_{i_n}(t)+\m{\Lambda}^{(n)}_{i_n}\right)^{-1} \\
    \m{\Sigma}^{(n)}_{i_n}(t+1) =&\ \left(\m{S}^{(n)}_{i_n}(t)+\m{\Lambda}^{(n)}_{i_n}\right)^{-1}.
\end{align}
For the zero-mean ARD prior used in the main paper, this reduces to
\begin{align}
    \hat{\v{a}}^{(n)}_{i_n}(t+1) =&\ \v{b}^{(n)}_{i_n}(t) \left(\m{S}^{(n)}_{i_n}(t)+\m{\Lambda}\right)^{-1} \\
    \m{\Sigma}^{(n)}_{i_n}(t+1) =&\ \left(\m{S}^{(n)}_{i_n}(t)+\m{\Lambda}\right)^{-1}.
\end{align}
\subsection{Bernoulli Prior}
\label{sec:apd_Bernoulli}
For a Bernoulli row with activation probability $\pi_{\mathrm a}\in[0,1]$, the prior is
\begin{equation}
    p(\v{a}^{(n)}_{i_n}) = \pi_{\mathrm a}\delta(\v{a}^{(n)}_{i_n}-\v{1}_R) + (1-\pi_{\mathrm a})\delta(\v{a}^{(n)}_{i_n}),
\end{equation}
where $\v{1}_R$ is the all-ones row vector and $\delta(\cdot)$ denotes a point mass.
The row equals $\v{1}_R$ with probability $\pi_{\mathrm a}$ and $\v{0}_R$ otherwise.
The posterior moments are
\begin{align}
    \hat{\v{a}}^{(n)}_{i_n}(t+1) =&\ \frac{ \pi_{\mathrm a} \exp\left(-\frac{1}{2} \v{1}_R \m{S}^{(n)}_{i_n}(t) \v{1}_R^\T + \v{1}_R \v{b}^{(n)\T}_{i_n}(t)\right) }{ (1 - \pi_{\mathrm a}) + \pi_{\mathrm a} \exp\left(-\frac{1}{2} \v{1}_R \m{S}^{(n)}_{i_n}(t) \v{1}_R^\T + \v{1}_R \v{b}^{(n)\T}_{i_n}(t)\right) } \cdot \v{1}_R \\
    \m{\Sigma}^{(n)}_{i_n}(t+1) =&\  \dfrac{ \pi_{\mathrm a} \exp\left(-\frac{1}{2} \v{1}_R \m{S}^{(n)}_{i_n}(t) \v{1}_R^\T + \v{1}_R \v{b}^{(n)\T}_{i_n}(t)\right) }{ Z_{\mathrm B} } \left(1 - \frac{ \pi_{\mathrm a} \exp\left(-\frac{1}{2} \v{1}_R \m{S}^{(n)}_{i_n}(t) \v{1}_R^\T + \v{1}_R \v{b}^{(n)\T}_{i_n}(t)\right) }{ Z_{\mathrm B} } \right) \cdot \v{1}_R^\T \v{1}_R,
\end{align}
where $Z_{\mathrm B} = (1 - \pi_{\mathrm a}) + \pi_{\mathrm a} \exp\left(-\frac{1}{2} \v{1}_R \m{S}^{(n)}_{i_n}(t) \v{1}_R^\T + \v{1}_R \v{b}^{(n)\T}_{i_n}(t) \right)$.
\subsection{Bernoulli-Gaussian Prior}
For a Bernoulli--Gaussian prior,
\begin{equation}
    p(\v{a}^{(n)}_{i_n}) = \pi_{\mathrm a}\N(\v{\mu}^{(n)}_{i_n},(\m{\Lambda}^{(n)}_{i_n})^{-1}) + (1-\pi_{\mathrm a})\delta(\v{a}^{(n)}_{i_n}).
\end{equation}
Conditional on the active component, the posterior covariance and mean are
\begin{align}
    \m{\Sigma}^{(n)}_{i_n,\mathrm{act}}(t+1)
    =&\ \left(\m{S}^{(n)}_{i_n}(t)+\m{\Lambda}^{(n)}_{i_n}\right)^{-1}, \\
    \v{a}^{(n)}_{i_n,\mathrm{act}}(t+1)
    =&\ \left(\v{b}^{(n)}_{i_n}(t)+\v{\mu}^{(n)}_{i_n}\m{\Lambda}^{(n)}_{i_n}\right)
    \m{\Sigma}^{(n)}_{i_n,\mathrm{act}}(t+1).
\end{align}
The active-to-inactive evidence ratio is
\begin{align}
    \mathcal{E}^{(n)}_{i_n}(t)
    =&\ \left[
    \frac{\det(\m{\Lambda}^{(n)}_{i_n})}
    {\det(\m{S}^{(n)}_{i_n}(t)+\m{\Lambda}^{(n)}_{i_n})}
    \right]^{1/2} \notag\\
    &\ \times\exp\Bigg[
    \frac{1}{2}
    \left(\v{b}^{(n)}_{i_n}(t)+\v{\mu}^{(n)}_{i_n}\m{\Lambda}^{(n)}_{i_n}\right)
    \m{\Sigma}^{(n)}_{i_n,\mathrm{act}}(t+1)
    \left(\v{b}^{(n)}_{i_n}(t)+\v{\mu}^{(n)}_{i_n}\m{\Lambda}^{(n)}_{i_n}\right)^{\T}
    -\frac{1}{2}\v{\mu}^{(n)}_{i_n}\m{\Lambda}^{(n)}_{i_n}\v{\mu}^{(n)\T}_{i_n}
    \Bigg].
\end{align}
Hence the posterior activation probability is
\begin{equation}
    \pi_{\mathrm a}'=
    \frac{\pi_{\mathrm a}\mathcal{E}^{(n)}_{i_n}(t)}
    {(1-\pi_{\mathrm a})+\pi_{\mathrm a}\mathcal{E}^{(n)}_{i_n}(t)},
\end{equation}
and the posterior moments are
\begin{align}
    \hat{\v{a}}^{(n)}_{i_n}(t+1)
    =&\ \pi_{\mathrm a}'\v{a}^{(n)}_{i_n,\mathrm{act}}(t+1), \\
    \m{\Sigma}^{(n)}_{i_n}(t+1)
    =&\ \pi_{\mathrm a}'\m{\Sigma}^{(n)}_{i_n,\mathrm{act}}(t+1)
    +\pi_{\mathrm a}'(1-\pi_{\mathrm a}')
    \v{a}^{(n)\T}_{i_n,\mathrm{act}}(t+1)
    \v{a}^{(n)}_{i_n,\mathrm{act}}(t+1).
\end{align}
\section{Formal Large-System and Replica Calculations}
\label{sec:apd_se_replica}
This appendix records a formal SE calculation and its connection to replica-symmetric (RS) fixed-point equations.
The calculation relies on cavity Gaussianity, weak dependence, and self-averaging, and it applies to fixed finite rank, fixed known hyperparameters, proportionally growing dimensions, Bernoulli masking, and a fixed iteration horizon.
Expectation-maximization (EM) updates, learned-hyperparameter dynamics, and rank pruning are not part of this SE calculation.
The calculations use the Bayes-matched dense-limit scaling described in the main text: the asymptotic analysis matches the prior family, rank, and noise level to the generative model.
In this calculation, the same physical variance is allowed to scale with system size, $v^w=v^w(I)$, with $\tau_n=v^w/I_{\setminus n}$ converging to a finite positive constant.
The dependence on $I$ is suppressed in the equations and introduces no additional finite-dimensional hyperparameter.
Here Bayes-matched denotes the model assumptions that enable Nishimori identities and self-averaging~\cite{nishimori2001statistical}.
\subsection{State Evolution Dynamics}
We derive the SE equations from the formal Onsager-corrected recursion~\eqref{eq:apd_b_corrected} and posterior update~\eqref{eq:apd_Sigma} derived above.
Under the cavity assumptions stated above, the aggregate fields are treated as conditionally Gaussian. The calculation also uses Gaussian reproduction and Nishimori identities.
\paragraph{Effective Field Statistics.}
Consider the effective field (message) $\mathbf{b}^{(n)}_{i_n}(t)$ for the $i_n$-th row of mode $n$.
In the large-system limit, the cavity field is approximated by a Gaussian random variable.
Under zero-mean independent rank components and diagonal order parameters, cross-rank overlaps vanish.
Define the overlap matrix
\begin{equation}
\mathbf{Q}_{\v{a}}^{(n)}(t)
=\lim_{I_n\to\infty}\frac{1}{I_n}
\sum_{i_n=1}^{I_n}
\hat{\v{a}}^{(n)\top}_{i_n}(t)
\hat{\v{a}}^{(n)}_{i_n}(t).
\end{equation}
Using the Nishimori identity
$\E[\hat{\v{a}}^{\top}\v{a}]=\E[\hat{\v{a}}^{\top}\hat{\v{a}}]=\mathbf{Q}_{\v{a}}^{(n)}$,
define the product of the estimated rows in the other modes and its limiting second moment by
\begin{equation}
\v{h}_{\v{j}}^{(n)}(t)
=\bigodot_{k\neq n}\hat{\v{a}}_{j_k}^{(k)}(t),
\qquad
\m{Q}_{\setminus n}(t)
=\bigodot_{k\neq n}\mathbf{Q}_{\v{a}}^{(k)}(t).
\end{equation}
Cavity independence across modes and the Bernoulli law of large numbers give
\begin{equation}
\frac{1}{I_{\setminus n}}
\sum_{\v{j}_{\setminus n}:o_{\v{j}}=1}
\v{h}_{\v{j}}^{(n)\top}(t)\v{h}_{\v{j}}^{(n)}(t)
\xrightarrow{p}
\rho\,\m{Q}_{\setminus n}(t).
\label{eq:apd_se_design_moment}
\end{equation}
In the strict leading-order recursion, the effective output variance is $v^w$.
If the current tensor-estimation uncertainty is maintained before taking the limit, Gaussian reproduction combines the physical noise and residual tensor error into
\begin{equation}
\Delta_{\mathrm{out}}(t)=v^w+V(t).
\label{eq:apd_se_output_variance}
\end{equation}
Because $V(t)=\mathcal{O}(1)$ and $v^w=\Theta(I_{\setminus n})$, this replacement changes only the displayed pre-asymptotic correction.
Conditionally on the target row, the reproduced cavity neighborhood is the effective linear channel
\begin{equation}
\widetilde y_{\v{j}}
=\v{a}^{(n)}_{0,i_n}\v{h}_{\v{j}}^{(n)\top}(t)
+\varepsilon_{\v{j}},
\qquad
\varepsilon_{\v{j}}\sim\N(0,\Delta_{\mathrm{out}}(t)).
\end{equation}
The Onsager reaction removes the leading dependence between
$\varepsilon_{\v{j}}$ and the cavity design.
For the corresponding Gaussian natural parameter,
\begin{equation}
\widetilde{\v{b}}^{(n)}_{i_n}(t)
=\frac{1}{\Delta_{\mathrm{out}}(t)}
\sum_{\v{j}_{\setminus n}:o_{\v{j}}=1}
\widetilde y_{\v{j}}\v{h}_{\v{j}}^{(n)}(t),
\end{equation}
the conditional moments are
\begin{align}
\E[\widetilde{\v{b}}^{(n)}_{i_n}(t)\mid
\v{a}^{(n)}_{0,i_n},\{\v{h}_{\v{j}}^{(n)}\}]
&=\v{a}^{(n)}_{0,i_n}\m{S}_{\mathrm{eff}}^{(n)}(t),\\
\operatorname{Cov}[\widetilde{\v{b}}^{(n)}_{i_n}(t)\mid
\v{a}^{(n)}_{0,i_n},\{\v{h}_{\v{j}}^{(n)}\}]
&=\m{S}_{\mathrm{eff}}^{(n)}(t),
\end{align}
where
\begin{equation}
\m{S}_{\mathrm{eff}}^{(n)}(t)
=\frac{1}{\Delta_{\mathrm{out}}(t)}
\sum_{\v{j}_{\setminus n}:o_{\v{j}}=1}
\v{h}_{\v{j}}^{(n)\top}(t)\v{h}_{\v{j}}^{(n)}(t).
\end{equation}
Applying~\eqref{eq:apd_se_design_moment} gives
\begin{equation}
\m{S}_{\mathrm{eff}}^{(n)}(t)
\xrightarrow{p}
\frac{\rho I_{\setminus n}}{v^w+V(t)}
\m{Q}_{\setminus n}(t)
=\m{\Gamma}^{(n)}(t).
\end{equation}
The conditional central limit theorem then yields
\begin{align}
\mathbf{b}^{(n)}_{i_n}(t)&\overset{\mathrm{SE}}{\sim}
\N\!\left(\v{a}^{(n)}_{0,i_n}\m{\Gamma}^{(n)}(t),\,\m{\Gamma}^{(n)}(t)\right),\\
\m{\Gamma}^{(n)}(t)&=
\frac{\rho}{\tau_n+V(t)/I_{\setminus n}}
\bigodot_{k\neq n}\mathbf{Q}_{\v{a}}^{(k)}(t),
\label{eq:apd_se_matched_field}
\end{align}
where $I_{\setminus n}=\prod_{k\neq n}I_k$ and
\begin{equation}
X_z=\sum_r\prod_n[\mathbf{X}_{\v{a}}^{(n)}]_{rr},\qquad
q_z(t)=\sum_r\prod_n[\mathbf{Q}_{\v{a}}^{(n)}(t)]_{rr},\qquad
V(t)=X_z-q_z(t).
\end{equation}
Equivalently, the effective variance is
$\Delta_{\mathrm{eff}}^{(n)}(t)=\tau_n+V(t)/I_{\setminus n}$.
The $V(t)/I_{\setminus n}$ term is maintained as a pre-asymptotic correction; it vanishes in the strict leading-order dense limit.
\paragraph{Overlap Evolution.}
Given the Gaussian effective field, the AMP estimate is $\hat{\v{a}}^{(n)}_{i_n} = \boldsymbol{\eta}^{(n)}(\mathbf{b}^{(n)}_{i_n})$.
Consequently,
\begin{align}
\mathbf{Q}_{\v{a}}^{(n)}(t+1)
=\E_{\v{a}_0,\v{\xi}}\Big[
&\boldsymbol{\eta}^{(n)}
\big(\v{a}_0\m{\Gamma}^{(n)}(t)
+\v{\xi}\m{\Gamma}^{(n)}(t)^{1/2}\big)^{\top}\notag\\
&\boldsymbol{\eta}^{(n)}
\big(\v{a}_0\m{\Gamma}^{(n)}(t)
+\v{\xi}\m{\Gamma}^{(n)}(t)^{1/2}\big)
\Big],
\end{align}
which is main-text Eq.~\eqref{eq:se_q}.
Under the Gaussian ARD prior and diagonal order parameters, the overlap update decouples across ranks and becomes
\begin{equation}
[\mathbf{Q}_{\v{a}}^{(n)}(t+1)]_{rr}=\frac{\gamma^{(n)}_r(t)}{\lambda_r(\lambda_r+\gamma^{(n)}_r(t))},\qquad
\gamma^{(n)}_r(t)=[\m{\Gamma}^{(n)}(t)]_{rr},
\end{equation}
because $b_r=\gamma_r a_{0,r}+\sqrt{\gamma_r}\xi_r$,
$\eta_r(b_r)=b_r/(\lambda_r+\gamma_r)$, and
$\E[b_r^2]=\gamma_r^2/\lambda_r+\gamma_r$.
This is the scalar Gaussian-ARD form in main-text Eq.~\eqref{eq:se_q_ard}.
\paragraph{Asymptotic Mean Squared Error (MSE) via Nishimori Identity.}
The Nishimori condition implies that the estimation error covariance equals the difference between the prior moment and the overlap: $\E[(\v{a} - \hat{\v{a}})^\top(\v{a} - \hat{\v{a}})] = \mathbf{X}_{\v{a}}^{(n)} - \mathbf{Q}_{\v{a}}^{(n)}(t)$.
Let $X_z=\sum_r\prod_n[\mathbf{X}_{\v{a}}^{(n)}]_{rr}$, $q_z(t)=\sum_r\prod_n[\mathbf{Q}_{\v{a}}^{(n)}(t)]_{rr}$, and $V(t)=X_z-q_z(t)$.
For the full tensor, the element-wise MSE satisfies
\begin{equation}
\mathrm{MSE}_{\ten{Z}}(t) = \lim_{\{I_n\} \to \infty} \frac{1}{\prod I_n} \E[\|\ten{Z} - \hat{\ten{Z}}(t)\|_F^2] = X_z-q_z(t) = V(t).
\end{equation}
Thus, $V(t)$ directly quantifies the matched formal reconstruction error.
\begin{algorithm}[H]
\caption{Fixed-Hyperparameter SE Recursion and Predicted MSE for Gaussian ARD}
\label{alg:apd_se}
\begin{algorithmic}[1]
\REQUIRE $\rho$, $\{I_n,\tau_n\}_{n=1}^N$, $\m{\Lambda}$, $t_{\max}$, $\alpha_{\mathrm{SE}}$
\STATE Initialize nonzero overlaps $\mathbf{Q}_{\v{a}}^{(n)}(0)$ for all $n$
\STATE $\mathbf{X}_{\v{a}}^{(n)}\leftarrow\m{\Lambda}^{-1}$ for all $n$; compute $X_z$, $q_z(0)$, and $V(0)$
\FOR{$t=0:t_{\max}-1$}
\FOR{$n=1:N$}
\STATE Compute $\m{\Gamma}^{(n)}(t)$ from $\{\mathbf{Q}_{\v{a}}^{(k)}(t)\}_{k\neq n}$ and $V(t)$ using~\eqref{eq:apd_se_matched_field}
\STATE Form $\mathbf{Q}_{\v{a}}^{(n)}(t+1)$ using the Gaussian-ARD overlap update
\ENDFOR
\STATE Compute $q_z(t+1)$ and $V(t+1)=X_z-q_z(t+1)$
\STATE $\delta_{\mathrm{SE}}\leftarrow\max_n\frac{\|\mathbf{Q}_{\v{a}}^{(n)}(t+1)-\mathbf{Q}_{\v{a}}^{(n)}(t)\|_F}{\|\mathbf{Q}_{\v{a}}^{(n)}(t)\|_F}$
\IF{$\delta_{\mathrm{SE}}<\alpha_{\mathrm{SE}}$}
\STATE \textbf{break}
\ENDIF
\ENDFOR
\STATE $\mathrm{MSE}^{(n)}\leftarrow R^{-1}\tr(\mathbf{X}_{\v{a}}^{(n)}-\mathbf{Q}_{\v{a}}^{(n)}(t+1))$; $\mathrm{MSE}_{\ten{Z}}\leftarrow V(t+1)$
\RETURN $\{\mathrm{MSE}^{(n)}\}$, $\mathrm{MSE}_{\ten{Z}}$
\end{algorithmic}
\end{algorithm}
\subsection{Formal Replica-Symmetric Potential}
We compare the SE fixed points with the stationarity equations suggested by an RS cavity calculation \cite{mezard2009information,kabashima2016phase}.
This section is a formal Bayes-matched derivation: it identifies the RS potential whose saddle-point equations have the same algebraic form as the SE fixed points.

Let $C_I=\sum_{n=1}^N I_n$.
For matched Bayesian CPD, let $A_0=\{\m{A}_0^{(n)}\}_{n=1}^N$ denote the planted factors with $a_{0,i_n,r}^{(n)}\sim p_r^{(n)}$.
Dropping constants independent of the order parameters, define the normalized quenched free energy by
\begin{equation}
\Phi=\lim_{\{I_n\}\to\infty}\frac{1}{C_I}\E_{A_0,\ten{W},\ten{O}}\log \mathcal{Z}(\ten{Y},\ten{O}).
\end{equation}
The $C_I$ normalization is used because the number of latent variables is $\mathcal{O}(C_I)$, and under the dense scaling $v^w=\mathcal{O}(I_{\setminus n})$ the nonconstant likelihood contribution is also $\mathcal{O}(C_I)$.
A normalization by $\prod_n I_n$ would remove the prior single-site terms and would not produce the scalar denoising equations.
\paragraph{Partition Function and Order Parameters.}
The corresponding planted tensor entries are
\begin{equation}
z_{\v{i}}^0=\sum_{r=1}^R\prod_{n=1}^N a_{0,i_n,r}^{(n)}.
\end{equation}
The posterior partition function, after omitting Gaussian normalizing constants independent of the latent variables, is
\begin{equation}
\mathcal{Z}(\ten{Y},\ten{O})
=
\int
\prod_{n,i_n} p(\v{a}_{i_n}^{(n)})\,d\v{a}_{i_n}^{(n)}
\prod_{\v{i}:o_{\v{i}}=1}
\exp\left\{
-\frac{1}{2v^w}
\left(y_{\v{i}}-z_{\v{i}}(A)\right)^2
\right\},
\end{equation}
where $z_{\v{i}}(A)=\sum_{r=1}^R\prod_n a_{i_n,r}^{(n)}$.
Introducing replicas $A^1,\ldots,A^s$ and using $\E\log \mathcal{Z}=\lim_{s\to 0}s^{-1}\log \E[\mathcal{Z}^s]$, the mask-averaged Gaussian channel contributes a leading $\mathcal{O}(C_I)$ term because each entry has coupling $\mathcal{O}(1/v^w)$ while the number of entries is $\mathcal{O}(\prod_n I_n)$.

We use diagonal rank-wise overlap order parameters
\begin{align}
q_{ab,r}^{(n)}
&=
\frac{1}{I_n}
\sum_{i_n=1}^{I_n}
a_{i_n,r}^{(n,a)}a_{i_n,r}^{(n,b)}, \\
m_{a,r}^{(n)}
&=
\frac{1}{I_n}
\sum_{i_n=1}^{I_n}
a_{0,i_n,r}^{(n)}a_{i_n,r}^{(n,a)}.
\end{align}
They are enforced inside $\E[\mathcal Z^s]$ by identities of the form
\begin{equation}
1=\int dq_{ab,r}^{(n)}
\delta\!\left(
I_nq_{ab,r}^{(n)}
-\sum_{i_n=1}^{I_n}
a_{i_n,r}^{(n,a)}a_{i_n,r}^{(n,b)}
\right).
\label{eq:apd_replica_overlap_constraint}
\end{equation}
Fourier representations of these constraints introduce conjugate overlaps.
After the RS ansatz, a Hubbard--Stratonovich variable decouples the resulting quadratic replica coupling, so the factor-row integrals separate over $(n,i_n,r)$.
In the Bayes-matched setting, where the prior, rank, and output noise are known in the asymptotic calculation, the Nishimori identities give $m_{a,r}^{(n)}=q_{ab,r}^{(n)}$ for $a\neq b$, while the diagonal overlap is fixed to the prior second moment $q_{aa,r}^{(n)}=[\mathbf{X}_{\v{a}}^{(n)}]_{rr}=\E[(a_{0,r}^{(n)})^2]$.
Under the RS ansatz,
\begin{equation}
q_{ab,r}^{(n)}
=
\begin{cases}
[\mathbf{X}_{\v{a}}^{(n)}]_{rr}, & a=b,\\
[\mathbf{Q}_{\v{a}}^{(n)}]_{rr}, & a\neq b.
\end{cases}
\end{equation}
Using zero-mean independent rank components and diagonal order parameters, the tensor-level prior power, overlap, and residual variance reduce to
\begin{equation}
X_z=\sum_{r=1}^R\prod_{n=1}^N[\mathbf{X}_{\v{a}}^{(n)}]_{rr},\qquad
q_z=\sum_{r=1}^R\prod_{n=1}^N[\mathbf{Q}_{\v{a}}^{(n)}]_{rr},\qquad
V=X_z-q_z.
\end{equation}
\paragraph{Output Channel and Prior Terms.}
Within the Gaussian-reproduction closure, the RS covariance structure is represented by
\begin{equation}
z^a=\sqrt{q_z}\,U+\sqrt{V}\,X_a,
\qquad a=0,1,\ldots,s,
\label{eq:apd_replica_gaussian_reproduction}
\end{equation}
where $U,X_0,\ldots,X_s$ are independent standard Gaussian variables.
It reproduces $\E[(z^a)^2]=X_z$ and
$\E[z^az^b]=q_z$ for $a\neq b$.
For an observed entry, $y=z^0+w$ with $w\sim\N(0,v^w)$.
Conditionally on the shared variable $U$, integrating one replica-specific variable gives
\begin{equation}
\int \mathcal{D}X_a\,
\N\!\left(y;\sqrt{q_z}\,U+\sqrt{V}\,X_a,v^w\right)
=
\N\!\left(y;\sqrt{q_z}\,U,v^w+V\right),
\label{eq:apd_replica_gaussian_convolution}
\end{equation}
where $\mathcal{D}x=e^{-x^2/2}dx/\sqrt{2\pi}$.
Thus the coefficient linear in $s$ from one observed-entry log likelihood is
$-\frac{1}{2}\log(v^w+V)$ up to terms independent of the order parameters.
For Bernoulli masking, if the one-entry replicated factor is
$\mathcal L_s=1+s\ell+o(s)$, then
\begin{equation}
\log\!\left[(1-\rho)+\rho\mathcal L_s\right]
=\rho s\ell+o(s).
\end{equation}
Summing over entries, dividing by $C_I$, and subtracting the
$-\frac{1}{2}\log v^w$ constant gives the Gaussian output-channel contribution
\begin{equation}
\Phi_{\mathrm{out}}
=
-\frac{\rho}{2C_I}
\left(\prod_{k=1}^N I_k\right)
\log\left(1+\frac{V}{v^w}\right),
\label{eq:apd_replica_output_potential}
\end{equation}
where the equivalent constant $\log v^w$ has been subtracted to avoid a dimension-dependent term independent of the order parameters.
Terms independent of $[\mathbf{Q}_{\v{a}}^{(n)}]_{rr}$ and higher-order replica correlations are omitted because they do not affect the saddle-point equations used below.
Its derivative is
\begin{equation}
\frac{\partial \Phi_{\mathrm{out}}}{\partial [\mathbf{Q}_{\v{a}}^{(n)}]_{rr}}
=
\frac{\rho}{2C_I}
\left(\prod_{k=1}^N I_k\right)
\frac{\prod_{k\neq n}[\mathbf{Q}_{\v{a}}^{(k)}]_{rr}}{v^w+V}.
\label{eq:apd_replica_output_derivative}
\end{equation}
Introducing conjugate order parameters $\hat q_r^{(n)}$, the single-site prior contribution is
\begin{equation}
\Psi_r^{(n)}(\hat q)
=
\E_{a_0,\xi}
\log
\int p_r^{(n)}(a)
\exp\left(
\sqrt{\hat q}\xi a
+\hat q a a_0
-\frac{\hat q}{2}a^2
\right)\,da,
\label{eq:apd_replica_prior_term}
\end{equation}
where $a_0\sim p_r^{(n)}$ and $\xi\sim\N(0,1)$.
The terms $\sqrt{\hat q}\xi a$, $\hat qaa_0$, and
$-\hat qa^2/2$ result, respectively, from the
Hubbard--Stratonovich decoupling, the planted-replica overlap, and the
conjugate self-overlap term.
Equivalently, this term corresponds to the scalar channel $u=a_0+\hat q^{-1/2}\xi$ with posterior
\begin{equation}
p(a\mid u)\propto p_r^{(n)}(a)\exp\left[-\frac{\hat q}{2}(u-a)^2\right].
\end{equation}
The formal RS potential is therefore
\begin{align}
\Phi_{\mathrm{RS}}(\{\mathbf{Q}_{\v{a}}^{(n)}\}_{n=1}^N,\hat q)
&=
-\frac{\rho}{2C_I}
\left(\prod_{k=1}^N I_k\right)
\log\left(1+\frac{V}{v^w}\right)
\nonumber\\
&\quad+
\sum_{n=1}^N\frac{I_n}{C_I}\sum_{r=1}^R
\Psi_r^{(n)}(\hat q_r^{(n)})
-\frac{1}{2}
\sum_{n=1}^N\frac{I_n}{C_I}\sum_{r=1}^R
\hat q_r^{(n)}[\mathbf{Q}_{\v{a}}^{(n)}]_{rr}
+\mathrm{const}.
\label{eq:apd_replica_rs_potential}
\end{align}
\paragraph{Stationarity Equations.}
Stationarity of~\eqref{eq:apd_replica_rs_potential} with respect to $[\mathbf{Q}_{\v{a}}^{(n)}]_{rr}$ gives
\begin{equation}
0
=
\frac{\rho}{2C_I}
\left(\prod_{k=1}^N I_k\right)
\frac{\prod_{k\neq n}[\mathbf{Q}_{\v{a}}^{(k)}]_{rr}}{v^w+V}
-\frac{1}{2}\frac{I_n}{C_I}\hat q_r^{(n)}.
\end{equation}
Thus the conjugate precision is
\begin{equation}
\hat{q}^{(n)}_r
=
\frac{\rho I_{\setminus n}}{v^w+V}
\prod_{k \neq n} [\mathbf{Q}_{\v{a}}^{(k)}]_{rr}
=
\frac{\rho}{\tau_n+V/I_{\setminus n}}
\prod_{k \neq n} [\mathbf{Q}_{\v{a}}^{(k)}]_{rr},
\label{eq:apd_replica_station_qhat}
\end{equation}
where $I_{\setminus n}=\prod_{k\neq n}I_k$ and $\tau_n=v^w/I_{\setminus n}$.
The Gaussian likelihood has one physical noise variance $v^w$, which may depend on $I$ along the formal sequence. $\tau_n$ is its mode-normalized effective variance when writing the stationarity equation for mode $n$.
For balanced dimensions this is an equivalent mode-wise normalization, while for unbalanced dimensions the equations should be interpreted as mode-wise effective precisions.
Stationarity with respect to $\hat q_r^{(n)}$ gives
\begin{equation}
[\mathbf{Q}_{\v{a}}^{(n)}]_{rr}
=
2\frac{\partial \Psi_r^{(n)}(\hat q_r^{(n)})}{\partial \hat q_r^{(n)}}.
\end{equation}
Using the standard Nishimori scalar-channel identity~\cite{nishimori2001statistical}, this becomes
\begin{equation}
[\mathbf{Q}_{\v{a}}^{(n)}]_{rr}
=
\E_{a_0,\xi} \left[
\left(
\E\left[
a\mid a_0+(\hat{q}^{(n)}_r)^{-1/2}\xi
\right]
\right)^2
\right].
\label{eq:apd_replica_station_q}
\end{equation}
For the Gaussian ARD prior $p_r^{(n)}(a)=\N(0,\lambda_r^{-1})$, the scalar posterior mean is $\eta_{\hat q}(u)=\hat q u/(\lambda_r+\hat q)$ and therefore
\begin{equation}
[\mathbf{Q}_{\v{a}}^{(n)}]_{rr}
=
\frac{\hat q_r^{(n)}}{\lambda_r(\lambda_r+\hat q_r^{(n)})},
\label{eq:apd_replica_gaussian_ard}
\end{equation}
which is the diagonal Gaussian-ARD overlap used by the SE recursion.
\subsection{Formal SE--RS Fixed-Point Equivalence}
\label{sec:app_replica_proof}
\begin{proposition}[Formal SE--RS Correspondence]
\label{prop:apd_se_replica_app}
Assume the Bayes-matched dense-limit scaling and the RS ansatz.
The fixed points of the main-text SE equations \eqref{eq:se_lambda}--\eqref{eq:se_q_ard} then coincide with the RS stationarity equations \eqref{eq:apd_replica_station_qhat} and \eqref{eq:apd_replica_station_q} under the identification
\begin{equation}
[\m{\Gamma}^{(n)}]_{rr} = \hat{q}^{(n)}_r.
\end{equation}
For the Gaussian ARD prior, the overlap equation specializes to \eqref{eq:apd_replica_gaussian_ard}.
\end{proposition}
\begin{proof}
Write $I_{\setminus n}=\prod_{k\neq n}I_k$ and let $\gamma_r^{(n)}=[\m{\Gamma}^{(n)}]_{rr}$.
At an SE fixed point, taking the $r$th diagonal entry of~\eqref{eq:se_lambda} gives
\begin{equation}
\gamma_r^{(n)}
=
\frac{\rho}{\tau_n+V/I_{\setminus n}}
\prod_{k\neq n}[\m{Q}_{\v{a}}^{(k)}]_{rr}.
\label{eq:apd_se_replica_proof_precision}
\end{equation}
Under the identification $\gamma_r^{(n)}=\hat q_r^{(n)}$, this is exactly the RS stationarity condition~\eqref{eq:apd_replica_station_qhat}.

It remains to compare the overlap updates.
For a fixed pair $(n,r)$ with $\gamma_r^{(n)}>0$, define the replica scalar observation and the corresponding SE field by
\begin{equation}
u=a_0+(\gamma_r^{(n)})^{-1/2}\xi,
\qquad
b=\gamma_r^{(n)}a_0+\sqrt{\gamma_r^{(n)}}\,\xi
=\gamma_r^{(n)}u,
\end{equation}
where $a_0\sim p_r^{(n)}$ and $\xi\sim\N(0,1)$.
The scalar posterior induced by SE field $b$ and precision $\gamma_r^{(n)}$ satisfies
\begin{equation}
q(a\mid b)
\propto
p_r^{(n)}(a)
\exp\!\left(ba-\frac{\gamma_r^{(n)}}{2}a^2\right)
\propto
p_r^{(n)}(a)
\exp\!\left[-\frac{\gamma_r^{(n)}}{2}(a-u)^2\right].
\end{equation}
Hence the SE denoiser obeys
$\eta_r^{(n)}(b;\gamma_r^{(n)})=\E[a\mid u]$.
Substitution into the diagonal fixed-point form of~\eqref{eq:se_q} yields
\begin{equation}
[\m{Q}_{\v{a}}^{(n)}]_{rr}
=
\E_{a_0,\xi}\!\left[
\left(\E[a\mid a_0+(\gamma_r^{(n)})^{-1/2}\xi]\right)^2
\right],
\end{equation}
which becomes~\eqref{eq:apd_replica_station_q} after setting $\gamma_r^{(n)}=\hat q_r^{(n)}$.
The case $\gamma_r^{(n)}=0$ follows by the continuous zero-precision limit of the same scalar channel.

For the Gaussian ARD prior, $a_0\sim\N(0,\lambda_r^{-1})$ and
$\E[a\mid u]=\gamma_r^{(n)}u/(\lambda_r+\gamma_r^{(n)})$.
Since $\E[u^2]=\lambda_r^{-1}+(\gamma_r^{(n)})^{-1}$, the overlap reduces to
\begin{equation}
[\m{Q}_{\v{a}}^{(n)}]_{rr}
=
\frac{\gamma_r^{(n)}}{\lambda_r(\lambda_r+\gamma_r^{(n)})},
\end{equation}
which is both~\eqref{eq:se_q_ard} componentwise and~\eqref{eq:apd_replica_gaussian_ard}.
Thus the two algebraic fixed-point systems map to each other in both directions under the stated identification.
\end{proof}
\paragraph{RS MSE Prediction for Factor and Tensor.}
At an RS fixed point, the predicted MSE for the $n$-th mode factor matrix and reconstructed tensor are
\begin{align}
\mathrm{MSE}^{(n)} &= \frac{1}{R} \tr\!\left( \mathbf{X}_{\v{a}}^{(n)} - \mathbf{Q}_{\v{a}}^{(n)} \right), \\
\mathrm{MSE}_{\ten{Z}} &= V=X_z-q_z,
\end{align}
where $\mathbf{Q}_{\v{a}}^{(n)}$ and $q_z$ are the fixed-point solutions of the SE system.
If the AMP dynamics converges to the RS-predicted Bayes-matched fixed point, these quantities coincide with the RS MSE prediction.
\section{Derivation of EM Updates}
\label{sec:app_em}
Let $\v{\theta}=(\v{\lambda},v^w)$ and
\begin{equation}
q_t(A)
=\prod_{n=1}^N\prod_{i_n=1}^{I_n}
q_{i_n,t}^{(n)}(\v{a}_{i_n}^{(n)})
\end{equation}
denote the factorized row-posterior approximation returned by the AMP
denoisers at iteration $t$.
Its row means and covariances are
$\hat{\v{a}}_{i_n}^{(n)}$ and $\m{\Sigma}_{i_n}^{(n)}$.
The hyperparameter updates maximize the plug-in surrogate
\begin{equation}
\widetilde{\mathcal Q}_t(\v{\theta})
=\E_{q_t(A)}[\log p(\ten{Y},A;\v{\theta})].
\label{eq:apd_em_surrogate}
\end{equation}
They are exact maximizers of this surrogate with $q_t$ held fixed.

\subsection{Derivation of the $\protect\v{\lambda}$ Update}
For the Gaussian ARD prior, the part of
\eqref{eq:apd_em_surrogate} that depends on $\lambda_r$ is
\begin{align}
\widetilde{\mathcal Q}_{\lambda_r}
=\sum_{n=1}^N\sum_{i_n=1}^{I_n}
\left[
\frac{1}{2}\log\lambda_r
-\frac{\lambda_r}{2}
\E_{q_t}\!\left[(a_{i_n,r}^{(n)})^2\right]
\right]+\mathrm{const}
\notag\\
=\sum_{n=1}^N\sum_{i_n=1}^{I_n}
\left[
\frac{1}{2}\log\lambda_r
-\frac{\lambda_r}{2}
\left(
(\hat a_{i_n,r}^{(n)})^2
+[\m{\Sigma}_{i_n}^{(n)}]_{rr}
\right)
\right]+\mathrm{const}.
\label{eq:apd_lambda_der}
\end{align}
Differentiating with respect to $\lambda_r$ gives
\begin{equation}
\frac{\partial\widetilde{\mathcal Q}_{\lambda_r}}
{\partial\lambda_r}
=\frac{\sum_{n=1}^N I_n}{2\lambda_r}
-\frac{1}{2}
\sum_{n=1}^N\sum_{i_n=1}^{I_n}
\left(
(\hat a_{i_n,r}^{(n)})^2
+[\m{\Sigma}_{i_n}^{(n)}]_{rr}
\right).
\end{equation}
Hence
\begin{equation}
\lambda_r^{\mathrm{new}}
=
\frac{\sum_{n=1}^N I_n}
{\sum_{n=1}^N\sum_{i_n=1}^{I_n}
\left(
(\hat a_{i_n,r}^{(n)})^2
+[\m{\Sigma}_{i_n}^{(n)}]_{rr}
\right)}.
\end{equation}

\subsection{Derivation of the $v^w$ Update}
The part of the surrogate associated with the observed Gaussian likelihood is
\begin{equation}
\widetilde{\mathcal Q}_{v^w}
=-\frac{\|\ten{O}\|_1}{2}\log v^w
-\frac{1}{2v^w}
\sum_{\v{i}:o_{\v{i}}=1}
\E_{q_t}\!\left[(y_{\v{i}}-z_{\v{i}})^2\right]
+\mathrm{const}.
\end{equation}
Its stationary condition is
\begin{equation}
\frac{\partial\widetilde{\mathcal Q}_{v^w}}{\partial v^w}
=-\frac{\|\ten{O}\|_1}{2v^w}
+\frac{1}{2(v^w)^2}
\sum_{\v{i}:o_{\v{i}}=1}
\E_{q_t}\!\left[(y_{\v{i}}-z_{\v{i}})^2\right]
=0.
\label{eq:apd_vw_EM_deriv}
\end{equation}
Therefore,
\begin{equation}
(v^w)^{\mathrm{new}}
=\frac{1}{\|\ten{O}\|_1}
\sum_{\v{i}:o_{\v{i}}=1}
\left(
y_{\v{i}}^2
-2y_{\v{i}}\E_{q_t}[z_{\v{i}}]
+\E_{q_t}[z_{\v{i}}^2]
\right).
\label{eq:apd_deriv_vw}
\end{equation}
Under the factorization in $q_t$,
\begin{align}
\E_{q_t}[z_{\v{i}}]
&=\sum_{r=1}^R\prod_{n=1}^N
\hat a_{i_n,r}^{(n)}
=\hat z_{\v{i}},\\
\E_{q_t}[z_{\v{i}}^2]
&=\sum_{r=1}^R\sum_{s=1}^R
\prod_{n=1}^N
\E_{q_t}\!\left[
a_{i_n,r}^{(n)}a_{i_n,s}^{(n)}
\right]=\sum_{r=1}^R\sum_{s=1}^R
\prod_{n=1}^N
\left(
\hat a_{i_n,r}^{(n)}\hat a_{i_n,s}^{(n)}
+[\m{\Sigma}_{i_n}^{(n)}]_{rs}
\right).
\label{eq:apd_em_entry_second_moment}
\end{align}
Consequently, the vectorized update used in the main text is
\begin{align}
(v^w)^{\mathrm{new}}
=\frac{1}{\|\ten{O}\|_1}\bigg(
&\|\ten{Y}\|_F^2
-2\mathrm{vec}(\ten{Y})^{\T}\mathrm{vec}(\hat{\ten{Z}})+\mathrm{vec}(\ten{O})^{\T}
\s{K}(\m{B}^{(1)},\ldots,\m{B}^{(N)})
\v{1}_{R^2}
\bigg),
\end{align}
where $\m{B}^{(n)}$ stacks
$\mathrm{vec}(\hat{\v{a}}_{i_n}^{(n)\T}
\hat{\v{a}}_{i_n}^{(n)}+\m{\Sigma}_{i_n}^{(n)})$.
The row-wise Kronecker contraction $\s{K}(\cdot)$ evaluates
\eqref{eq:apd_em_entry_second_moment} for all tensor entries.
Because $\ten{Y}=\ten{O}\odot(\ten{Z}+\ten{W})$, the first two terms already
vanish at unobserved entries, while the explicit multiplication by
$\mathrm{vec}(\ten{O})$ masks the second-moment term.
\subsection{Approximate Predictive Variance for Missing Entries}
For a missing entry $\v{i}$ with $o_{\v{i}}=0$, the factorized Gaussian posterior gives
\begin{align}
\hat z_{\v{i}}
&=\sum_{r=1}^R\prod_{n=1}^N\hat a^{(n)}_{i_n,r}, \\
\hat v_{z,\v{i}}
&=\Bigg[
\sum_{r=1}^R\sum_{s=1}^R\prod_{n=1}^N
\left(
\hat a^{(n)}_{i_n,r}\hat a^{(n)}_{i_n,s}
+\Sigma^{(n)}_{i_n,rs}
\right)-\hat z_{\v{i}}^2
\Bigg]_+, \\
\hat v_{y,\v{i}}&=\hat v_{z,\v{i}}+v^w,
\end{align}
where $[x]_+=\max(x,0)$ guards against negative values caused by numerical roundoff.
The quantity $\hat v_{z,\v{i}}$ summarizes uncertainty in the missing latent entry, while $\hat v_{y,\v{i}}$ is the predictive variance of a future noisy observation.

\section{Computational Complexity Analysis}
\label{sec:app_complexity}
We count arithmetic operations in terms of the number of observed entries $\|\ten{O}\|_1$, the active rank $R$, the tensor order $N$, and the mode dimensions.
The count treats $N$ explicitly, suppresses constant factors, and assumes a sparse edge-list representation of the observations.
The bound stated in the main paper corresponds to the default sparse diagonal-reaction implementation used in the benchmark experiments.
We also count the full-matrix reaction to distinguish its cost from the field, precision, and denoising costs shared by both variants.

\subsection{CP-RAMP Updates}
For each observed entry, prefix--suffix Hadamard products, or an equivalent cached contraction, form the leave-one-mode product vectors for all target modes in $\mathcal{O}(NR)$ time.
Aggregating these vectors into all row fields therefore costs $\mathcal{O}(N\|\ten{O}\|_1R)$.
Accumulating their outer products into the local precision matrices costs $\mathcal{O}(N\|\ten{O}\|_1R^2)$.
Together, the row-field and precision updates cost
\begin{equation}
\mathcal{O}\!\left(N\|\ten{O}\|_1R+N\|\ten{O}\|_1R^2\right).
\label{eq:app_complexity_field_precision}
\end{equation}

For the mode-$n$ update in iteration $t$, let $s_h=t+1$ for $h<n$ and $s_h=t$ otherwise, as in the main-text algorithm. Define
\begin{equation}
\v{d}^{(n,k)}_{\v{j}}(t)
=\bigodot_{h\neq n,k}\hat{\v{a}}^{(h)}_{j_h}(s_h).
\label{eq:app_complexity_onsager_product}
\end{equation}
For every observed neighbor, target mode, and source mode $k\neq n$, the full Onsager reaction evaluates
$\diag(\v{d}^{(n,k)}_{\v{j}})\m{\Sigma}^{(k)}_{j_k}\diag(\v{d}^{(n,k)}_{\v{j}})$.
Its $(r,s)$ entry is $d^{(n,k)}_{\v{j},r}\Sigma^{(k)}_{j_k,rs}d^{(n,k)}_{\v{j},s}$, so evaluating the full matrix requires $\mathcal{O}(R^2)$ operations per contribution.
Its cost is
\begin{equation}
\mathcal{O}\!\left(N(N-1)\|\ten{O}\|_1R^2\right).
\label{eq:app_complexity_onsager_full}
\end{equation}

The default implementation keeps only $\diag(\m{\Sigma}^{(k)}_{j_k})$ in this reaction accumulation.
The resulting diagonal is represented by a length-$R$ vector whose $r$th entry is
$(d^{(n,k)}_{\v{j},r})^2\Sigma^{(k)}_{j_k,rr}$.
Specifically, let $\v{\omega}^{(n)}_{i_n}(t)=[\diag(\m{\Omega}^{(n)}_{i_n,\mathrm{fin}}(t))]^{\T}$, whose $r$th entry is
\begin{align}
    \omega^{(n)}_{i_n,r}(t)
    =\frac{1}{v^w}
    \sum_{\v{j}_{\setminus n}:o_{\v{j}}=1}\sum_{k\neq n}\Sigma^{(k)}_{j_k,rr}(s_k)
    \prod_{h\neq n,k}\big(\hat a^{(h)}_{j_h,r}(s_h)\big)^2.
    \label{eq:apd_onsager_coeff_diagonal}
\end{align}
The implemented field subtracts $\hat{\v{a}}^{(n)}_{i_n}(t)\odot\v{\omega}^{(n)}_{i_n}(t)$: the target row still has its iteration-start value when mode $n$ is visited. By contrast, the synchronous cavity correction in~\eqref{eq:apd_b_corrected} multiplies the target row at $t-1$.
This element-wise accumulation costs
\begin{equation}
\mathcal{O}\!\left(N(N-1)\|\ten{O}\|_1R\right).
\label{eq:app_complexity_onsager_diag}
\end{equation}
The restriction applies only to the Onsager accumulation: the Gaussian denoiser keeps full $R\times R$ local precision and covariance matrices.

The Gaussian denoiser stores a full $R\times R$ covariance block for each factor row.
Inverting the local precision matrices costs
\begin{equation}
\mathcal{O}\!\left(\Bigl(\sum_{n=1}^N I_n\Bigr)R^3\right).
\label{eq:app_complexity_denoiser}
\end{equation}
The ARD update costs $\mathcal{O}((\sum_{n=1}^N I_n)R)$.
Forming the row second moments costs $\mathcal{O}((\sum_{n=1}^N I_n)R^2)$.
Evaluating the expected squared reconstruction over observed entries for the noise update costs $\mathcal{O}(N\|\ten{O}\|_1R^2)$ because each entry uses the element-wise product of the mode-wise second-moment matrices.
Evaluating the pruning energies costs $\mathcal{O}((\sum_{n=1}^N I_n)R)$.

Combining the leading terms, the sparse diagonal-reaction implementation has per-iteration time complexity
\begin{equation}
\mathcal{O}\!\left(
N\|\ten{O}\|_1R^2
+N(N-1)\|\ten{O}\|_1R
+\Bigl(\sum_{n=1}^N I_n\Bigr)R^3
\right).
\label{eq:app_complexity_total_diag}
\end{equation}
For the full-reaction variant, the second term in~\eqref{eq:app_complexity_total_diag} is replaced by $\mathcal{O}(N(N-1)\|\ten{O}\|_1R^2)$.

The posterior means and full covariance blocks require
\begin{equation}
\mathcal{O}\!\left(\Bigl(\sum_{n=1}^N I_n\Bigr)R^2\right)
\label{eq:app_complexity_factor_memory}
\end{equation}
storage, while storing the sparse observations and their mode indices requires $\mathcal{O}(N\|\ten{O}\|_1)$ additional storage.
If the expected second moments in the noise update are accumulated in chunks of $B$ observed entries, the temporary workspace is $\mathcal{O}(BR^2)$.
Thus the total working memory is
\begin{equation}
\mathcal{O}\!\left(\Bigl(\sum_{n=1}^N I_n\Bigr)R^2+N\|\ten{O}\|_1+BR^2\right).
\label{eq:app_complexity_memory}
\end{equation}
For a bounded chunk size, this reduces to the storage order stated in the main text.
The full- and diagonal-reaction variants have the same storage order because both keep the full covariance blocks.
Materializing every entry of the reconstructed tensor is an optional output operation.
It adds $\mathcal{O}((\prod_{n=1}^N I_n)R)$ time and $\mathcal{O}(\prod_{n=1}^N I_n)$ memory, and is excluded from the working-memory count above.

\subsection{Comparison with Fully Bayesian CP Factorization (FBCP)}
FBCP~\cite{zhao2015bayesian} uses coordinate-ascent mean-field variational updates with dense $R\times R$ covariance blocks.
For each mode, its row covariance is formed from sums of Hadamard products of the expected second-moment matrices of the other $N-1$ modes over observed neighbors.
Under the same sparse-observation accounting, these covariance contractions cost
\begin{equation}
\mathcal{O}\!\left(N(N-1)\|\ten{O}\|_1R^2\right),
\label{eq:app_complexity_fbcp_contraction}
\end{equation}
and the row-wise covariance inversions cost $\mathcal{O}((\sum_{n=1}^N I_n)R^3)$.
Its hyperparameter and second-moment updates add terms of order $\mathcal{O}((\sum_{n=1}^N I_n)R^2+\|\ten{O}\|_1R^2)$, depending on which quantities are cached by the implementation.

Consequently, for fixed $N$ and dense covariance blocks, CP-RAMP and FBCP have comparable leading orders in the number of observed entries and in $R$.
The diagonal CP-RAMP form reduces the reaction-specific term from quadratic to linear in $R$, while its precision and denoiser terms remain quadratic and cubic, respectively.
The total wall-clock time is therefore determined by constants, memory access, and the number of iterations as well as by these asymptotic terms.
The timing tables provide the direct empirical comparison, including each method's initialization, stopping behavior, and iteration count as specified in the experimental setup.

\section{Additional Discussion on Experiments}
\label{sec:app_experiments}
\subsection{Experimental Setup}
\label{sec:apd_exp_setup}
The third-order cubic baseline trails reported in Figure~\ref{fig:apd_simu_res} ran on Windows 11 Enterprise 24H2 with an Intel i5-8500 processor and 16 GB memory.
The remaining original benchmarks ran on macOS Sequoia 15.2 with an Apple M2 Pro and 16 GB memory.
All experiments used MATLAB R2024b.
Unless a diagnostic states otherwise, their reported reference-implementation wall-clock times include initialization, preprocessing, and output-tensor materialization.

Unless stated otherwise, CP-RAMP uses the squared relative-change threshold $10^{-8}$, equivalent to a relative threshold of approximately $10^{-4}$, and at most 1000 iterations.
The prior-mismatch and rank/noise-learning experiments use the stricter squared threshold $10^{-10}$.
The reported runs use the Onsager-corrected update and initialize $v^w$ and all $\lambda_r$ to 1.
They keep full $R\times R$ posterior covariance blocks for the Gaussian denoiser and, unless stated otherwise, apply only the diagonal of the Onsager reaction.
The implemented reaction is given in~\eqref{eq:apd_onsager_coeff_diagonal}; among the reported experiments, the full reaction is used only in the corresponding ablation.
Each learned noise variance is floored at $\epsilon_w=10^{-6}$ before the next AMP iteration.
CP-RAMP uses neither damping nor reaction clipping in these benchmarks.

Unless an experiment specifies a fixed initial rank, rank-adaptive runs use $R_{\mathrm{init}}=\max_n I_n$ for synthetic data and the toy visualization, and $R_{\mathrm{init}}=50$ for real-data experiments.
Fixed-rank ablations use their stated ranks.
This initialization is separate from the formal SE analysis, which assumes fixed, known $R$, known noise parameters, and a Bayes-consistent initial law when the Nishimori reduction is used.
The original cubic and real-data experiments use $\alpha_{\mathrm{prune}}=0.1$.
The fourth-order benchmark uses 0.05.
Starting at iteration 2, the algorithm removes component $r$ when $e_r(t)=\sum_n\|\hat{\m{A}}^{(n)}_{:,r}(t)\|_2^2<\alpha_{\mathrm{prune}}\max_s e_s(t)$ and deletes the corresponding means and covariance blocks.

FBCP uses a tolerance of $10^{-6}$ and at most 1000 iterations, following \cite{zhao2015bayesian}.
Its stopping statistic is the relative change of the variational evidence lower bound.
Tensor-completion approximate message passing (TC-AMP) receives the true rank and uses a tolerance of $10^{-4}$ as in \cite{parker2014bilineara,parker2014bilinear,li2016approximate}.
Its implementation runs an AMP inner loop followed by one EM M-step and caps each inner loop at 1000 iterations.
FBCP is the closest variational baseline using the same Gaussian-ARD factor-prior family as CP-RAMP.
The fourth-order weighted CP alternating least squares (CP-ALS)~\cite{kolda2009tensor,acar2011scalable} and TC-AMP baselines receive the true rank.
TC-AMP unfolds a single tensor mode, applies expectation-maximization bilinear generalized approximate message passing (EM-BiG-AMP), and folds the matrix estimate back to the original shape; its noise variance is learned.
Generalized-hyperbolic probabilistic CPD (PCPD-GH)~\cite{cheng2022towards} is included only in the complete-observation benchmark.
Bayes-AMP, the complete-tensor Bayesian AMP implementation of~\citet{kadmon2018statistical}, receives both the true rank and true noise variance, following its original assumptions.
The rank-learning results below therefore compare inference mechanisms under the adopted Gaussian-ARD family.

The original synthetic and real-data baseline comparisons use random initialization, while the separate CP-GAMP comparison below uses its published default initializer.
The main-text SE trajectory comparison uses the matched Gaussian side-channel initialization $\m{Q}_{\v{a}}^{(n)}(0)=q_0\m{I}_R$ with $q_0=2\times10^{-2}$.
For synthetic data, each factor row is sampled from $\N(\v{0},\m{I}_R)$.
We add AWGN and sample the observation mask uniformly.
We define the SNR as $\mathrm{SNR}=10\log_{10}(\operatorname{Var}(\mathrm{vec}(\ten{Z}))/v^w)$, where the numerator is the empirical variance of the clean tensor entries, and the normalized root mean square error (NRMSE) as $\mathrm{NRMSE}=20\log_{10}(\|\hat{\ten{Z}}-\ten{Z}\|_F/\|\ten{Z}\|_F)$.

The synthetic baseline comparison uses third-order cubic tensors at 10 dB SNR and averages each point over 10 independently generated tensors.
It varies one property at a time: the mode dimension takes values $60$, $80$, $100$, and $120$ at rank 20 and observation ratio 0.2; the CP-rank takes values $5$, $10$, $15$, $20$, and $25$ for $100\times100\times100$ tensors at observation ratio 0.2; and the observation ratio ranges from 0.1 to 0.3 for $100\times100\times100$ rank-20 tensors.
TC-AMP receives the true CP-rank in these experiments, whereas CP-RAMP and FBCP estimate the rank during inference.

\subsection{Third-Order Cubic Baseline Comparison}
\begin{figure}[H]
    \centering
    \begin{minipage}[b]{0.3\textwidth}
        \includegraphics[width=\textwidth]{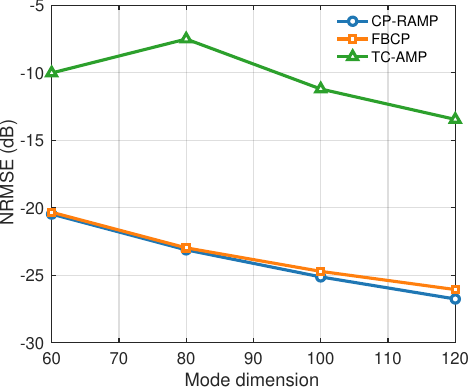}
    \end{minipage}
    \hfill
    \begin{minipage}[b]{0.3\textwidth}
        \includegraphics[width=\textwidth]{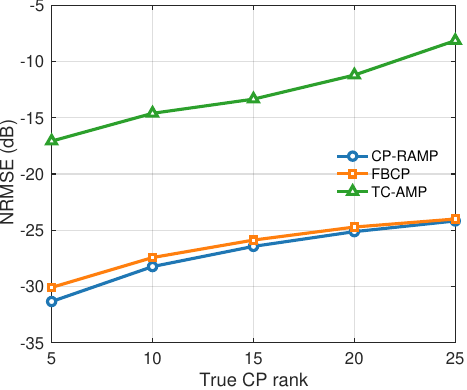}
    \end{minipage}
    \hfill
    \begin{minipage}[b]{0.3\textwidth}
        \includegraphics[width=\textwidth]{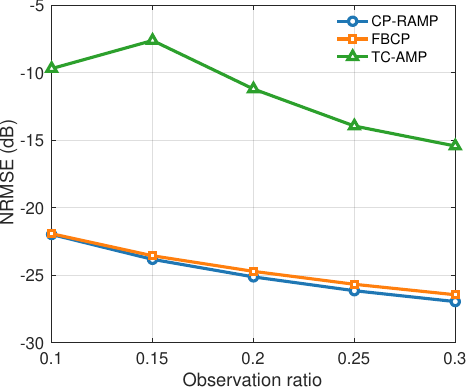}
    \end{minipage}
    \\
    \begin{minipage}[b]{0.3\textwidth}
        \includegraphics[width=\textwidth]{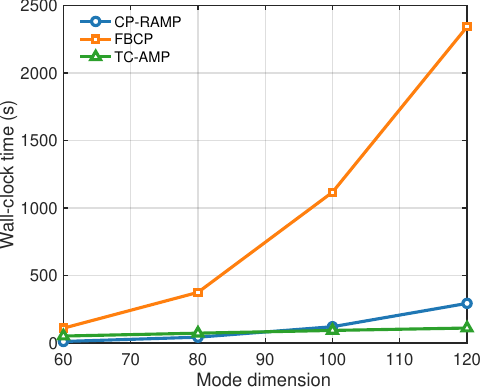}
    \end{minipage}
    \hfill
    \begin{minipage}[b]{0.3\textwidth}
        \includegraphics[width=\textwidth]{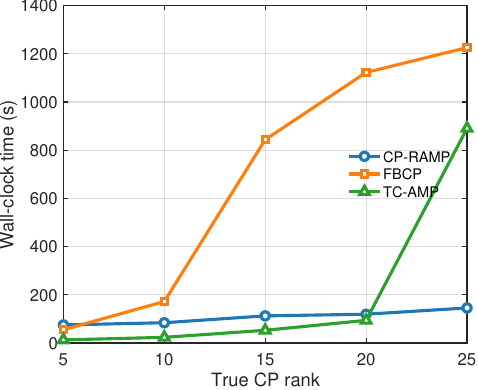}
    \end{minipage}
    \hfill
    \begin{minipage}[b]{0.3\textwidth}
        \includegraphics[width=\textwidth]{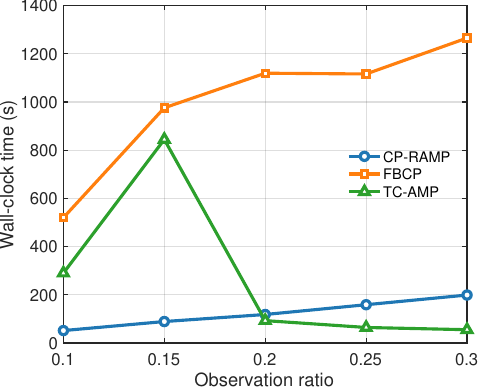}
    \end{minipage}
    \caption{Third-order tensor reconstruction at 10~dB SNR.
    Each point reports the mean over 10 independent random seeds.
    The upper row shows NRMSE and the lower row shows wall-clock time.
    \textbf{Left:} mode dimension at rank 20 and observation ratio 0.2; \textbf{Middle:} true rank for $100 \times 100 \times 100$ tensors at observation ratio 0.2; \textbf{Right:} observation ratio for $100 \times 100 \times 100$ rank-20 tensors.}
    \label{fig:apd_simu_res}
\end{figure}

Figure~\ref{fig:apd_simu_res} compares the three methods while varying mode dimension, true rank, and observation ratio.
CP-RAMP and FBCP have similar NRMSE, with CP-RAMP slightly lower at every plotted point.
TC-AMP is less accurate after unfolding.
CP-RAMP consistently requires less wall-clock time than FBCP, while its wall-clock time relative to TC-AMP depends on the setting.

\subsection{Complete-Observation Benchmark}
\label{sec:apd_complete_benchmark}
We generate fully observed cubic tensors with true rank 5 and 10~dB SNR, varying the common mode dimension from 30 to 60.
CP-RAMP learns the rank and noise variance.
PCPD-GH learns the effective rank, while Bayes-AMP receives the true rank and noise variance under its original complete-observation assumptions.
All methods use matched data and initialization seeds for each of the 10 trials.

\begin{table}[H]
\centering
\scriptsize
\renewcommand{\arraystretch}{1.08}
\setlength{\tabcolsep}{3.5pt}
\begin{tabular}{lrrrrrrrr}
\toprule
\multirow{2}{*}{Tensor Shape} & \multicolumn{3}{c}{CP-RAMP} & \multicolumn{3}{c}{PCPD-GH} & \multicolumn{2}{c}{Bayes-AMP} \\
\cmidrule(lr){2-4}\cmidrule(lr){5-7}\cmidrule(lr){8-9}
& NRMSE & Time & Exact Rank & NRMSE & Time & Exact Rank & NRMSE & Time \\
\midrule
$30 \times 30 \times 30$ & $-27.81 \pm 0.26$ & 0.027 & 90\% & $-27.86 \pm 0.29$ & 1.07 & 100\% & $-27.87 \pm 0.28$ & 0.22 \\
$40 \times 40 \times 40$ & $-30.20 \pm 0.44$ & 0.026 & 80\% & $-30.36 \pm 0.26$ & 1.98 & 100\% & $-30.37 \pm 0.25$ & 0.30 \\
$50 \times 50 \times 50$ & $-32.09 \pm 0.40$ & 0.056 & 80\% & $-32.24 \pm 0.18$ & 3.98 & 100\% & $-30.04 \pm 6.84$ & 0.55 \\
$60 \times 60 \times 60$ & $-33.69 \pm 0.26$ & 0.121 & 90\% & $-33.75 \pm 0.18$ & 7.66 & 100\% & $-28.84 \pm 10.46$ & 0.90 \\
\bottomrule
\end{tabular}
\caption{Complete-observation results over 10 trials. NRMSE entries report mean $\pm$ standard deviation in dB; times are mean wall-clock times in seconds; Exact Rank is the exact rank-recovery rate. Bayes-AMP receives the true rank and therefore has no rank-recovery statistic. PCPD-GH reaches its 1000-iteration limit in every trial, and Bayes-AMP executes its fixed 100 iterations. CP-RAMP uses 45--85 iterations on average.}
\label{tab:apd_complete_benchmark}
\end{table}

CP-RAMP and PCPD-GH attain mean NRMSE values within 0.16~dB of each other across all four mode dimensions, while CP-RAMP is approximately 40--76 times faster.
PCPD-GH recovers the exact rank in every trial, compared with 80--90\% for CP-RAMP.
Bayes-AMP is comparably accurate at mode dimensions 30 and 40, but has higher mean NRMSE and substantially larger standard deviations at mode dimensions 50 and 60.

\subsection{Fourth-Order Non-Cubic Completion}
\label{sec:apd_fourth_order}
The primary fourth-order tensors have shape $20\times30\times40\times50$, true rank 5, and 10~dB SNR.
We scan observation ratios $\{0.1,0.2,0.3,0.5\}$.
FBCP stops on relative evidence-lower-bound change.
Weighted CP-ALS and TC-AMP receive the true rank 5, and TC-AMP learns its noise variance through EM-BiG-AMP.

\begin{figure}[H]
    \centering
    \includegraphics[width=0.72\textwidth]{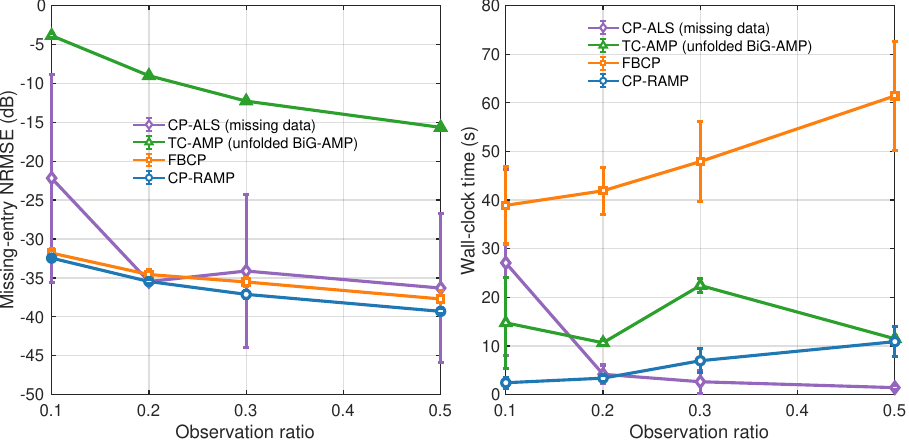}
    \caption{Fourth-order non-cubic completion on $20\times30\times40\times50$ tensors. Error bars show mean and standard deviation over 10 trials. CP-ALS has large error bars at observation ratios 0.1, 0.3, and 0.5 because some random initializations converge to inferior local solutions.}
    \label{fig:apd_fourth_order}
\end{figure}

\begin{table}[H]
\centering
\scriptsize
\renewcommand{\arraystretch}{1.08}
\setlength{\tabcolsep}{4pt}
\begin{tabular}{lcccc}
\toprule
Obs. Ratio & CP-RAMP adaptive & FBCP adaptive & CP-ALS oracle & TC-AMP oracle \\
\midrule
0.1 & $-32.46 \pm 0.22/2.44$ & $-31.82 \pm 0.58/38.92$ & $-22.27 \pm 13.25/27.09$ & $-4.24 \pm 0.30/14.76$ \\
0.2 & $-35.47 \pm 0.24/3.39$ & $-34.57 \pm 0.58/41.92$ & $-35.47 \pm 0.25/4.18$ & $-9.61 \pm 0.15/10.66$ \\
0.3 & $-37.12 \pm 0.54/6.97$ & $-35.52 \pm 0.54/47.92$ & $-34.11 \pm 9.88/2.65$ & $-12.93 \pm 0.10/22.45$ \\
0.5 & $-39.31 \pm 0.33/10.89$ & $-37.72 \pm 1.05/61.43$ & $-36.32 \pm 9.56/1.44$ & $-16.33 \pm 0.04/11.48$ \\
\bottomrule
\end{tabular}
\caption{Primary fourth-order benchmark over 10 trials. Each entry reports mean NRMSE $\pm$ standard deviation in dB/mean wall-clock time in seconds. CP-RAMP recovers rank 5 in 100\%, 100\%, 90\%, and 100\% of trials; FBCP's corresponding rates are 20\%, 10\%, 0\%, and 10\%.}
\label{tab:apd_fourth_order}
\end{table}

At observation ratios 0.1, 0.2, 0.3, and 0.5, CP-RAMP uses 17.8, 14.3, 17.8, and 13.6 iterations on average.
FBCP uses 64.1--81.6 iterations and estimates mean ranks 6.0, 6.7, 8.4, and 8.4.
As a second-shape check, on $16\times24\times32\times40$ tensors at observation ratio 0.2, CP-RAMP obtains $-32.45 \pm 0.27$~dB in 1.32~s with 100\% exact rank recovery.
FBCP obtains $-31.41 \pm 0.34$~dB in 12.07~s and estimates rank 6.8 on average; oracle CP-ALS obtains $-26.76 \pm 12.25$~dB in 5.79~s, and oracle TC-AMP obtains $-7.97 \pm 0.34$~dB in 6.18~s.

\subsection{Error versus Wall-Clock Time and Peak Memory}
\label{sec:apd_efficiency_diagnostics}
Final wall-clock time can depend on method-specific stopping rules.
We therefore record NRMSE against elapsed wall-clock time on the $100\times100\times100$, rank-20, observation-ratio-0.2 setting and the $20\times30\times40\times50$, rank-5, observation-ratio-0.2 setting.
The target time is the first time at which full-tensor NRMSE falls below $-20$~dB.
All values are single-threaded reference-implementation measurements over 10 paired trials.
For the fourth-order case, these trajectories were collected in separate instrumented reruns of the configuration in Table~\ref{tab:apd_fourth_order}. The final NRMSE values agree, while the wall-clock averages differ because the timing measurements were repeated.

\begin{figure}[H]
    \centering
    \includegraphics[width=0.9\textwidth]{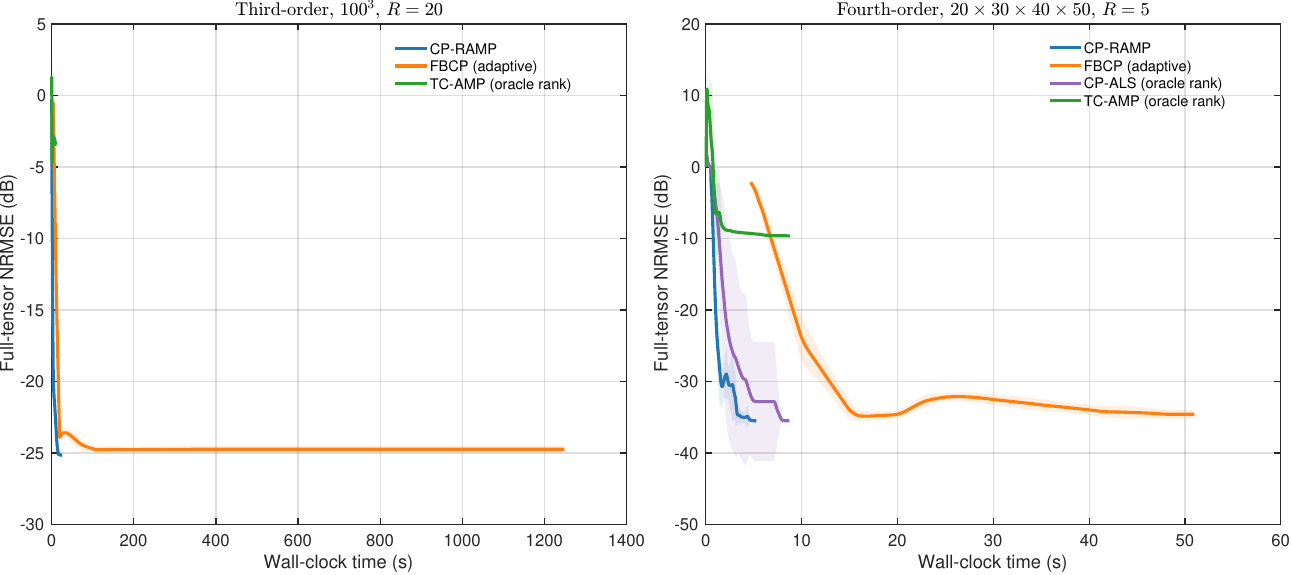}
    \caption{Full-tensor NRMSE versus wall-clock time. Lines show mean trajectories and shaded regions show across-trial variability. CP-ALS is included only in the fourth-order case.}
    \label{fig:apd_error_vs_time}
\end{figure}

On the third-order case, CP-RAMP reaches $-20$~dB in 4.75~s and finishes at $-25.15 \pm 0.09$~dB in 17.95~s.
FBCP reaches the same target in 15.89~s and finishes at $-24.73 \pm 0.22$~dB in 939.64~s.
Oracle TC-AMP finishes in 14.88~s but remains at $-3.44 \pm 0.07$~dB and never reaches the target.
On the fourth-order case, CP-RAMP reaches the target in 1.17~s and finishes at $-35.47 \pm 0.24$~dB in 4.02~s.
The corresponding target/final times are 11.20/45.00~s for FBCP and 2.80/3.99~s for oracle CP-ALS.
Oracle TC-AMP finishes at $-9.61 \pm 0.15$~dB in 10.83~s and does not reach $-20$~dB.

We separately measure peak resident-set size (RSS) in fresh single-threaded MATLAB processes.
The \emph{factor-stop} variant evaluates convergence from CP factors without constructing the full estimate each iteration, while the \emph{materialized-stop} variant constructs that tensor.
Both variants return identical final NRMSE, estimated rank, and iteration count for every paired run.

\begin{figure}[H]
    \centering
    \includegraphics[width=0.9\textwidth]{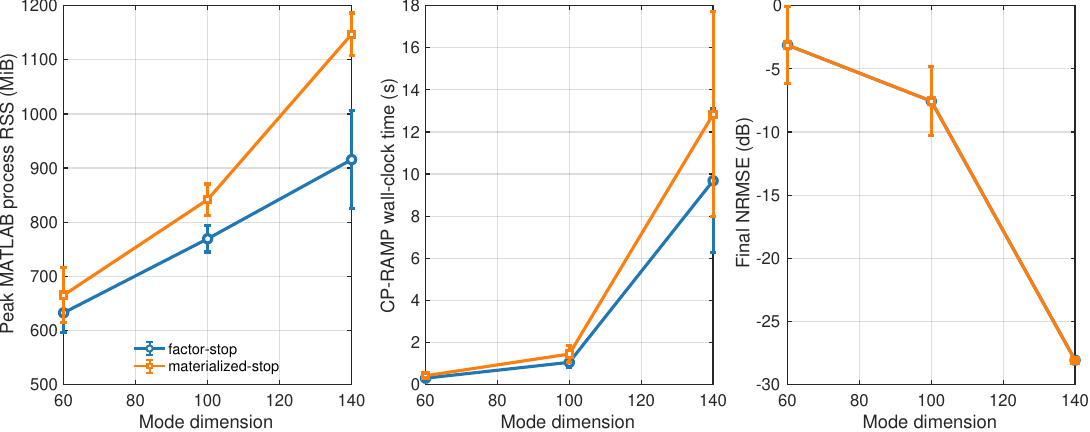}
    \caption{Peak process RSS, wall-clock time, and final NRMSE with factor-based and materialized-tensor stopping. Each point summarizes five fresh-process runs. Peak RSS includes MATLAB process startup, path setup, data generation, inference, and result serialization.}
    \label{fig:apd_peak_memory}
\end{figure}

At mode dimension 140, factor-based stopping reduces mean peak RSS from 1147.2 to 915.6~MiB (20.2\%) and mean wall-clock time from 12.83 to 9.68~s (24.5\%), while both variants attain $-28.06 \pm 0.05$~dB.
The cases with mode dimensions 60 and 100 attain only $-3.13$ and $-7.56$~dB under this rank-10, observation-ratio-0.1 configuration.
These smaller cases remain in an uninformative recovery basin, so they establish the memory trend.

\paragraph{Separate CP-GAMP comparison.}
On $100^3$ tensors of rank 20 at 20\% observation and 10~dB SNR, CP-RAMP and CP-GAMP~\cite{cheng2026cpgamp} both start at rank 100. CP-RAMP runs undamped and CP-GAMP uses its default step of 0.05. All ten paired trials per method reach $-20$~dB. The mean time to that target is 13.00~s for CP-RAMP and 92.92~s for CP-GAMP, and mean total runtime is 24.05 and 115.51~s, respectively. Mean full-tensor NRMSE is $-25.152$ and $-24.435$~dB. These implementation timings include setup and final reconstruction.

\subsection{Onsager Ablation}
\label{sec:apd_onsager_ablation}
We compare no reaction, the diagonal reaction, and the full reaction on $60 \times 60 \times 60$ tensors with true rank 10, initial rank 60, observation ratio 0.3, and 10~dB SNR.

\begin{table}[H]
\centering
\small
\renewcommand{\arraystretch}{1.08}
\setlength{\tabcolsep}{6pt}
\begin{tabular}{lrrrr}
\toprule
Variant & NRMSE & Exact Rank & Time (s) & Iterations \\
\midrule
Off      & $-23.00 \pm 2.17$ & 30\%  & 34.59 & 251.8 \\
Diagonal & $-25.44 \pm 0.16$ & 100\% & 1.96  & 21.5 \\
Full     & $-25.44 \pm 0.16$ & 100\% & 5.50  & 42.8 \\
\bottomrule
\end{tabular}
\caption{Onsager ablation over 10 trials. NRMSE entries report mean $\pm$ standard deviation in dB; wall-clock times and iteration counts are means. All variants satisfy the stopping criterion without divergence, but the no-reaction variant requires substantially more time and iterations and recovers the correct rank less often.}
\label{tab:apd_onsager_ablation}
\end{table}

The diagonal variant matches the full reaction in final NRMSE and exact-rank recovery while requiring about half as many iterations and less wall-clock time.
The iteration and wall-clock trajectories in the main paper's computational-ablation figure support using the diagonal reaction as an implementation approximation in the larger experiments.

\subsection{Finite-SNR Onsager-Form Ablation}
\label{sec:apd_onsager_form}
The dense-limit cavity calculation contains a local $y_{\v{i}}^2$ factor before self-averaging.
We compare the implemented self-averaged diagonal reaction with no reaction, the unaveraged $y_{\v{i}}^2$-weighted diagonal form, and a clipped $y_{\v{i}}^2$-weighted form.
The experiment uses $40\times40\times40$ tensors with true rank 5, initial rank 10, observation ratio 0.2, and SNRs of 0, 10, and 20~dB.
Each point summarizes 10 paired trials.

\begin{figure}[H]
    \centering
    \includegraphics[width=0.78\textwidth]{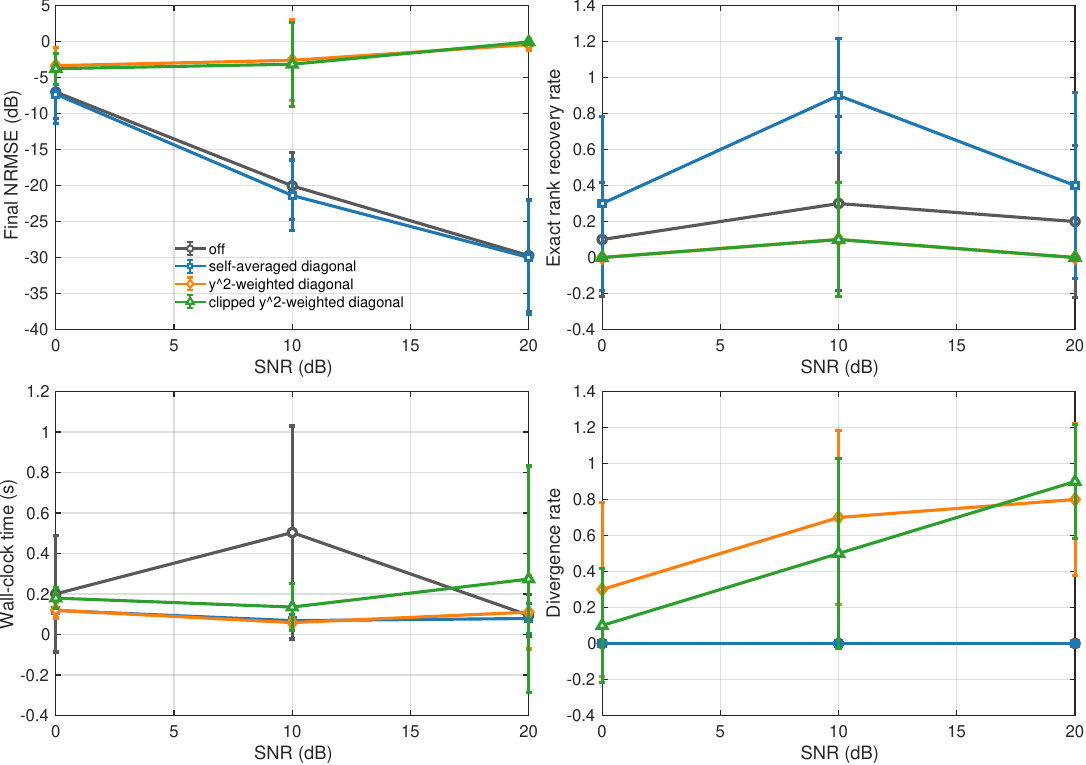}
    \caption{Finite-SNR reaction-form ablation. Error bars show mean and standard deviation over 10 trials. Reconstruction success means final NRMSE below $-10$~dB; divergence is recorded separately from a finite but inaccurate result.}
    \label{fig:apd_onsager_form}
\end{figure}

At 10~dB, the self-averaged form obtains $-21.38 \pm 4.92$~dB, 90\% exact-rank recovery, and 90\% reconstruction success in 0.068~s and 14.9 iterations.
Turning the reaction off gives $-20.04 \pm 4.62$~dB, 30\% exact-rank recovery, and 90\% reconstruction success, but requires 0.504~s and 101.9 iterations.
The unaveraged and clipped $y_{\v{i}}^2$ forms obtain only $-2.60$ and $-3.15$~dB, with divergence rates of 70\% and 50\%.
At 20~dB, the off and self-averaged variants attain $-29.73$ and $-29.98$~dB with 90\% reconstruction success, whereas both $y_{\v{i}}^2$ variants remain near 0~dB and diverge in 80\%--90\% of trials.
At 0~dB no variant is uniformly reliable, but the self-averaged form has the highest exact-rank rate (30\%) and matches the off variant's 30\% reconstruction-success rate.
The finite-dimensional results favor self-averaging as a stable normalization.

\subsection{State-Evolution Scaling with Mode Dimension and Initialization}
\label{sec:apd_se_scaling}
We fix rank 5, observation ratio 0.3, and 10~dB SNR and compare mode dimensions 50, 100, and 150 over 20 trials.
Both empirical CP-RAMP and SE use the known rank, prior variance, and noise variance for 300 iterations.
The matched Gaussian side-channel initialization is
\begin{equation}
\hat{\m{A}}^{(n)}(0)
=q_0\m{A}_0^{(n)}+\sqrt{q_0(1-q_0)}\,\boldsymbol{\Xi}^{(n)},
\qquad q_0=2\times10^{-2},
\end{equation}
with independent standard-Gaussian $\boldsymbol{\Xi}^{(n)}$.

\begin{figure}[H]
    \centering
    \includegraphics[width=0.92\textwidth]{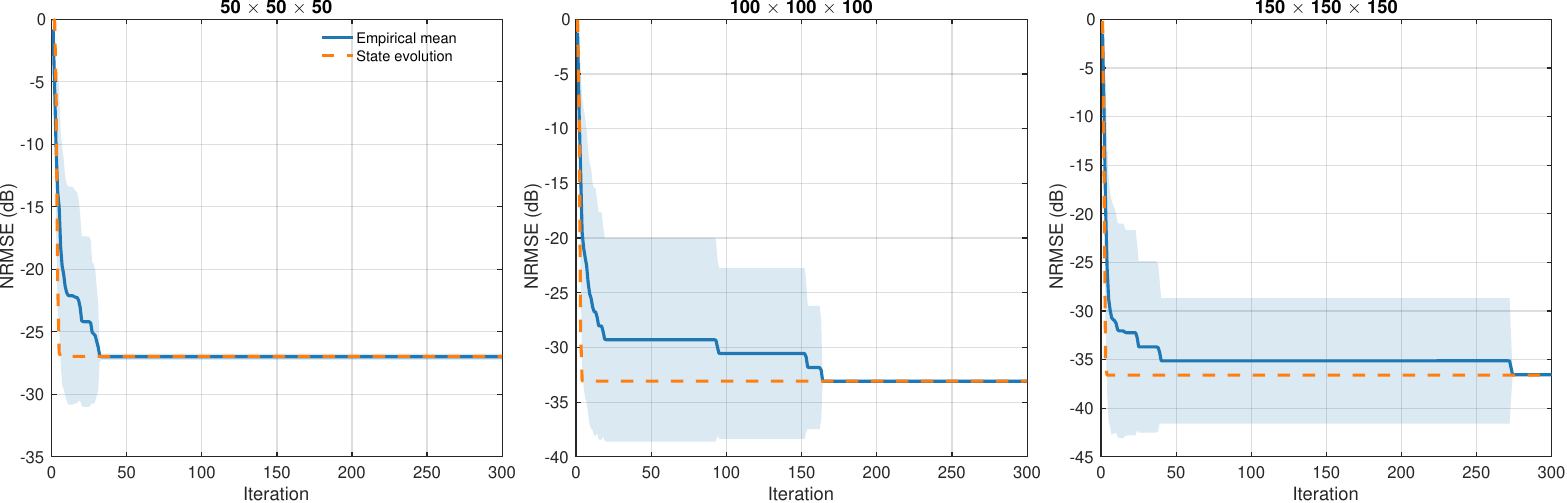}
    \caption{Empirical CP-RAMP and formal SE trajectories over 20 trials. Solid lines and bands show the empirical mean and standard deviation, and dashed lines show SE. The bands include both promptly recovered and delayed-transition empirical trajectories.}
    \label{fig:apd_se_size_trajectories}
\end{figure}

\begin{table}[H]
\centering
\small
\renewcommand{\arraystretch}{1.08}
\setlength{\tabcolsep}{5pt}
\begin{tabular}{rrrrrr}
\toprule
Mode Dimension & Initialization & Recovery & Empirical$^\star$ & SE$^\star$ & Gap$^\star$ \\
\midrule
50  & matched & 100\% & $-26.99 \pm 0.26$ & $-26.96 \pm 0.68$ & $0.58 \pm 0.50$ \\
100 & matched & 100\% & $-33.09 \pm 0.14$ & $-33.08 \pm 0.52$ & $0.43 \pm 0.33$ \\
150 & matched & 100\% & $-36.56 \pm 0.12$ & $-36.60 \pm 0.43$ & $0.38 \pm 0.28$ \\
100 & random  & 100\% & $-33.07 \pm 0.14$ & -- & -- \\
\bottomrule
\end{tabular}
\caption{Final SE statistics across mode dimensions. Recovery means empirical NRMSE below $-10$~dB. The starred columns report mean $\pm$ standard deviation in dB. All empirical runs satisfy the recovery criterion by iteration 300. SE is not assigned to the random initialization.}
\label{tab:apd_se_scaling}
\end{table}

\begin{figure}[H]
    \centering
    \begin{minipage}[b]{0.48\textwidth}
        \includegraphics[width=\textwidth]{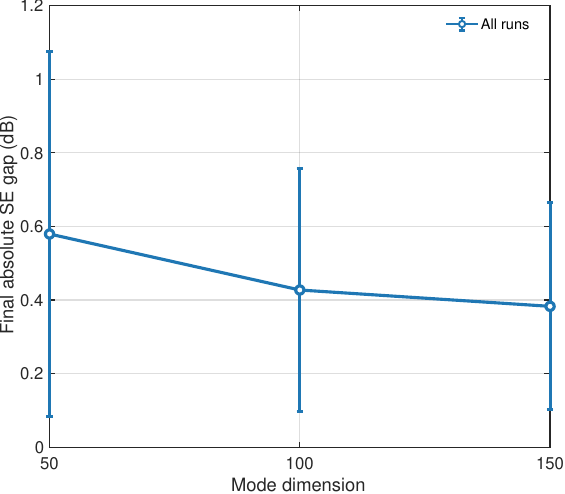}
    \end{minipage}
    \hfill
    \begin{minipage}[b]{0.48\textwidth}
        \includegraphics[width=\textwidth]{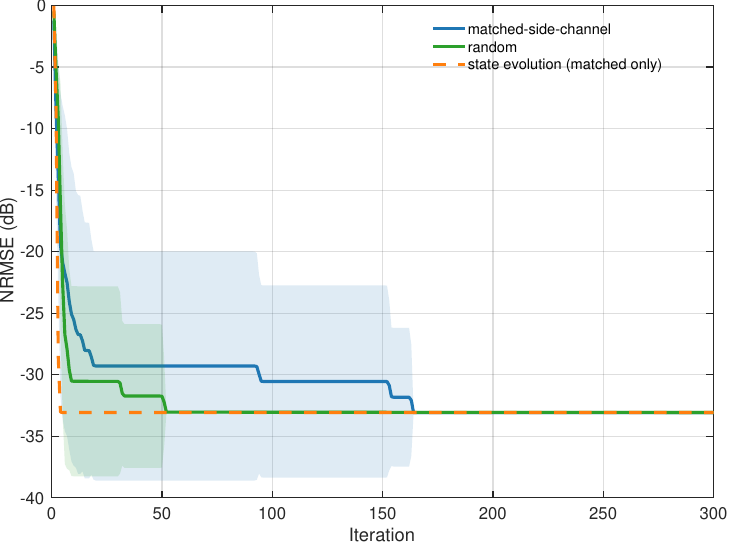}
    \end{minipage}
    \caption{\textbf{Left:} final empirical--SE gap versus mode dimension. \textbf{Right:} matched and random empirical trajectories at mode dimension 100.}
    \label{fig:apd_se_gap_initialization}
\end{figure}

All runs reach the informative basin within 300 iterations.
The mean final empirical--SE gap decreases from 0.58 to 0.43 and 0.38~dB as the mode dimension grows.
Several trajectories exhibit delayed transitions. And the latest crosses $-10$~dB at iteration 273 for mode dimension 150.
At mode dimension 100, matched and random initialization have similar terminal NRMSE and both attain 100\% recovery.

\subsection{Positive Normalized Noise: Formal Recursion and Noise Learning}
\label{sec:apd_em_check}
We tested whether the formal recursion and the practical update track SE under positive normalized noise. For $100^3$ tensors, $R=5$, $\rho=0.3$, $\tau_n=0.002$, and matched initialization $q_0=0.02$, the synchronous mixed-time update~\eqref{eq:apd_b_corrected} with precision~\eqref{eq:apd_S_corrected} gives mean full-tensor NRMSE $31.22$~dB after 40 iterations using observed $y^2$ weights, or $32.16$~dB with self-averaged weights. Neither version reaches $-10$~dB at the endpoint in any of the ten trials. The practical sequential update gives $-16.16$~dB (9/10 below $-10$~dB), versus $-16.99$~dB for leading-order SE. All ten outputs for each of these three algorithms are finite and included.

In a separate 100-iteration check at the same dimensions and normalized noise, we kept rank and prior fixed and disabled ARD and pruning. In the noise-only EM arm, each SE step used the noise variance actually used for that iteration's factor update. SE evolved its own overlaps from $q_0$, without being reset to empirical overlaps. The final mean absolute NRMSE gap was $0.430$~dB with noise learning and $0.431$~dB in the paired known-noise control (ten trials per arm, no numerical failures). Empirical recovery lagged the plug-in prediction on average. This diagnostic tests an endpoint with estimated noise.

\subsection{Prior-Variance Mismatch}
\label{sec:apd_prior_mismatch}
We test fixed and learned prior variances on $40 \times 40 \times 40$ rank-5 tensors at observation ratio 0.2, 10~dB SNR, and initial rank 20.
The true factor variance is one.

\begin{table}[H]
\centering
\small
\renewcommand{\arraystretch}{1.08}
\setlength{\tabcolsep}{6pt}
\begin{tabular}{lrrrrrr}
\toprule
\multirow{2}{*}{Initial Variance} & \multicolumn{3}{c}{Fixed Prior} & \multicolumn{3}{c}{Learned Prior} \\
\cmidrule(lr){2-4}\cmidrule(lr){5-7}
& NRMSE & Exact Rank & Recovery & NRMSE & Exact Rank & Recovery \\
\midrule
0.01 & $0.00 \pm 0.00$ & 0\% & 0\% & $0.00 \pm 0.00$ & 0\% & 0\% \\
0.1  & $0.00 \pm 0.00$ & 0\% & 0\% & $0.00 \pm 0.00$ & 0\% & 0\% \\
1    & $-23.00 \pm 0.25$ & 100\% & 100\% & $-23.03 \pm 0.26$ & 100\% & 100\% \\
10   & $-5.01 \pm 9.64$ & 20\% & 40\% & $-23.03 \pm 0.25$ & 100\% & 100\% \\
100  & $-0.18 \pm 0.42$ & 0\% & 20\% & $-23.03 \pm 0.25$ & 100\% & 100\% \\
\bottomrule
\end{tabular}
\caption{Prior-variance mismatch over 10 trials. NRMSE entries report mean $\pm$ standard deviation in dB. Exact Rank is the exact rank-recovery rate, and Recovery is the reconstruction-success rate.}
\label{tab:apd_prior_mismatch}
\end{table}

Learning corrects initial variances of 10 and 100 and reduces the mean iteration count to approximately 17--18.
Initial variances 0.01 and 0.1 drive both variants to a zero reconstruction after five iterations.
The result therefore supports robustness to prior-scale overestimation, not to severe underestimation.

\subsection{Laplace-Noise Mismatch}
\label{sec:apd_laplace_mismatch}
The likelihood remains Gaussian while data are generated with either Gaussian or variance-matched Laplace noise on $40 \times 40 \times 40$ rank-5 tensors at observation ratio 0.2 and initial rank 20.

\begin{table}[H]
\centering
\small
\renewcommand{\arraystretch}{1.08}
\setlength{\tabcolsep}{5pt}
\begin{tabular}{lrrrrrr}
\toprule
\multirow{2}{*}{SNR (dB)} & \multicolumn{3}{c}{Gaussian Noise} & \multicolumn{3}{c}{Laplace Noise} \\
\cmidrule(lr){2-4}\cmidrule(lr){5-7}
& NRMSE & Exact Rank & Noise Error & NRMSE & Exact Rank & Noise Error \\
\midrule
0  & $-10.86 \pm 3.55$ & 70\%  & 7.64\% & $-11.00 \pm 2.93$ & 60\%  & 7.69\% \\
5  & $-18.01 \pm 0.26$ & 100\% & 0.87\% & $-18.18 \pm 0.34$ & 100\% & 2.11\% \\
10 & $-23.03 \pm 0.26$ & 100\% & 0.87\% & $-23.16 \pm 0.32$ & 100\% & 2.08\% \\
20 & $-32.67 \pm 0.74$ & 60\%  & 0.84\% & $-32.61 \pm 0.77$ & 50\%  & 2.08\% \\
\bottomrule
\end{tabular}
\caption{Gaussian-likelihood mismatch under Laplace noise over 10 trials. NRMSE entries report mean $\pm$ standard deviation in dB; Exact Rank is the exact rank-recovery rate; Noise Error is the mean relative error of the learned noise variance.}
\label{tab:apd_laplace_mismatch}
\end{table}

The reconstruction difference between Gaussian and Laplace noise is below 0.17~dB at every tested SNR.
At 5--20~dB, Laplace noise increases the noise-variance relative error from about 0.84--0.87\% to about 2.08--2.11\%.
Thus, the Gaussian likelihood remains useful for reconstruction in this variance-matched experiment, although its variance estimate is less accurate under heavy-tailed noise.

\begin{figure}[H]
    \centering
    \begin{minipage}[b]{0.48\textwidth}
        \includegraphics[width=\textwidth]{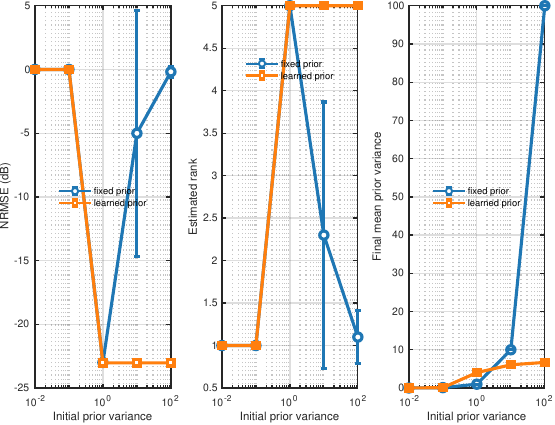}
    \end{minipage}
    \hfill
    \begin{minipage}[b]{0.48\textwidth}
        \includegraphics[width=\textwidth]{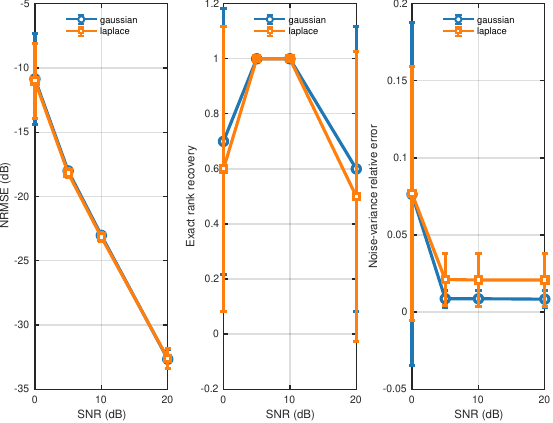}
    \end{minipage}
    \caption{Statistical robustness experiments. \textbf{Left:} fixed and learned prior variance. \textbf{Right:} Gaussian-likelihood performance under Gaussian and Laplace noise.}
    \label{fig:apd_statistical_robustness}
\end{figure}

\subsection{Joint Rank and Noise Learning}
\label{sec:apd_rank_noise_learning}
We vary true rank and SNR on $50 \times 50 \times 50$ tensors at observation ratio 0.2 and initial rank 25.
Table~\ref{tab:apd_rank_noise_learning} shows reconstruction error, final rank, exact-rank recovery, and noise-variance error.

\begin{table}[H]
\centering
\scriptsize
\renewcommand{\arraystretch}{1.06}
\setlength{\tabcolsep}{5pt}
\begin{tabular}{rrrrrr}
\toprule
$R$ & SNR (dB) & NRMSE & $\widehat R$ & Exact Rank & Noise Error \\
\midrule
3 & 0 & $-17.24 \pm 0.19$ & 3.0 & 10/10 & 0.72\% \\
3 & 5 & $-22.23 \pm 0.19$ & 3.0 & 10/10 & 0.72\% \\
3 & 10 & $-27.22 \pm 0.19$ & 3.0 & 10/10 & 0.72\% \\
3 & 20 & $-37.24 \pm 0.20$ & 3.0 & 9/10 & 0.76\% \\
5 & 0 & $-15.04 \pm 0.22$ & 5.0 & 10/10 & 0.78\% \\
5 & 5 & $-20.02 \pm 0.23$ & 5.0 & 10/10 & 0.78\% \\
5 & 10 & $-25.02 \pm 0.23$ & 5.0 & 10/10 & 0.78\% \\
5 & 20 & $-35.01 \pm 0.24$ & 5.0 & 10/10 & 0.78\% \\
8 & 0 & $-5.67 \pm 2.22$ & 5.3 & 0/10 & 26.08\% \\
8 & 5 & $-18.06 \pm 0.19$ & 8.0 & 10/10 & 0.83\% \\
8 & 10 & $-23.06 \pm 0.19$ & 8.0 & 10/10 & 0.82\% \\
8 & 20 & $-33.07 \pm 0.20$ & 8.0 & 10/10 & 0.81\% \\
10 & 0 & $-2.94 \pm 1.16$ & 4.1 & 0/10 & 49.89\% \\
10 & 5 & $-8.31 \pm 4.73$ & 7.5 & 2/10 & 59.31\% \\
10 & 10 & $-17.70 \pm 5.75$ & 9.5 & 6/10 & 30.47\% \\
10 & 20 & $-30.21 \pm 5.55$ & 10.0 & 8/10 & 36.56\% \\
\bottomrule
\end{tabular}
\caption{Joint rank and noise learning. Exact Rank counts all ten attempts. NRMSE (mean $\pm$ SD in dB), mean kept rank $\widehat R$, and mean relative noise-variance error use all finite completed runs: 9 at $R=3$, 20~dB and 10 elsewhere.}
\label{tab:apd_rank_noise_learning}
\end{table}

Rank 5 is recovered in all 40 trials, and rank 3 in 39 of 40.
Rank 8 requires at least 5~dB for reliable recovery, and rank 10 remains difficult: exact recovery rises from 0\% at 0~dB to 80\% at 20~dB while the noise estimate remains biased.
These results delimit the regime in which the joint learning mechanism is reliable.

\begin{figure}[H]
    \centering
    \includegraphics[width=0.72\textwidth]{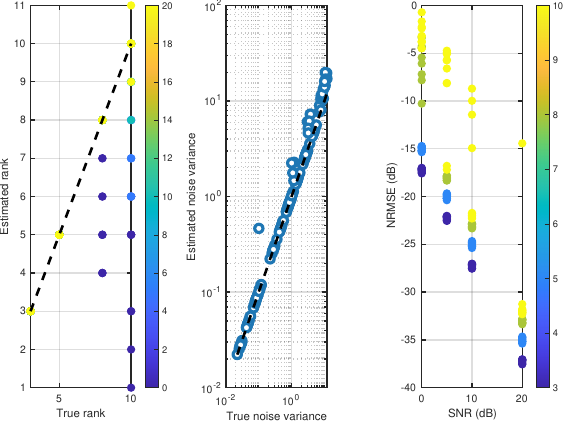}
    \caption{Joint rank/noise-learning accuracy versus true rank and SNR. Markers show the 159 completed trials among 160 attempts. The non-finite result has no point to plot and remains in the exact-rank denominator of Table~\ref{tab:apd_rank_noise_learning}.}
    \label{fig:apd_rank_noise_learning}
\end{figure}

\subsection{Predictive-Interval Calibration}
\label{sec:apd_predictive_calibration}
For missing entries, we form Gaussian predictive intervals from the returned factor means, factor covariance blocks, and learned noise variance.
The intervals target an independently generated future noisy observation.
We test $40\times40\times40$ rank-5 tensors at observation ratio 0.2 and initial rank 20 over 10 trials per SNR and report empirical coverage, interval width, mean Gaussian negative log-likelihood (NLL), and latent NRMSE.

\begin{table}[H]
\centering
\small
\renewcommand{\arraystretch}{1.08}
\setlength{\tabcolsep}{5pt}
\begin{tabular}{rrrrrrrr}
\toprule
SNR (dB) & Cov.\ 90\% & Cov.\ 95\% & Width 90\% & Width 95\% & NLL & Latent NRMSE & Completed \\
\midrule
0  & 0.9003 & 0.9498 & 7.803 & 9.298 & 2.280 & $-11.06$ & 10/10 \\
5  & 0.8999 & 0.9501 & 4.287 & 5.108 & 1.682 & $-17.88$ & 10/10 \\
10 & 0.8997 & 0.9501 & 2.410 & 2.872 & 1.106 & $-22.88$ & 10/10 \\
20 & 0.8993 & 0.9500 & 0.768 & 0.915 & $-0.037$ & $-32.45$ & 9/10 \\
\bottomrule
\end{tabular}
\caption{Predictive calibration on held-out entries. Coverage and interval width concern future noisy observations. Gaussian negative log-likelihood (NLL), coverage, width, and latent NRMSE (dB) are means over completed runs.}
\label{tab:apd_predictive_calibration}
\end{table}

The empirical coverages remain within 0.001 of the nominal 90\% and 95\% levels in every SNR group, and the interval widths shrink with the noise level.
The variance-clamp fraction is zero in all completed runs.
These results support predictive calibration on the completed runs under the matched Gaussian model.

\subsection{Hyperparameter-Learning Ablation}
Table~\ref{tab:apd_hyperparameter_ablation} gives the numerical results of the hyperparameter-learning ablation.
The four configurations have nearly identical mean NRMSE and across-run variability over the tested observation ratios.
\begin{table}[H]
\centering
\small
\renewcommand{\arraystretch}{1.08}
\setlength{\tabcolsep}{5pt}
\begin{tabular*}{0.92\textwidth}{@{\extracolsep{\fill}}lcccc@{}}
\toprule
\multirow{2}{*}{Obs. Ratio} & \multicolumn{4}{c}{Noise Setting / Rank Setting} \\
\cmidrule(lr){2-5}
& L/L & F/L & L/F & F/F \\
\midrule
0.10 & $-21.955 \pm 0.043$ & $-21.954 \pm 0.043$ & $-21.954 \pm 0.043$ & $-21.954 \pm 0.043$ \\
0.15 & $-23.809 \pm 0.046$ & $-23.809 \pm 0.046$ & $-23.809 \pm 0.046$ & $-23.808 \pm 0.046$ \\
0.20 & $-25.116 \pm 0.066$ & $-25.116 \pm 0.065$ & $-25.116 \pm 0.065$ & $-25.116 \pm 0.065$ \\
0.25 & $-26.135 \pm 0.065$ & $-26.134 \pm 0.065$ & $-26.134 \pm 0.065$ & $-26.134 \pm 0.064$ \\
0.30 & $-26.926 \pm 0.061$ & $-26.926 \pm 0.061$ & $-26.920 \pm 0.058$ & $-26.926 \pm 0.060$ \\
\bottomrule
\end{tabular*}
\caption{Hyperparameter-learning ablation for $100\times100\times100$ rank-20 tensor reconstruction at 10~dB SNR.
Each entry reports mean NRMSE $\pm$ standard deviation in dB over 10 independent tensors.
``L'' and ``F'' denote learned and fixed, respectively; within each pair, the first letter refers to the noise variance and the second to the rank.}
\label{tab:apd_hyperparameter_ablation}
\end{table}
\subsection{CP-Rank Learning}
\begin{figure}[H]
    \centering
    \begin{minipage}[b]{0.3\textwidth}
        \includegraphics[width=\textwidth]{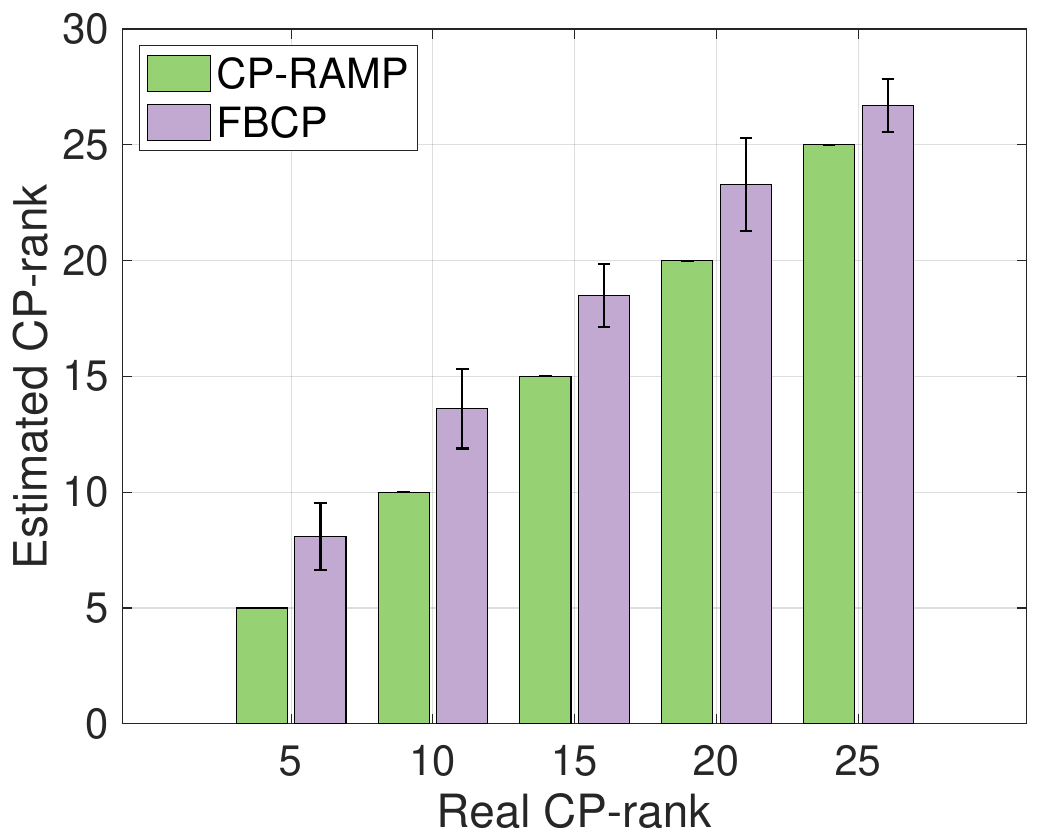}
    \end{minipage}
    \hfill
    \begin{minipage}[b]{0.3\textwidth}
        \includegraphics[width=\textwidth]{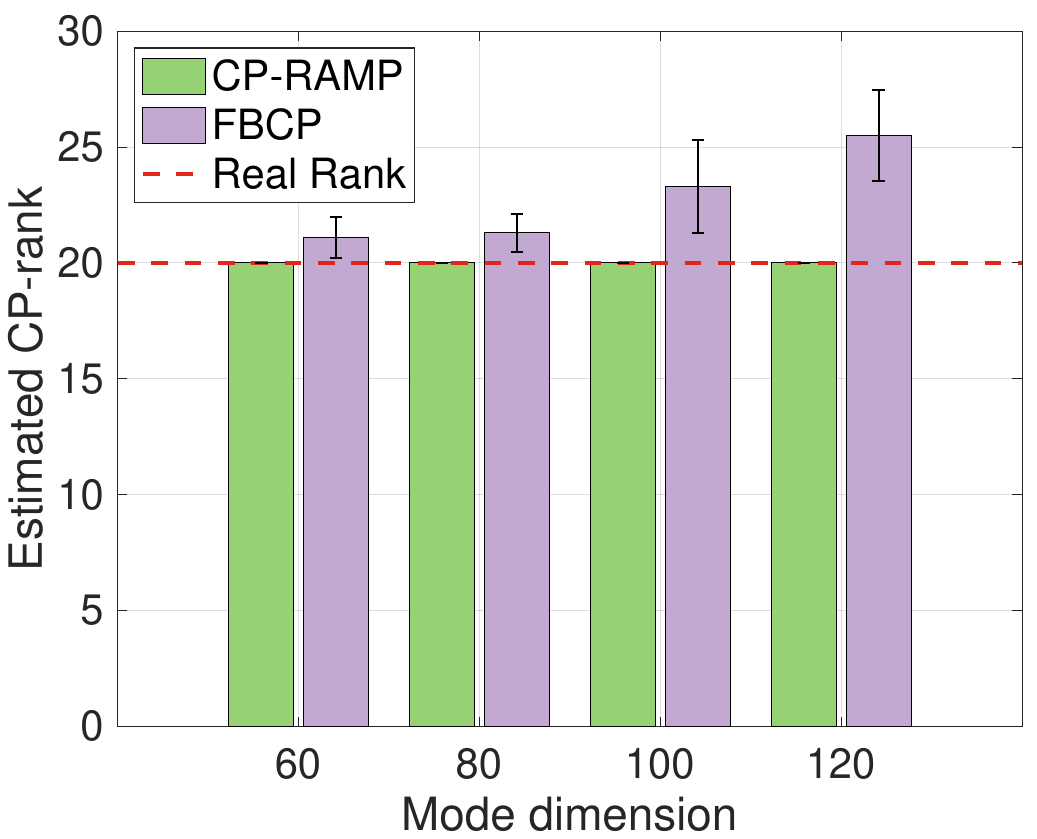}
    \end{minipage}
    \hfill
    \begin{minipage}[b]{0.3\textwidth}
        \includegraphics[width=\textwidth]{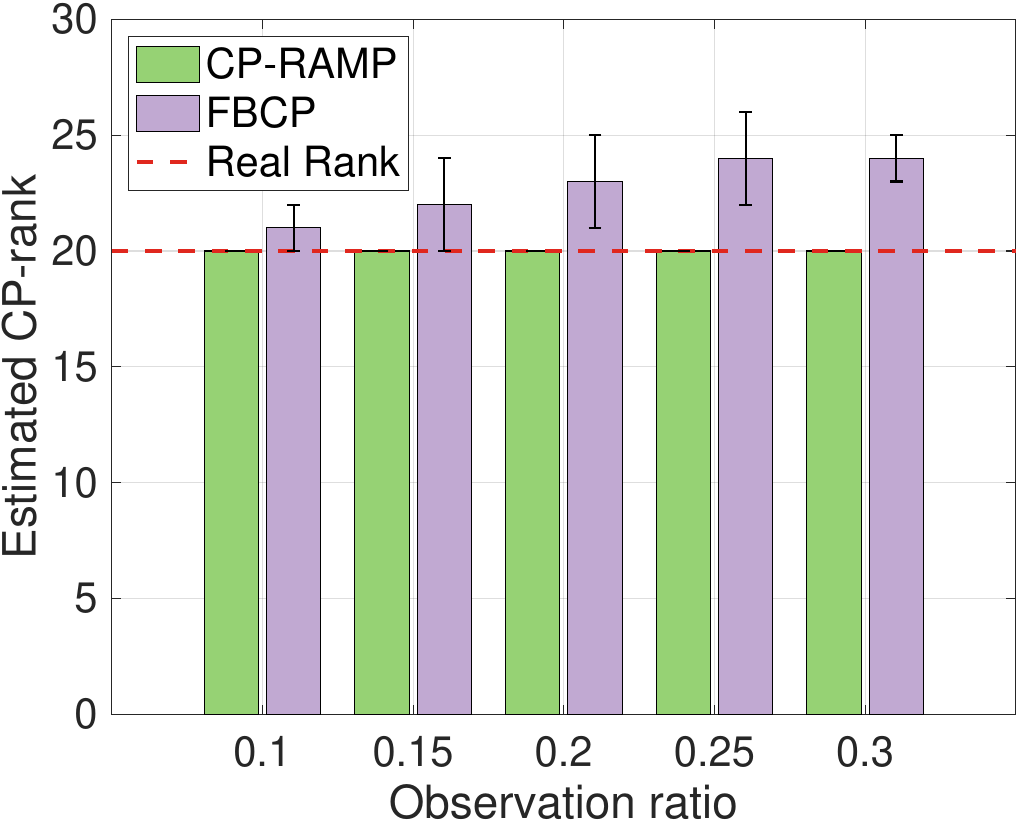}
    \end{minipage}
    \caption{Estimated CP-ranks for cubic tensor reconstruction at 10~dB SNR.
    Bars show means over 10 independent random seeds, and error bars show one standard deviation.
    \textbf{Left:} estimated rank versus true rank; \textbf{Middle:} estimated rank versus mode dimension at true rank 20; \textbf{Right:} estimated rank versus observation ratio at true rank 20.}
    \label{fig:est_r}
\end{figure}

Within the adopted Gaussian-ARD setting, Figure~\ref{fig:est_r} compares the ranks estimated by CP-RAMP and FBCP while varying the true rank, mode dimension, and observation ratio at 10~dB SNR.
In the left panel, the true rank is given on the horizontal axis; in the middle and right panels, the dashed red line marks the fixed true rank of 20.
CP-RAMP recovers the true rank throughout the three tested scenarios.
FBCP overestimates the rank across the tested true ranks, with greater dispersion at some settings.
Its overestimation also grows with mode dimension and generally increases with the observation ratio.
\subsection{Experimental Results of Traffic Data Imputation}
The Guangzhou traffic-speed data are available from Zenodo~\cite{chen2018guangzhoutraffic} and have been studied with tensor recovery and Bayesian tensor-imputation methods~\cite{chen2018spatial,chen2019bayesian}.
\begin{figure}[t]
    \centering
    \begin{subfigure}[b]{0.9\textwidth}
        \includegraphics[width=\textwidth]{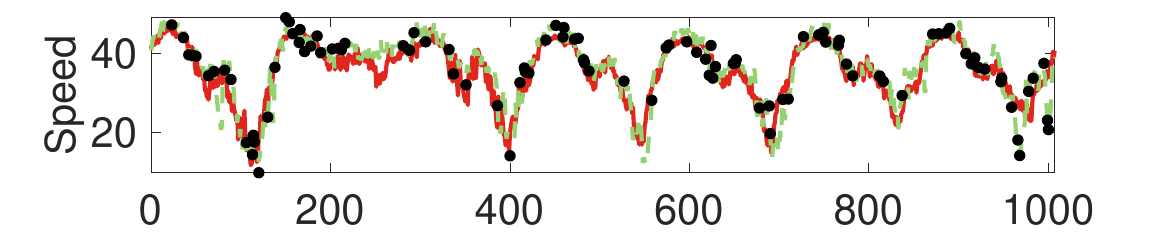}
        \caption{Traffic speed of road segment \#1.}
        \label{fig:apd_traf_1}
    \end{subfigure}
    \\
    \begin{subfigure}[b]{0.9\textwidth}
        \includegraphics[width=\textwidth]{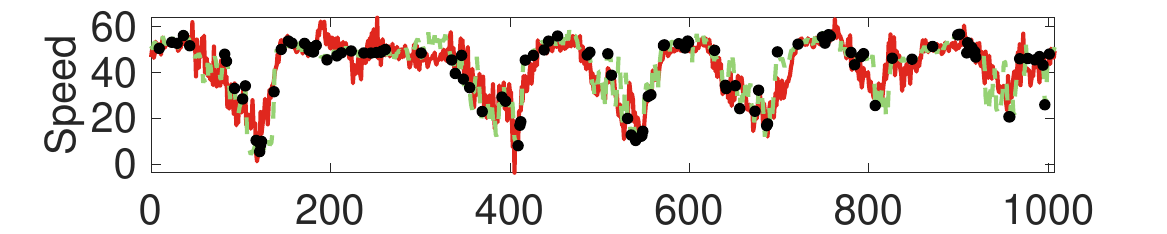}
        \caption{Traffic speed of road segment \#2.}
        \label{fig:apd_traf_2}
    \end{subfigure}
    \\
    \begin{subfigure}[b]{0.9\textwidth}
        \includegraphics[width=\textwidth]{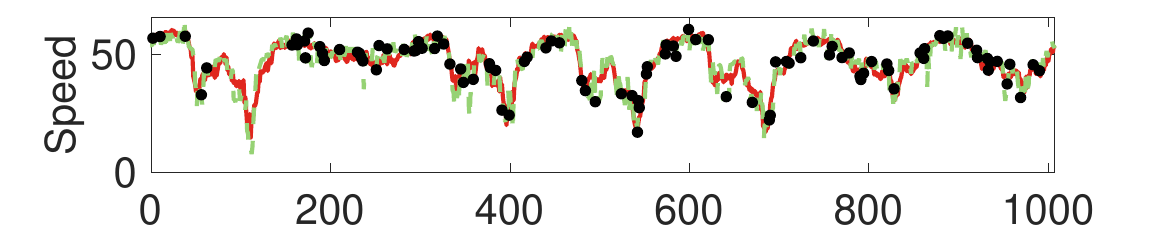}
        \caption{Traffic speed of road segment \#3.}
        \label{fig:apd_traf_3}
    \end{subfigure}
    \caption{Traffic speed imputed by CP-RAMP at observation ratio 0.1 and 10 dB SNR.
    The unit ``1'' on the horizontal axis represents 10 minutes.
    The red lines, green dashed lines, and black dots denote the imputed speed curves, ground truth curves, and observed data points, respectively.}
    \label{fig:apd_res_traf}
\end{figure}
The main paper reports wall-clock time and reconstruction error for traffic imputation.
Figure \ref{fig:apd_res_traf} shows the corresponding speed curves for three road segments at 10 dB SNR and observation ratio 0.1.
In Figures \ref{fig:apd_traf_1} and \ref{fig:apd_traf_2}, the imputed curves follow the ground truth despite the sparse observations.
Figure \ref{fig:apd_traf_3} contains a sharp drop around time 120, where nearby observations are missing.
The imputed curve still recovers this drop, suggesting that the fitted tensor factors use correlations across road segments and time indices in this example.
Across the three segments, the visual agreement is consistent with the quantitative results in the main paper.

\FloatBarrier
\subsection{Experimental Results of Movie Recommendation}
\label{sec:apd_res_ml}
MovieLens100K~\cite{harper2015movielens,grouplens1998movielens100k} is a $943\times1682$ user--movie matrix containing ratings from 1 to 5, with an available-entry fraction of 0.063.
For each training ratio, we sample that fraction of the available ratings and hold out the remainder; NRMSE is computed only on held-out ratings, and no artificial noise is added.
In this matrix setting, TC-AMP reduces to bilinear generalized approximate message passing (BiG-AMP) and estimates the matrix rank.
Table~\ref{tab:apd_res_ml_quantitative} reports held-out NRMSE and wall-clock time.
CP-RAMP obtains the lowest held-out NRMSE at every tested training ratio.
At training ratio 0.9, it obtains $-17.22$~dB, compared with $-13.76$~dB for FBCP and $-12.85$~dB for TC-AMP/BiG-AMP.
Its wall-clock time is higher than that of TC-AMP/BiG-AMP but lower than that of FBCP in these settings.

\begin{table}[H]
\centering
\small
\renewcommand{\arraystretch}{1.05}
\setlength{\tabcolsep}{5pt}
\begin{tabular*}{0.82\textwidth}{@{\extracolsep{\fill}}lcccccc@{}}
\toprule
\multirow{2}{*}{Training Ratio} & \multicolumn{2}{c}{CP-RAMP} & \multicolumn{2}{c}{FBCP} & \multicolumn{2}{c}{TC-AMP} \\
\cmidrule(lr){2-3} \cmidrule(lr){4-5} \cmidrule(lr){6-7}
& M $\downarrow$ & T $\downarrow$ & M $\downarrow$ & T $\downarrow$ & M $\downarrow$ & T $\downarrow$ \\
\midrule
0.9 & \textbf{-17.22} & 51.30 & -13.76 & 91.46 & -12.85 & \textbf{10.28} \\
0.8 & \textbf{-15.91} & 45.66 & -13.45 & 88.71 & -12.53 & \textbf{5.97} \\
0.7 & \textbf{-14.71} & 31.69 & -13.08 & 91.19 & -12.47 & \textbf{6.34} \\
0.6 & \textbf{-13.77} & 30.73 & -12.86 & 92.63 & -12.39 & \textbf{6.22} \\
0.5 & \textbf{-12.64} & 20.22 & -12.58 & 88.37 & -12.27 & \textbf{5.58} \\
\bottomrule
\end{tabular*}
\caption{MovieLens100K recommendation without added noise. The training ratio is the sampled fraction of available ratings; ``M'' denotes held-out NRMSE (dB), and ``T'' denotes wall-clock time (s).
Best results are shown in bold.}
\label{tab:apd_res_ml_quantitative}
\end{table}

\begin{figure}[H]
\centering
\begin{tikzpicture}[
    node distance=1.5cm and 0.80cm,
    every node/.style={inner sep=0pt, outer sep=0pt}
]
\node (img1) {
    \begin{subfigure}{0.3\textwidth}
        \includegraphics[width=\linewidth]{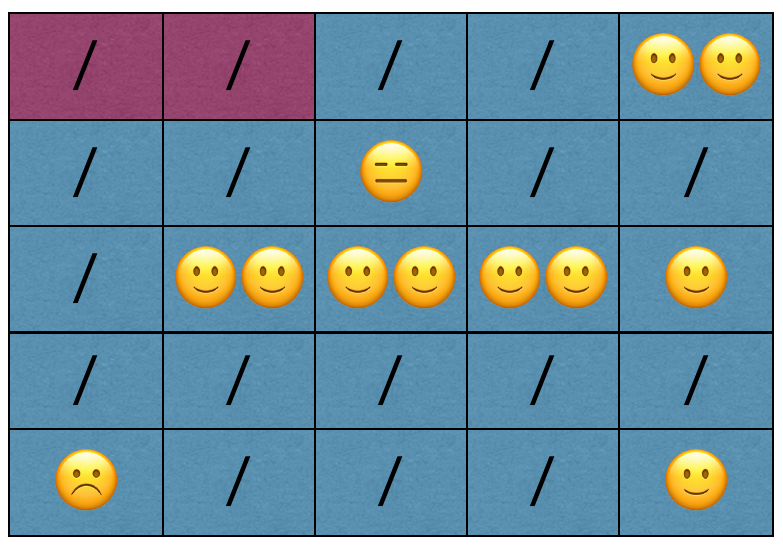}
        \caption{Observation.}
        \label{fig:apd_ml_obs}
    \end{subfigure}
};
\node (img2) [right=of img1] {
    \begin{subfigure}{0.3\textwidth}
        \includegraphics[width=\linewidth]{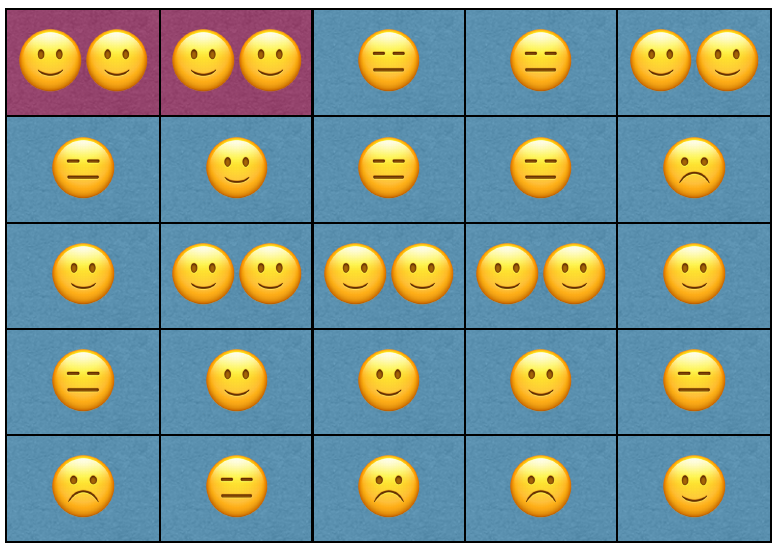}
        \caption{Result.}
        \label{fig:apd_ml_est}
    \end{subfigure}
};
\node (img3) [right=of img2] {
    \begin{subfigure}{0.3\textwidth}
        \includegraphics[width=\linewidth]{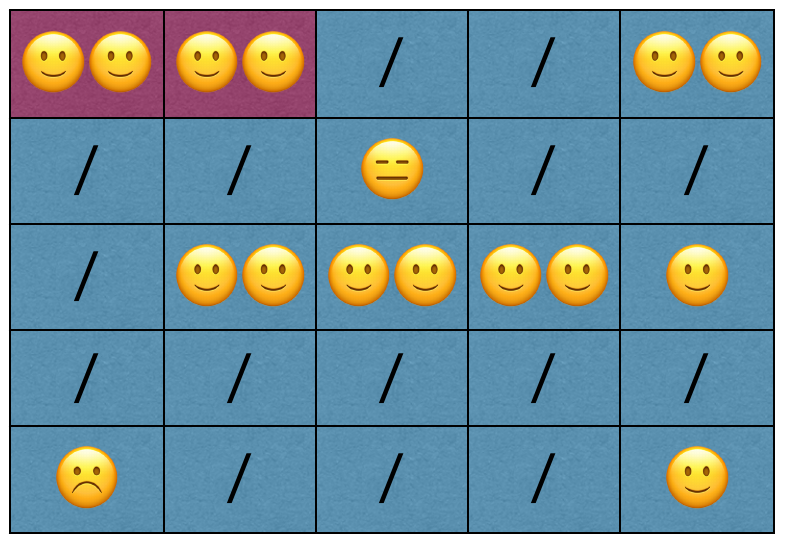}
        \caption{Ground truth.}
        \label{fig:apd_ml_gt}
    \end{subfigure}
};
\draw[-{Stealth[length=3mm]}, line width=1.5pt, Orange]
    (img1) -- (img2) node[midway, above]{};
\draw[dashed, black, thick]
    ($(img2.east)+(0.5cm,2cm)$) -- ($(img2.east)-(-0.5cm,1.5cm)$);
\end{tikzpicture}
\caption{Visualization of movie recommendation results predicted by CP-RAMP at training ratio 0.9, corresponding to an overall observation ratio of 0.0567.
The horizontal axis represents five movies, and the vertical axis represents five users.
Shown are ratings for users \#16--20 on movies \#11--15.
Missing entries are indicated by ``/''.}
\label{fig:apd_res_ml}
\end{figure}

Figure~\ref{fig:apd_res_ml} visualizes a subset of the CP-RAMP predictions.
Figure \ref{fig:apd_res_ml} shows predictions for users \#16--20 and movies \#11--15 at training ratio 0.9, corresponding to an overall observation ratio of 0.0567.
In this example, CP-RAMP fills the missing ratings for user \#16 on movies \#11 and \#12 with values close to the held-out ground truth.
\end{document}